\documentclass[letterpaper]{article} 
\usepackage{aaai2027}  
\usepackage[hyphens]{url}  
\usepackage{graphicx} 
\usepackage{natbib}  
\usepackage{caption} 
\usepackage{natbib} 
\usepackage{caption} 
\usepackage{booktabs}
\usepackage{array}
\usepackage{tabularx}
\usepackage{multirow}
\usepackage{amsmath}
\usepackage{algorithm}
\usepackage{algorithmic}
\graphicspath{{figure_supply/appendix/}}
\usepackage{booktabs}
\usepackage{array}
\usepackage{amssymb}
\usepackage{amsmath}
\usepackage{multirow}
\newcommand{\cmark}{\ensuremath{\boldsymbol{\checkmark}}}
\newcommand{\xmark}{\ensuremath{\boldsymbol{\times}}}

\newcommand{\suppfigure}[3]{%
  \begin{figure*}[t]
  \centering
  \includegraphics[width=0.98\textwidth,height=0.72\textheight,keepaspectratio]{#1}
  \caption{#2}
  \label{#3}
  \end{figure*}
}

\newcommand{\suppfigurecompact}[3]{%
  \begin{figure*}[p]
  \centering
  \includegraphics[width=0.98\textwidth,height=0.84\textheight,keepaspectratio]{#1}
  \caption{#2}
  \label{#3}
  \end{figure*}
}

\newcommand{\supppanelmark}[1]{%
  \makebox[0.98\textwidth][l]{{\normalfont\normalsize (#1)}}\par\vspace{-7pt}
}

\newcommand{\suppfigurepair}[6]{%
  \begin{figure*}[t]
  \centering
  \includegraphics[width=0.98\textwidth,height=0.31\textheight,keepaspectratio]{#1}
  \caption{#2}
  \label{#3}
  \par\medskip
  \includegraphics[width=0.98\textwidth,height=0.31\textheight,keepaspectratio]{#4}
  \caption{#5}
  \label{#6}
  \end{figure*}
}

\newcommand{\suppfigurestackpair}[5]{%
  \begin{figure*}[p]
  \centering
  \supppanelmark{a}
  \includegraphics[width=0.98\textwidth,height=0.435\textheight,keepaspectratio]{#1}
  \par\vspace{2pt}
  \supppanelmark{b}
  \includegraphics[width=0.98\textwidth,height=0.435\textheight,keepaspectratio]{#2}
  \caption{#3}
  \label{#4}
  \label{#5}
  \end{figure*}
}

\newcommand{\suppsectionstackpair}[8]{%
  \suppfigurestackpair{#4}{#5}{#6}{#7}{#8}
}

\newcommand{\eventattributesfirstfigure}[3]{%
  \suppfigurecompact{#1}{#2}{#3}
}

\newcommand{\suppsectionfigurepair}[8]{%
  \suppfigurepair{#3}{#4}{#5}{#6}{#7}{#8}
}

\newcommand{\suppsectionlabeledfigure}[6]{%
  \suppfigure{#4}{#5}{#6}
}

\title{ExtremeOceanBench: Benchmarking Global Ocean Forecasting Models Under Extreme Events}
\author{
    Ziyue Jiang\textsuperscript{\rm 1},
    Zheng Jiang\textsuperscript{\rm 2},
    Wei Wang\textsuperscript{\rm 2,}\corresponding,
    Gaowei Zhang\textsuperscript{\rm 2},
    Zengzhou Hao\textsuperscript{\rm 4},
    Chi Zhang\textsuperscript{\rm 3}
}
\affiliations{
    \textsuperscript{\rm 1}School of Electrical and Electronic Engineering, Nanyang Technological University, Singapore\\
    \textsuperscript{\rm 2}School of Artificial Intelligence, Beijing University of Posts and Telecommunications, Beijing, China\\
    \textsuperscript{\rm 3}Shanghai Artificial Intelligence Laboratory, Shanghai, China\\
    \textsuperscript{\rm 4}State Key Laboratory of Satellite Ocean Environment Dynamics, Second Institute of Oceanography, MNR, Hangzhou, China\\

    ji0005ue@e.ntu.edu.sg, \{jiangzheng, weiwang, zhanggaowei\}@bupt.edu.cn, hzyx80@sio.org.cn, zhangchi2@pjlab.org.cn
}

\begin{document}

\maketitle

\begin{abstract}
Recent advances in Artificial Intelligence (AI) have revolutionized ocean forecasting, enabling AI models to outperform leading physics-based numerical models. Meanwhile, climate change is driving increasingly frequent ocean extremes, such as marine heatwaves and low-oxygen events, which are characterized by rare occurrence, long duration, broad spatial coverage, nonlinear evolution, and compound occurrence. However, whether current AI ocean models remain reliable under such high-impact conditions remains largely unknown. In this paper, we present ExtremeOceanBench, a benchmark for evaluating global ocean forecasting models under comprehensive extreme conditions in operational settings. ExtremeOceanBench provides 10,133 spatiotemporal event objects spanning 18 event types across hydrographic, biogeochemical, and dynamical extremes. Beyond conventional forecasting accuracy, it evaluates model reliability from three perspectives: forecast performance, event-scale evolution, and physical process consistency. Experimental results reveal that forecast accuracy and physical process consistency degrade during specific extreme events, and that their spatial extent and evolution remain difficult to predict. We further identify substantial discrepancies between reanalysis and near-real-time datasets, highlighting challenges for operational deployment. ExtremeOceanBench advances the development of AI ocean forecasting systems for real-world high-stakes applications. The project repository is available at \url{https://github.com/ziyuejiang80/ExtremeOceanBench}.

\end{abstract}

\section{Introduction}

Global ocean forecasting is crucial for understanding ocean dynamics, predicting environmental change, and supporting marine environmental management \cite{tonani2015status,davidson2019synergies}. Conventional global ocean forecasting systems, such as the Copernicus Marine GLO12v4 system, predict the evolving ocean state by numerically solving the governing equations of ocean dynamics and thermodynamics \cite{lellouche2023glo12}. Recent advances in artificial intelligence (AI) have opened new opportunities for data-driven global ocean forecasting using large scale ocean reanalysis datasets \cite{lellouche2021glorys12}. Representative systems, including AI-GOMS, GLONET, XiHe, LangYa, and WenHai, have demonstrated global multivariable forecasting capabilities with lead times ranging from days to weeks \cite{xiong2023aigoms,elaouni2025glonet,wang2024xihe,yang2024langya,cui2025forecasting}. Several of these systems have reported comparable or superior performance to leading operational numerical ocean forecasting systems \cite{wang2024xihe,yang2024langya,cui2025forecasting}.

\begin{table}[t]
\centering
\small
\setlength{\tabcolsep}{1mm}
\begin{tabular}{@{}>{\raggedright\arraybackslash}p{0.27\columnwidth}>{\raggedright\arraybackslash}p{0.32\columnwidth}>{\raggedright\arraybackslash}p{0.33\columnwidth}@{}}
\toprule
\textbf{Dimension} & \textbf{Focus} & \textbf{Measures} \\
\midrule
\textbf{Dimension 1}\\Extreme Forecast Accuracy
    & Forecast accuracy in event regions
    & Area weighted error and bias \\
\addlinespace[3pt]
\textbf{Dimension 2}\\Extreme Physical Consistency
    & Physical fidelity and dynamical balance
    & Density, velocity, mixed layer, and geostrophic diagnostics \\
\addlinespace[3pt]
\textbf{Dimension 3}\\Extreme Event Verification
    & Hydrographic event extent and eddy tracks
    & Occurrence, extent, track, and intensity \\
\bottomrule
\end{tabular}
\caption{Evaluation dimensions of ExtremeOceanBench.}
\label{tab:evaluation-dimensions}
\end{table}

\begin{table*}[t]
\centering
\small
\setlength{\tabcolsep}{1mm}
\begin{tabular}{@{}lcccccc@{}}
\toprule
\multirow{2}{*}{Benchmark/Dataset} & \multirow{2}{*}{Extreme Events} & \multirow{2}{*}{Event Unit} & \multirow{2}{*}{Coverage} & \multicolumn{3}{c}{Evaluation Protocol} \\
\cmidrule(lr){5-7}
& & & & Forecast & Event Verification & Physics \\
\midrule
\multicolumn{7}{@{}l}{\textit{Weather benchmarks}} \\
WeatherBench~\cite{rasp2020weatherbench}
                      & \xmark               & \xmark & Global & \cmark & \xmark & \xmark \\
WeatherBench 2~\cite{rasp2023weatherbench}
                      & \xmark               & \xmark & Global & \cmark & \xmark & \cmark \\
HR-Extreme~\cite{ran2024hrextreme}
                      & \cmark(17)           & Crops & CONUS & \cmark & \xmark & \xmark \\
Extreme Weather Bench~\cite{mcgovern2026extreme}
                      & \cmark(5)            & Cases & Selected regions & \cmark & \cmark & \xmark \\
RealBench~\cite{li2026realbench}
                      & \cmark(3)            & Cases & Global stations & \cmark & \cmark & \xmark \\
\addlinespace[2pt]
\multicolumn{7}{@{}l}{\textit{Ocean benchmarks}} \\
OceanBench~\cite{elaouni2025oceanbench}
                      & \xmark               & \xmark & Global & \cmark & \xmark & \cmark \\
OceanForecastBench~\cite{jia2025oceanforecastbench}
                      & \xmark               & \xmark & Global & \cmark & \xmark & \xmark \\
ExtremeOceanBench (Ours)
                      & \cmark(18) & Objects & Global & \cmark & \cmark & \cmark \\
\bottomrule
\end{tabular}
\caption{Benchmark comparison. Parenthetical values denote the number of extreme types. “Event unit” denotes how each extreme event is represented as an evaluation sample.
“Crops” are fixed-size spatial patches  around event locations;
“Cases” are predefined event episodes from existing records or products; “Objects” are automatically constructed spatiotemporal entities.}
\label{tab:benchmark-comparison}
\end{table*}

Meanwhile, the ocean is experiencing rapid warming, deoxygenation, and acidification, with extreme events becoming increasingly frequent, persistent, and widespread~\cite{gattuso2015contrasting,frolicher2018marine}.
Compared with atmospheric extremes, ocean extremes remain less understood due to limited observations and the complexity of coupled physical and biogeochemical processes~\cite{capotondi2024global}.
These events encompass diverse categories, ranging from hydrographic extremes (e.g., marine heatwaves), dynamical extremes (e.g., extreme eddies), to biogeochemical extremes (e.g., low-oxygen events)~\cite{he2024common,chelton2011global,li2024ocean}. Different types of extremes can occur simultaneously and interact with each other, forming compound events~\cite{hauri2024more}.
Their evolution involves multiscale nonlinear interactions, resulting in localized, complex, and rapidly changing spatiotemporal patterns that challenge existing forecasting systems~\cite{bian2024scale,fernandezbarba2024marine}.
Therefore, evaluating AI ocean models under extreme conditions is essential, as these high-impact events provide important scenarios for assessing model reliability and guiding future model development.

Existing studies have developed benchmarks for evaluating AI ocean models. Specifically, OceanBench and OceanForecastBench focus on global-average forecasting and heavily rely on aggregate metrics such as RMSE~\cite{elaouni2025oceanbench,jia2025oceanforecastbench}.  
However, extreme events are underrepresented in these global skill metrics, limiting their ability to evaluate model performance under high-impact conditions~\cite{dacre2026cyclone}.
Some studies have evaluated forecasts for specific extreme events, such as marine heatwaves, based on event occurrence, location and intensity~\cite{shu2026oceane2e,cohen2025object}. Insights from individual events are difficult to generalize due to their distinct characteristics and underlying processes. Therefore, a comprehensive framework for systematically evaluating AI ocean models across a wide spectrum of ocean extremes remains lacking.


We propose ExtremeOceanBench to bridge these gaps.
To achieve broad extreme-event coverage, it integrates
three complementary ocean data products to construct
global spatiotemporal event objects spanning 18 extreme
event types across hydrographic, dynamical, and
biogeochemical categories. Object attributes capture
duration, spatial extent, intensity, and coherent evolution.
To enable systematic evaluation, ExtremeOceanBench
assesses forecast reliability along three dimensions,
as summarized in Table~1: forecast accuracy under
extremes, physical consistency, and event evolution.
Two initialization settings support operational-like
and reanalysis-based evaluation. The main contributions
are as follows:
\begin{itemize}
    \item We introduce ExtremeOceanBench, the first comprehensive benchmark for evaluating global ocean forecasts under extreme events, and construct 
    10,133 spatiotemporal event objects spanning 18 event types.
    \item We develop a unified three dimensional evaluation protocol covering event-region forecast accuracy, physical consistency, and event verification, enabling reliability assessment at field, physical, and event levels.
    \item We evaluate GLO12v4 and three open-source AI models, uncovering performance gaps under extreme conditions and challenges towards reliable operational forecasting.
\end{itemize}

\section{Related Work}

\begin{figure*}[t]
    \centering
    \includegraphics[width=0.99\textwidth]{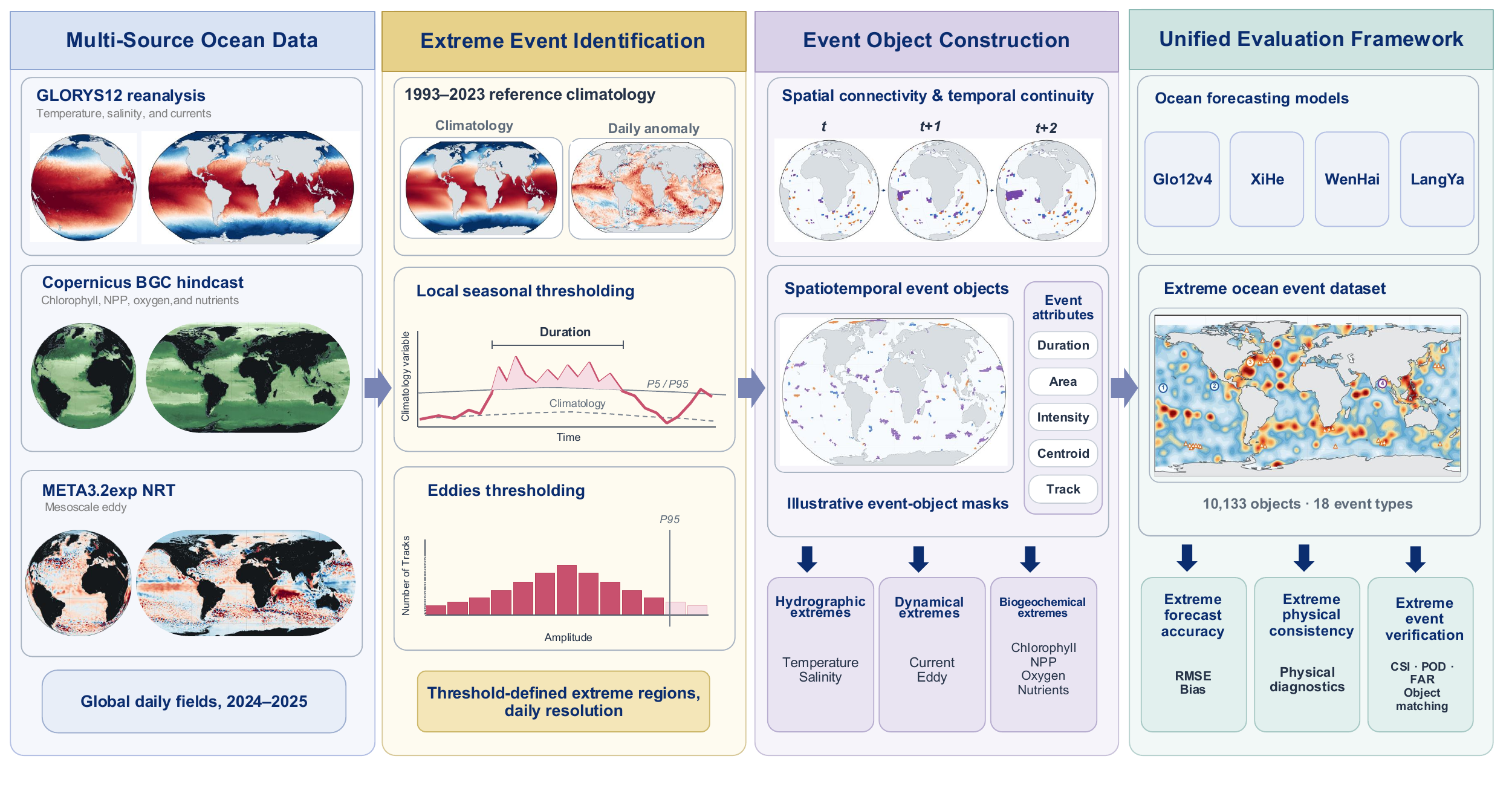}
    \caption{Overview of the ExtremeOceanBench construction and evaluation.}
    \label{fig:benchmark-overview}
\end{figure*}

Recent advances in data-driven modeling have accelerated progress in global ocean forecasting. AI-GOMS and GLONET captured the evolution of large-scale ocean states and provided early examples of data-driven global ocean forecasting~\cite{xiong2023aigoms,elaouni2025glonet}. Building on this progress, XiHe and WenHai extended global ocean forecasting to eddy-resolving scales, while LangYa further explored prediction across spatial and temporal scales~\cite{wang2024xihe,cui2025forecasting,yang2024langya}. More recently, FuXi-Ocean extended eddy-resolving global ocean forecasting to sub-daily temporal resolution, improving the ability to represent high-frequency ocean variability~\cite{niu2026fuxiocean}. 

Table~\ref{tab:benchmark-comparison} compares weather and ocean forecasting benchmarks. OceanBench evaluates global ocean forecasts across three data tracks—reanalysis, operational analysis, and observations~\cite{elaouni2025oceanbench}. OceanForecastBench provides a broader collection of evaluation datasets derived from diverse satellite and in situ observations~\cite{jia2025oceanforecastbench}. Although these benchmarks improve model comparability, they mainly rely on aggregate performance over broad spatial domains, where rare and localized extreme events can be diluted by normal ocean states.

More systematic evaluation of extreme events has been explored in the weather forecasting community. WeatherBench and WeatherBench 2 provide global forecast evaluation frameworks~\cite{rasp2020weatherbench,rasp2023weatherbench}. HR-Extreme covers 17 types of extreme weather events across the contiguous United States (CONUS), while Extreme Weather Bench covers 5 extreme types across selected regions~\cite{ran2024hrextreme,mcgovern2026extreme}.  
RealBench further incorporates extreme-event assessment into global station-based forecasting~\cite{li2026realbench}. 
In contrast, ocean studies have largely examined individual event types, such as marine heatwaves. Unlike atmospheric extremes, ocean extremes often exhibit longer persistence, larger spatial scales, and stronger coupling between physical and biogeochemical processes. 
In this work, we present ExtremeOceanBench, an object-based benchmark that represents extreme ocean events as automatically identified spatiotemporal entities, capturing their coherent evolution.

\section{ExtremeOceanBench}

Figure~\ref{fig:benchmark-overview} summarizes the construction and evaluation pipeline. Multi-source ocean data are processed to construct spatiotemporal event objects with associated attributes. The resulting event dataset provides the basis for object-based evaluation of forecast accuracy, physical consistency, and event evolution.

\begin{figure*}[t]
    \centering
    \includegraphics[width=0.98\textwidth]{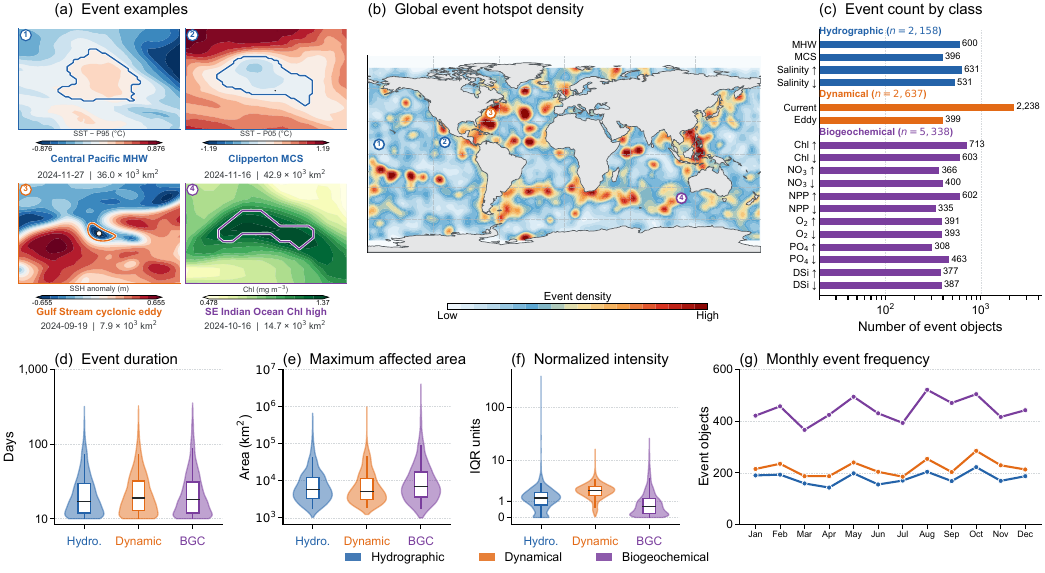}
    \caption{Overview of \mbox{ExtremeOceanBench} event distributions and characteristics. Panel (a) shows four representative event examples. Panel (b) maps global class-balanced event density, with numbered markers indicating the examples. Panel (c) reports counts for all 18 event classes. Panels (d)--(f) compare family-wise distributions of duration, maximum affected area, and normalized intensity. Panel (g) shows monthly event frequencies for the three event families.}
    \label{fig:event-distribution}
\end{figure*}

\subsection{Event Taxonomy and Data Sources}
Ocean extremes can be broadly categorized into three major families: hydrographic, dynamical, and biogeochemical extremes.
ExtremeOceanBench defines 18 extreme event types across these
families. The hydrographic family contains four types, including
marine heatwaves, marine cold spells, and high- and low-salinity
extremes. The dynamical family contains extreme current events
and extreme eddies. The biogeochemical family contains twelve types,
corresponding to high and low extremes in chlorophyll, primary
production, dissolved oxygen, nitrate, phosphate, and dissolved
silicate. Together, these event types cover major manifestations of ocean extremes across hydrographic, dynamical, and biogeochemical processes. Detailed definitions
are provided in Appendix A.

The event objects are constructed from three complementary ocean data
products: (1) GLORYS12 \cite{lellouche2021glorys12}, a global
eddy-resolving physical ocean reanalysis, which is used to identify
temperature, salinity, and velocity extremes; (2) the Copernicus
Marine Global Ocean Biogeochemistry Hindcast
\cite{copernicus2026bgc}, based on NEMO--PISCES, which is used to
identify the twelve biogeochemical event types; and (3) the
META3.2exp near-real-time trajectory atlas
\cite{ssalto2022meta32nrt,pegliasco2022meta}, from which extreme eddy events are constructed using daily trajectories and attributes of cyclonic and anticyclonic eddies. These products provide the global coverage, daily temporal resolution, and ocean variables required to construct comprehensive extreme-event objects
\cite{sun2023frequent,atkins2022quantifying,valencia2025mesoscale}. 
All event objects are constructed from global daily fields covering the calendar year 2024, while the 1993–2023 period is used only as the climatological reference for threshold estimation.

\subsection{Extreme Event Object Construction}
For the 17 non-eddy event types (excluding extreme eddies), we identify extreme conditions using
a relative-threshold approach with a fixed climatological reference
period of 1993--2023
\cite{hobday2016hierarchical,gruber2021biogeochemical}. At each surface
grid cell, the 5th (P5) and 95th (P95) percentile thresholds are estimated separately for each
calendar day from the corresponding values across all reference years
using a nearest-rank estimator. The resulting 366-day threshold series
is smoothed using a circular 31-day moving mean centered on each
calendar day ($\pm15$ days). Values below P5 and above P95 are identified
as low and high extremes, respectively, while extreme current events
are defined using only the P95 speed threshold. The resulting daily extreme
masks are then converted into spatiotemporal event objects using
eight-neighbor spatial connectivity and cell-level adjacency across
consecutive days. For each object, the daily affected area is calculated
as the total area of all associated components. We retain objects whose affected area remains at least
1,000 km$^2$ for 10 or more consecutive days and record
their onset, end, duration, and daily affected area.
Together, these criteria exclude spatially limited or
short-lived anomalies from the event-object dataset.

By contrast, extreme eddy events are constructed
separately from META3.2exp NRT trajectories. Following prior work that uses eddy amplitude as an
SSH-derived measure of eddy strength \cite{pegliasco2022meta}, we
calculate separate P95 thresholds for cyclonic and anticyclonic eddies
in the Northern and Southern Hemispheres. A trajectory is retained if its
peak amplitude exceeds the corresponding threshold and it matches a
same-polarity closed contour in GLORYS12. Each retained trajectory defines
one extreme eddy event object.
The resulting dataset contains 10,133 spatiotemporal event objects
across 18 event types, covering hydrographic, dynamical, and
biogeochemical extremes. As shown in Figure~\ref{fig:event-distribution}, we report the number of
objects in each event class and compare the distributions of event
duration, maximum affected area, normalized intensity, and monthly
frequency across the three event families.

\begin{figure*}[t]
    \centering
    \includegraphics[width=1.00\textwidth]{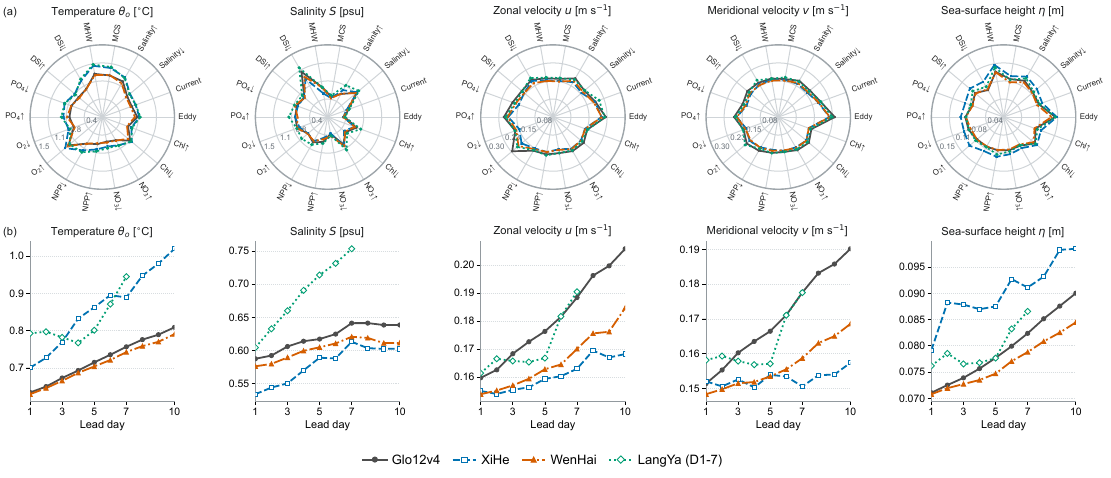}
    \caption{Forecast accuracy across extreme event types and lead times. Panel (a) shows event-region RMSE averaged over lead days 1–7 for five ocean variables across 18 event types. Panel (b) shows the corresponding RMSE averaged across the 18 event types at each forecast lead time.}
    \label{fig:forecast-accuracy}
\end{figure*}

\subsection{Extreme Event Evaluation Framework}
A single forecast error metric cannot capture reliability under extreme events. We therefore evaluate extreme forecast accuracy, physical consistency, and event verification.

\noindent\textbf{Extreme Forecast Accuracy.}\quad This dimension evaluates forecast accuracy within regions associated with reference extreme events. For each reference event, we define a fixed evaluation mask as the union of its reference footprints over all evaluated lead times. At each lead time, the forecast and reference fields are compared within this mask using area-weighted RMSE and bias. The same set of reference events is used across all forecast systems and lead times, ensuring that score differences reflect model performance rather than changes in the evaluated events or regions. Detailed metric definitions and aggregation procedures are provided in Appendix~B.

\noindent\textbf{Extreme Physical Consistency.}\quad Anomalously shallow mixed layers can amplify marine heatwaves, while departures from geostrophic balance at ocean fronts can enhance nutrient supply and surface chlorophyll through ageostrophic circulation \cite{england2025drivers,zhang2019geostrophic}. We complement full-field errors with physical diagnostics of horizontal density structure, multiscale velocity organization, upper-ocean structure, and dynamical balance: surface density gradient, velocity structure function error (VSF-E), mixed-layer depth (MLD), and zonal and meridional geostrophic residuals (GeoR-$u$ and GeoR-$v$). All diagnostic errors are evaluated within the same fixed reference event masks as forecast accuracy. Detailed definitions are provided in Appendix~B.

\noindent\textbf{Extreme Event Verification.}\quad Since the evaluated forecasting systems do not predict biogeochemical variables, biogeochemical events are not included in this evaluation dimension. For temperature and salinity extremes, local seasonal thresholds derived from the reference climatology are applied to the forecast fields to generate extreme event masks at each lead time. The forecast and reference masks are compared using the critical success index (CSI), probability of detection (POD), and false alarm ratio (FAR) to assess the predicted occurrence, location, and spatial extent of the events. For extreme eddies, we use object-based matching to evaluate eddy position, movement, and intensity. A forecast eddy is matched to a reference eddy if they have the same polarity, their center distance does not exceed $100\,\mathrm{km}$, and the intersection over union (IoU) of their effective contours is at least 0.50. Based on the resulting object and track matches, we report the track success rate (TSR), amplitude error (Amp.), and peak velocity error ($V_{\max}$). Detailed metric definitions and implementation procedures are provided in Appendix~B.

\begin{figure*}[t]
\centering
\includegraphics[width=1.00\textwidth]{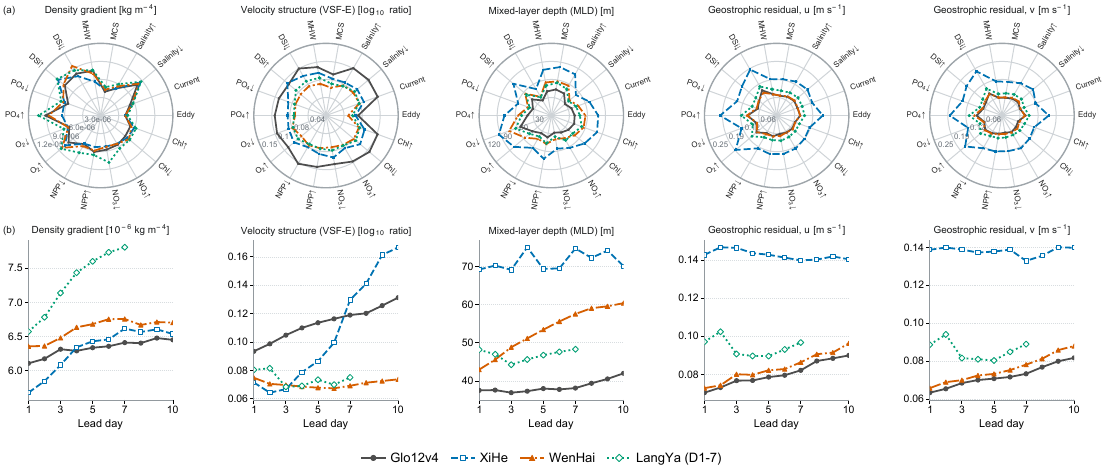}
\caption{Physical diagnostic errors across extreme event types and lead times. Panel (a) shows errors averaged over lead days 1–7 for five physical diagnostics across 18 event types. Panel (b) shows the corresponding errors averaged across the 18 event types at each forecast lead time.}
\label{fig:physical-consistency}
\par
{\raggedright
\begin{minipage}[t]{\dimexpr\textwidth/2-\columnsep/2\relax}
\vspace{0pt}
\centering
\includegraphics[width=\linewidth]{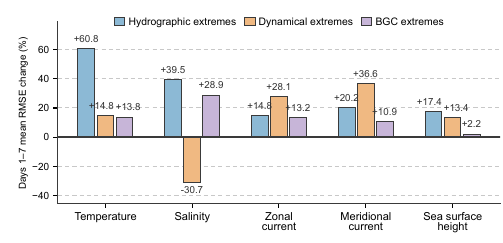}
\par
\captionof{figure}{Relative changes in event region RMSE compared with global RMSE, averaged over lead days 1–7 for hydrographic, dynamical, and biogeochemical extremes.}
\label{fig:event-family-vs-global-rmse}
\end{minipage}\hfill
\begin{minipage}[t]{\dimexpr\textwidth/2-\columnsep/2\relax}
\vspace{0pt}
\centering
{\small
\setlength{\tabcolsep}{1mm}
\begin{tabular*}{\linewidth}{@{\extracolsep{\fill}}llcccc@{}}
\toprule
Lead & Metric & GLO12v4 & WenHai & XiHe & LangYa \\
\midrule
\multirow{3}{*}{Day 1} & TSR$\uparrow$ & 67.6 & 68.9 & 29.1 & \textbf{73.2} \\
 & Amp.$\downarrow$ & \textbf{0.0437} & 0.0453 & 0.0657 & 0.0449 \\
 & $V_{\max}\downarrow$ & 0.1244 & \textbf{0.1194} & 0.1229 & 0.1211 \\
\midrule
\multirow{3}{*}{Day 3} & TSR$\uparrow$ & 62.7 & 56.6 & 21.6 & \textbf{69.2} \\
 & Amp.$\downarrow$ & \textbf{0.0446} & 0.0446 & 0.0673 & 0.0456 \\
 & $V_{\max}\downarrow$ & 0.1202 & 0.1122 & 0.1325 & \textbf{0.1068} \\
\midrule
\multirow{3}{*}{Day 7} & TSR$\uparrow$ & 51.4 & 36.6 & 14.5 & \textbf{56.4} \\
 & Amp.$\downarrow$ & \textbf{0.0418} & 0.0487 & 0.0896 & 0.0462 \\
 & $V_{\max}\downarrow$ & 0.1175 & \textbf{0.1149} & 0.1446 & 0.1218 \\
\bottomrule
\end{tabular*}}
\captionof{table}{Extreme eddy track and intensity verification at lead days 1, 3, and 7.}
\label{tab:eddy-event-verification}
\end{minipage}\par
}
\end{figure*}

\newcommand{\temperatureVerificationTable}{%
\begin{table*}[t]
\centering
\footnotesize
\setlength{\tabcolsep}{1mm}
\begin{tabular*}{\textwidth}{@{\extracolsep{\fill}}ll*{8}{c}@{}}
\toprule
\multirow{2}{*}{\textbf{Model}} & \multirow{2}{*}{\textbf{Metric}}
    & \multicolumn{4}{c}{\textbf{Marine Heatwave (MHW)}}
    & \multicolumn{4}{c}{\textbf{Marine Cold Spell (MCS)}} \\
\cmidrule(lr){3-6}\cmidrule(lr){7-10}
    & & \textbf{Day 1} & \textbf{Day 3} & \textbf{Day 7} & \textbf{Day 10}
    & \textbf{Day 1} & \textbf{Day 3} & \textbf{Day 7} & \textbf{Day 10} \\
\midrule
\multirow{3}{*}{GLO12v4}
    & CSI$\uparrow$ & 0.5183 & 0.5300 & 0.5100 & 0.4840 & \textbf{0.1518} & \textbf{0.1829} & \textbf{0.1827} & \textbf{0.1508} \\
    & POD$\uparrow$ & 0.6450 & 0.6587 & 0.6437 & 0.6085 & \textbf{0.2900} & \textbf{0.3045} & \textbf{0.2758} & \textbf{0.2241} \\
    & FAR$\downarrow$ & 0.2748 & 0.2693 & 0.2894 & \textbf{0.2973} & \textbf{0.7583} & \textbf{0.6859} & \textbf{0.6489} & \textbf{0.6844} \\
\midrule
\multirow{3}{*}{WenHai}
    & CSI$\uparrow$ & \textbf{0.5233} & \textbf{0.5319} & \textbf{0.5131} & \textbf{0.4910} & 0.1388 & 0.1548 & 0.1445 & 0.1120 \\
    & POD$\uparrow$ & \textbf{0.6799} & \textbf{0.6886} & \textbf{0.6828} & \textbf{0.6647} & 0.2517 & 0.2410 & 0.2046 & 0.1616 \\
    & FAR$\downarrow$ & 0.3056 & 0.2996 & 0.3264 & 0.3473 & 0.7638 & 0.6980 & 0.6703 & 0.7326 \\
\midrule
\multirow{3}{*}{XiHe}
    & CSI$\uparrow$ & 0.2998 & 0.2881 & 0.2706 & 0.1992 & 0.0808 & 0.0815 & 0.0759 & 0.0687 \\
    & POD$\uparrow$ & 0.3496 & 0.3345 & 0.3204 & 0.2318 & 0.1397 & 0.1218 & 0.0991 & 0.0920 \\
    & FAR$\downarrow$ & 0.3218 & 0.3247 & 0.3647 & 0.4137 & 0.8393 & 0.8021 & 0.7552 & 0.7863 \\
\midrule
\multirow{3}{*}{LangYa}
    & CSI$\uparrow$ & 0.4408 & 0.4742 & 0.4377 & -- & 0.1305 & 0.1382 & 0.1302 & -- \\
    & POD$\uparrow$ & 0.5214 & 0.5704 & 0.5276 & -- & 0.2658 & 0.2338 & 0.2149 & -- \\
    & FAR$\downarrow$ & \textbf{0.2595} & \textbf{0.2624} & \textbf{0.2802} & -- & 0.7959 & 0.7472 & 0.7518 & -- \\
\bottomrule
\end{tabular*}
\caption{Marine heatwave and marine cold-spell verification at lead days 1, 3, 7, and 10.}
\label{tab:temperature-event-verification-10day}
\par
\includegraphics[width=1.00\textwidth]{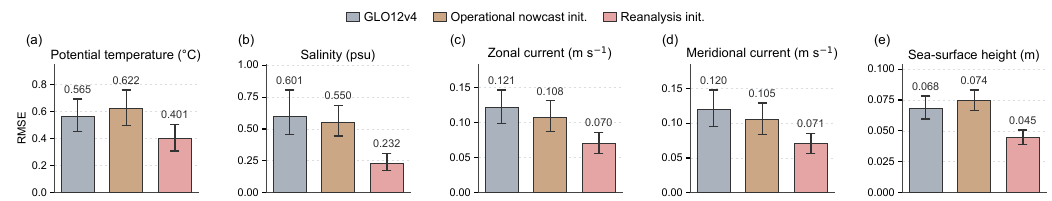}
\captionof{figure}{Event-region RMSE for GLO12v4 and AI models under different initialization and forcing configurations.}
\label{fig:initialization-absolute-rmse}
\end{table*}%
}

\subsection{Evaluated Forecast Systems}

We evaluate four representative global ocean forecasting systems: GLO12v4, XiHe, WenHai, and LangYa. GLO12v4 serves as the operational physics-based baseline, whereas XiHe, WenHai, and LangYa are open-source AI ocean forecasting models. For AI models, we introduce two initialization configurations to assess model reliability under different forecasting scenarios. The operational-like configuration reflects practical deployment conditions following the setup adopted in~\cite{cui2025forecasting}, where GLO12v4 nowcasts provide ocean initial states and IFS forecasts provide atmospheric forcing. The reanalysis configuration follows the commonly used setup in AI ocean models, using GLORYS12 for ocean initial states and ERA5 for atmospheric forcing, enabling consistent comparison with previous studies. Forecasts are initialized weekly from 3 January 2024 to 25 December 2024. GLO12v4, XiHe, and WenHai provide forecasts through Day 10, whereas LangYa is available only through Day 7 and is therefore included in Day 1–7 comparisons. Detailed descriptions of the forecasting models and initialization configurations are provided in Appendix C.

\section{Experimental Results}
Model rankings vary across forecast variables (Figure~\ref{fig:forecast-accuracy}), physical diagnostics (Figure~\ref{fig:physical-consistency}), and eddy verification metrics (Table~\ref{tab:eddy-event-verification}). Additional analyses of regional, seasonal, compound, attribute-dependent, depth-dependent, and reanalysis-initialized performance are provided in Appendix~D.
\temperatureVerificationTable

\noindent\textbf{Forecast Accuracy Results}\quad Figure~\ref{fig:forecast-accuracy} reveals two main findings.
First, panel~(a) shows that the most challenging event types are broadly consistent across models.
For instance, temperature RMSEs are highest under marine heatwaves and marine cold spells, reaching approximately $0.88$--$1.10\,^{\circ}\mathrm{C}$.
Under extreme currents and extreme eddies, zonal- and meridional-velocity RMSEs reach approximately $0.18$--$0.23\,\mathrm{m\,s^{-1}}$, while sea surface height RMSEs under extreme eddies reach about $0.10$--$0.11\,\mathrm{m}$.
Second, panel~(b) shows that no single model consistently performs best across all forecast variables.
WenHai achieves the lowest RMSEs for temperature and sea surface height, with its temperature RMSE increasing from approximately $0.63\,^{\circ}\mathrm{C}$ at Day~1 to $0.79\,^{\circ}\mathrm{C}$ at Day~10, and its sea surface height RMSE increasing from about $0.071$ to $0.084\,\mathrm{m}$.
In contrast, XiHe achieves the lowest RMSEs for salinity and horizontal velocity, with an average salinity RMSE of $0.59\,\mathrm{psu}$ and average zonal- and meridional-velocity RMSEs of approximately $0.16\,\mathrm{m\,s^{-1}}$ over the 10-day forecast period.

To further analyse model forecast skill under extreme events, we compare event region RMSE with the global RMSE. Figure~\ref{fig:event-family-vs-global-rmse} shows the relative change in event-region RMSE across different extreme-event categories. Except for salinity under dynamical extremes, the event region RMSE is higher than the global RMSE for all variables and event categories. Hydrographic extremes have the largest effect on temperature forecasts, increasing the event-region RMSE by 60.8\%, while the salinity RMSE increases by 39.5\%. In contrast, dynamical extremes mainly increase current-velocity errors, with zonal and meridional velocity RMSEs increasing by 28.1\% and 36.6\%, respectively. These results show that global mean errors may obscure substantial performance degradation in extreme event regions. Detailed comparisons for each event type are provided in Appendix D.

\noindent\textbf{Physical Consistency Results}\quad The event type with the largest error varies by diagnostic (Figure~\ref{fig:physical-consistency}(a)).
For all four models, mean MLD RMSE over lead days~1--7 peaks during low-oxygen events, ranging from about $55\,\mathrm{m}$ for GLO12v4 to $93\,\mathrm{m}$ for XiHe.
For XiHe, zonal and meridional geostrophic-residual RMSEs peak during high-phosphate events at about $0.20$ and $0.18\,\mathrm{m\,s^{-1}}$, respectively, exceeding those for extreme currents and eddies.
These patterns highlight the need to assess both ocean structure and dynamical balance.
Figure~\ref{fig:forecast-accuracy}(b) and Figure~\ref{fig:physical-consistency}(b) show that lower field-level errors do not always imply better physical consistency.
WenHai and XiHe achieve the lowest RMSEs for several forecast variables, while GLO12v4 has the lowest RMSEs for MLD and both geostrophic residuals at every lead.
At Day~7, mean MLD RMSE across the 18 event types is about $38\,\mathrm{m}$ for GLO12v4, $48\,\mathrm{m}$ for LangYa, $58\,\mathrm{m}$ for WenHai, and $75\,\mathrm{m}$ for XiHe.
GLO12v4's mean zonal geostrophic-residual RMSE rises from about $0.07\,\mathrm{m\,s^{-1}}$ at Day~1 to $0.09\,\mathrm{m\,s^{-1}}$ at Day~10.
Appendix~D reports results by event type.

\noindent\textbf{Extreme Event Verification Results}\quad 
Table~\ref{tab:eddy-event-verification} presents the extreme eddy 
verification results. LangYa achieves the highest track success rate 
at all reported lead times, decreasing from 73.2\% at Day~1 to 56.4\% 
at Day~7. GLO12v4 yields the lowest amplitude error, remaining close 
to 0.04 throughout the forecast period. In contrast, XiHe shows much 
weaker track continuity, with its success rate decreasing from 29.1\% 
to 14.5\%. These results reveal different model strengths in eddy 
tracking and intensity prediction, supporting the joint evaluation of 
track continuity and intensity evolution.

Table~\ref{tab:temperature-event-verification-10day} reports the 
verification results for marine heatwaves and marine cold spells. 
For marine heatwaves, WenHai achieves the highest CSI and POD at all 
reported lead times, while LangYa maintains the lowest FAR from Day~1 
to Day~7. For example, at Day~7, WenHai obtains a CSI of 0.5131 and 
a POD of 0.6828. For marine cold spells, GLO12v4 consistently performs 
best across CSI, POD, and FAR, but its Day~7 CSI is only 0.1827. All 
models perform substantially worse for cold spells than for heatwaves, 
indicating that event level forecasting difficulty depends strongly 
on event type and supporting evaluation across multiple extreme event 
categories.


\noindent\textbf{Initialization–Forcing Configuration Gap}\quad
Figure~\ref{fig:initialization-absolute-rmse} compares the event-region RMSEs of the operational GLO12v4 forecasts with those of XiHe and WenHai under operational-like and reanalysis configurations. A clear performance gap is observed across all five evaluated variables. For example, reanalysis initialization reduces the average AI-model temperature RMSE from 0.622 to 0.401~$^{\circ}$C. Under the operational-like configuration, the AI models achieve lower errors than GLO12v4 for salinity and horizontal currents but higher errors for temperature and sea-surface height. By contrast, under the reanalysis configuration, they obtain lower RMSEs than GLO12v4 across all five variables. These results show that the apparent forecasting advantage of AI models is highly sensitive to the initialization and forcing configuration, suggesting that forecasting extreme ocean events under operational-like conditions remains more challenging for current AI models.

\section{Conclusion}

In this paper, we introduce ExtremeOceanBench, a comprehensive benchmark of 10,133 spatiotemporal event objects across 18 hydrographic, dynamical, and biogeochemical event types, with a unified protocol covering three evaluation dimensions. Experiments on four representative global ocean forecasting systems show that strong field-level accuracy does not guarantee faithful reproduction of physical structures or reliable event prediction. Event extent, evolution, and intensity remain difficult to forecast. The gap between reanalysis and operational initialization suggests that reanalysis-based evaluations may overestimate performance under realistic operational conditions.
\FloatBarrier

\section*{Acknowledgments}
This work was supported by the New Generation Artificial Intelligence National Science and Technology Major Project (2025ZD0124104), and was conducted in collaboration with Shanghai Artificial Intelligence Laboratory. It was also supported in part by the General Program of the National Natural Science Foundation of China under grants 62672056 and 62573414.

\bibliography{extremeoceanbench}

\clearpage
\appendix



\section{Extreme Event Details}
\label{app:dataset-details}

\subsection{Event Types}
\label{app:event-taxonomy}

The main paper introduces three event families comprising 18 event types.
Here, we provide concise descriptions and interpretations of each type.
Following common terminology in the ocean-extremes literature, paired event
types are named using the tail direction followed by the variable, such as
\emph{low-oxygen extreme}~\cite{gruber2021biogeochemical}. The terms
\emph{high} and \emph{low} refer to the upper and lower tails of the local
seasonal distribution rather than to fixed environmental thresholds.
Table~\ref{tab:event-definitions} provides concise descriptions of the event
types and summarizes representative, context-dependent potential impacts
reported in previous studies
~\cite{hobday2016hierarchical,schlegel2021marine,liu2023salinity,
mcwilliams2016submesoscale,chelton2011global,gruber2021biogeochemical,
breitburg2018declining}.

\makeatletter
\newcommand{\eventDescriptionsTable}{%
\begingroup
\setlength{\@dblfptop}{0pt}
\setlength{\@dblfpsep}{8pt}
\setlength{\@dblfpbot}{0pt plus 1fil}
\begin{table*}[p]
\centering
{\small
\setlength{\tabcolsep}{5pt}
\renewcommand{\arraystretch}{0.975}
\begin{tabularx}{\textwidth}{@{}
  >{\raggedright\arraybackslash}p{1.85in}
  >{\raggedright\arraybackslash}X@{}}
\toprule
\textbf{Event type} &
\textbf{Description} \\
\midrule
\multicolumn{2}{@{}l}{\textbf{Hydrographic extremes}}\\
\addlinespace[2pt]
Marine heatwave &
Persistent surface warming above the local seasonal temperature climatology
defines a marine heatwave. Prolonged exposure imposes thermal stress, drives
organism mortality and habitat shifts, and disrupts fisheries and
aquaculture. \\
Marine cold spell &
During a marine cold spell, surface water remains anomalously cold relative to
the local seasonal temperature climatology. Cold stress, mortality,
displacement from suitable thermal habitat, and damage to
temperature-sensitive coastal ecosystems and aquaculture are documented
consequences. \\
High-salinity extreme &
Surface salinity occupies the upper tail of its local seasonal climatology.
The resulting osmotic stress and changes in upper-ocean stratification and
mixing disrupt salinity-sensitive organisms, particularly in coastal waters.
\\
Low-salinity extreme &
Unusually fresh surface water relative to the local seasonal salinity
climatology characterizes this event; associated effects include osmotic
stress, stronger surface stratification, reduced vertical exchange, and
shifts in habitat suitability. \\
\addlinespace[2pt]
\multicolumn{2}{@{}l}{\textbf{Dynamical extremes}}\\
\addlinespace[2pt]
Extreme current &
An extreme-current event consists of sustained, unusually strong surface
horizontal flow, irrespective of direction. It raises navigation and
offshore-operational risk, accelerates drifting objects and pollutant
transport, and enhances erosion or sediment resuspension in shallow waters.
\\
Extreme eddy &
Extreme eddies are tracked cyclonic or anticyclonic features with unusually
large peak amplitude for their polarity and hemisphere and a matching closed
sea-surface-height contour. Their redistribution of heat, salt, nutrients,
oxygen, and organisms can intensify compound extremes and alter productivity
and habitat conditions. \\
\addlinespace[2pt]
\multicolumn{2}{@{}l}{\textbf{Biogeochemical extremes}}\\
\addlinespace[2pt]
High-chlorophyll extreme &
Unusually high surface chlorophyll relative to the local seasonal climatology
serves as a proxy for elevated phytoplankton biomass and often marks bloom
conditions. Harmful or decaying blooms degrade water quality, deplete oxygen,
and affect fisheries and aquaculture. \\
Low-chlorophyll extreme &
A lower-tail chlorophyll anomaly relative to the local seasonal climatology
indicates reduced phytoplankton biomass. Associated reductions in primary
production weaken food-web support and biological carbon uptake. \\
High-nitrate extreme &
Nitrate-rich surface water relative to the local seasonal climatology defines
a high-nitrate extreme. When light and other nutrients are available, this
enrichment fuels excessive blooms and subsequent oxygen depletion. \\
Low-nitrate extreme &
Surface nitrate lies in the lower tail of its local seasonal climatology,
creating a nutrient-depleted state that constrains phytoplankton growth and
reduces primary production, food-web support, and biological carbon export. \\
High-primary-production extreme &
Enhanced biological carbon fixation relative to the local seasonal
climatology is expressed as unusually high surface net primary production. If
production outpaces grazing or export, biomass accumulation and decay increase
oxygen demand and alter food webs. \\
Low-primary-production extreme &
This event captures unusually low surface net primary production and therefore
suppressed biological carbon fixation relative to the local seasonal
climatology. Reduced production limits energy supply to higher trophic levels,
fisheries productivity, and biological carbon export. \\
High-oxygen extreme &
Surface dissolved oxygen reaches unusually high levels compared with the local
seasonal climatology. Although not generally hazardous in isolation, such
anomalies can reflect intense bloom activity and large diel oxygen swings that
precede rapid depletion. \\
Low-oxygen extreme &
An oxygen-poor surface anomaly relative to the local seasonal climatology
defines a low-oxygen extreme. Once absolute concentrations fall sufficiently
low, hypoxic stress causes habitat compression, impaired growth and
reproduction, mass mortality, and fisheries losses. \\
High-phosphate extreme &
Phosphate enrichment relative to the local seasonal climatology marks this
event. Given adequate light and other resources, it stimulates bloom
development and eutrophication, followed by oxygen loss during decay. \\
Low-phosphate extreme &
An unusually phosphate-depleted surface state relative to the local seasonal
climatology indicates nutrient limitation. This constraint restricts
phytoplankton growth, alters community composition, and reduces primary
production. \\
High-silicate extreme &
Surface waters are unusually silicate-rich relative to the local seasonal
dissolved-silicate climatology. This condition is not generally hazardous on
its own; when other conditions permit, it favors strong diatom blooms and
associated food-web or oxygen-demand changes. \\
Low-silicate extreme &
Silicate depletion relative to the local seasonal climatology shifts the
nutrient balance away from diatoms. The resulting constraint on diatom growth
favors non-siliceous taxa and alters food-web quality and carbon export. \\
\bottomrule
\end{tabularx}
}
\caption{\textbf{Descriptions and potential impacts of the ExtremeOceanBench
event types.} Each event is defined relative to its local seasonal
climatology. The listed impacts are context-dependent and are not implied by
every threshold crossing; \emph{high} and \emph{low} denote statistical tails,
not intrinsic hazard severity.}
\label{tab:event-definitions}
\end{table*}
\FloatBarrier
\endgroup
}
\makeatother

\subsection{Event Construction}
\label{app:event-construction-details}

Our construction follows the established statistical design for ocean
extremes: events are defined relative to a local, seasonally varying
climatology, assigned to an upper or lower distribution tail, and required to
persist. \citet{hobday2016hierarchical} formalized this design for marine
heatwaves, and \citet{gruber2021biogeochemical} extended the same principle to
biogeochemical variables and compound events. This provides the methodological
basis used here.

GLORYS12 and the Copernicus Global Ocean Biogeochemistry Hindcast are both
established in event-centered ocean studies. GLORYS12 has supported
marine-heatwave identification and comparisons with gridded SST products
~\cite{soontiens2025mhw,lal2026characterisation,chevillard2026sensitivity},
whereas the biogeochemical hindcast has supported analyses of compound
low-chlorophyll extremes and chlorophyll, nutrient, oxygen, and phytoplankton
responses~\cite{chen2023mhwlchl,li2025verticalchl,rigualhernandez2025mhw}.
Product assessments further compare both systems with assimilated or
independent observations and established climatologies
~\cite{lellouche2021glorys12,perruche2024bgcquid}.

We therefore use one fixed GLORYS12--biogeochemistry reference pair for every
forecasting system and lead time, while treating it as a spatially complete
reference rather than observation-perfect ground truth. For eddies, persistent
META3.2exp NRT trajectories provide the object identities and are cross-matched
to GLORYS12~\cite{pegliasco2022meta,ssalto2022meta32nrt}. Reference periods,
threshold estimators, smoothing, persistence, and matching rules are held fixed
throughout the benchmark so that differences among forecasts are not caused by
changing event definitions.

For the 17 gridded non-eddy event types, daily surface fields are thresholded
against local seasonal climatologies. At one grid cell, $X_y(d)$ is the
relevant variable in reference year $y$ on calendar day $d$ (the grid-cell
index is omitted):
\begin{equation}
\begin{aligned}
P_r(d)
  &=\operatorname{Percentile}_r
    \left\{X_y(d)\right\}_{y=1993}^{2023},
    &r&\in\{5,95\},\\
\widetilde P_r(d)
  &=\frac{1}{31}\sum_{k=-15}^{15}P_r(d+k).
\end{aligned}
\label{eq:percentile-climatology}
\end{equation}
Here $P_r$ uses the nearest-rank estimator and $d+k$ is circular on a 366-day
axis. On target day $t$, high and low cells satisfy
$X_t\geq\widetilde P_{95}(d_t)$ and $X_t\leq\widetilde P_5(d_t)$,
respectively. A crossing must persist for at least five consecutive days;
qualifying runs separated by at most two days are bridged.

\noindent\textbf{Spatiotemporal object assembly.}\quad
Retained cells form daily mask $M_t$. Cells that touch along an edge or corner
are grouped into connected regions. Regions on consecutive days are linked
when their footprints overlap or touch. If a region divides or two regions
join, the connected portions remain within the same candidate object.
For object $e$, $A_{e,t}=\sum_{i\in e_t}a_i$ sums its cell areas. Each maximal
run with $A_{e,t}\geq1{,}000~\mathrm{km}^2$ is retained only if it lasts at
least 10 consecutive days; distinct qualifying runs are separate events.

\begin{algorithm}[H]
\caption{\textbf{Gridded extreme-event construction.}}
\label{alg:gridded-event-construction}
\footnotesize
\begin{algorithmic}[1]
\REQUIRE Daily fields $X_t$, local thresholds, and cell areas $a_i$
\ENSURE Retained event catalog $\mathcal{E}$
\STATE Form daily masks $M_t$ using $\widetilde P_5$ or $\widetilde P_{95}$
\STATE Keep cellwise runs lasting $\geq 5$ days; bridge gaps of $\leq 2$ days
\STATE Group edge- or corner-touching cells in each $M_t$
\STATE Link overlapping or touching regions on consecutive days
\FOR{each candidate object $e$}
  \STATE Compute $A_{e,t}=\sum_{i\in e_t} a_i$
  \STATE Find maximal consecutive runs with $A_{e,t}\geq 1{,}000~\mathrm{km}^2$
  \STATE Add each run lasting $\geq 10$ days and its attributes to $\mathcal{E}$
\ENDFOR
\end{algorithmic}
\end{algorithm}

\clearpage
\eventDescriptionsTable
\clearpage

\noindent\textbf{Extreme-eddy construction.}\quad
Extreme eddies use daily META3.2exp NRT trajectories rather than grid masks;
amplitude is an SSH-derived measure of eddy strength
~\cite{pegliasco2022meta}. The P95 reference distribution is formed from
observed, quality-controlled META records during 2018--2023, separately for
each polarity, calendar month, and signed $10^\circ$ latitude band. Eligible
records satisfy $2^\circ\leq|\phi|\leq85^\circ$, speed radius between 10 and
300~km, and effective-contour shape error no greater than 55\%. A local P95 is
used when its group contains at least 500 records; otherwise the estimator
first pools the same polarity, month, and hemisphere and, if necessary, falls
back to the polarity-wide P95. A candidate is a forecast-aligned 10-day window
within a same-track, consecutive above-threshold episode. Candidate windows
are checked against same-polarity GLORYS12 SSH objects over Days~1--10.
For each check, the META center and effective
contour are paired with the same-polarity GLORYS12 SSH object having the
largest intersection over union (IoU), with center distance breaking ties.
The window is retained only if every match has center distance at most 100~km
and IoU at least 0.50; at most one window represents each META track.

\begin{algorithm}[H]
\caption{\textbf{Extreme-eddy event construction.}}
\label{alg:eddy-event-construction}
\footnotesize
\begin{algorithmic}[1]
\REQUIRE META tracks and daily GLORYS12 SSH for Days~1--10
\ENSURE Retained extreme-eddy catalog $\mathcal{E}_{\mathrm{eddy}}$
\STATE Filter observed META records using the stated quality rules
\FOR{each polarity, month, and signed $10^\circ$ latitude band}
  \STATE Estimate the 2018--2023 amplitude P95; apply fallbacks if $n<500$
\ENDFOR
\STATE Find 2024 same-track above-P95 episodes lasting $\geq10$ days
\FOR{each forecast-aligned window $w$ and each $\ell=1,\ldots,10$}
  \STATE Retrieve the META center and effective contour on Day $\ell$
  \STATE Detect same-polarity closed GLORYS12 SSH contours
  \STATE Select the largest-IoU contour, breaking ties by center distance
  \STATE Reject $w$ if distance $>100$ km or IoU $<0.50$
\ENDFOR
\end{algorithmic}
\end{algorithm}

\label{app:event-object-attributes}
\noindent\textbf{Recorded attributes.}\quad
Each retained gridded object $e$ stores inclusive duration, maximum area
$\max_t A_{e,t}$, area-weighted daily centroids, and a normalized attribute
score. Each eddy stores its above-threshold duration, daily trajectory, and
the maximum over Days~1--10 of $\pi\bar r_{e,t}^{2}$, where $\bar r_{e,t}$
is the mean of the matched META and GLORYS12 speed radii. Let $D_e$ denote the
nonnegative tail-oriented departure from the relevant local climatology. It is
computed from local z-scores for temperature, salinity, and current speed,
from the archived 31-day-smoothed seasonal anomaly for biogeochemical
variables, and from the mean P95-relative amplitude excess over Days~1--10 for
eddies. The recorded score is
\begin{equation}
I_e
=
\frac{D_e}{\max\!\left[Q_{0.75}(D)-Q_{0.25}(D),\epsilon\right]},
\label{eq:normalized-intensity}
\end{equation}
where the quartiles of $D$ are computed within the same event type and tail,
or within the same eddy polarity; $\epsilon$ prevents division by zero. The
dimensionless $I_e$ is used only for ranking within that group.

\section{Evaluated Forecasting Systems}
\label{app:forecast-systems}

The main paper briefly introduces one operational physics-based system and
three open-source AI forecasting systems. This appendix provides their full
model configurations, required inputs, forecast modes, and the two input
protocols used in the benchmark.

\begin{table*}[!t]
\centering
\footnotesize
\setlength{\tabcolsep}{2.4pt}
\renewcommand{\arraystretch}{1.12}
\begin{tabularx}{\textwidth}{@{}l l l >{\raggedright\arraybackslash}X c >{\raggedright\arraybackslash}p{1.18in} c@{}}
\toprule
\textbf{Model} & \textbf{Type} & \textbf{Forecast mode} &
\textbf{Initialization and forcing} & \textbf{Horizontal res.} &
\textbf{Vertical levels / depth} & \textbf{Max. lead} \\
\midrule
GLO12v4 & Physics-based & Sequential &
Own analysis cycle + IFS HRES & $1/12^\circ$ &
50 levels (0.49--5,728\,m) & 10 days \\
XiHe & AI-based & Direct &
GLO12v4 + IFS surface winds & $1/12^\circ$ &
23 levels (0.494--643.57\,m) & 10 days \\
WenHai & AI-based & Autoregressive &
GLO12v4 + IFS surface meteorology and radiation & $1/12^\circ$ &
23 levels (0.494--643.57\,m) & 10 days \\
LangYa & AI-based & Direct &
GLO12v4 + IFS pressure-level and surface atmosphere & $1/12^\circ$ &
32 levels (0.494--${\sim}$541\,m) & 7 days \\
\bottomrule
\end{tabularx}
\caption{Summary of the forecasting systems evaluated in ExtremeOceanBench.
Direct models predict each requested lead independently, whereas autoregressive
models advance iteratively from previous outputs; GLO12v4 is integrated
sequentially by its numerical forecast cycle. The table reports the
operational-like configuration used in the primary comparison.}
\label{tab:forecast-systems}
\end{table*}

\subsection{Physics-Based Model}

\noindent\textbf{GLO12v4.}\quad GLO12v4 is the operational, physics-based baseline distributed through the
Copernicus Marine Global Ocean Physics Analysis and Forecast
product~\cite{copernicus2026glo12}. It uses a global $1/12^\circ$ NEMO
configuration with 50 full-depth vertical levels. Unlike the three
data-driven systems, GLO12v4 advances the assimilative ocean analysis by
numerically integrating the prognostic equations under ECMWF IFS HRES
atmospheric forcing; consequently, it has an operational product cycle rather
than a neural-network checkpoint. The evaluation includes daily-mean GLO12v4
forecast fields through Day~10.

\subsection{AI Models}

\noindent\textbf{XiHe.}\quad XiHe is a $1/12^\circ$ hierarchical Transformer designed for global,
eddy-resolving ocean prediction~\cite{wang2024xihe}. Its public release uses
temperature, salinity, zonal and meridional currents at 23 selected levels
between 0.494 and 643.57\,m, together with sea-surface height, sea-surface
temperature, and 10-m zonal and meridional winds. Forecasts are direct rather
than autoregressive: separate upper- and deeper-ocean ONNX networks are
released for each lead from Day~1 to Day~10. In the evaluated configuration,
XiHe uses GLO12v4 ocean initial states and IFS surface winds, and each requested
lead is scored independently.

\medskip
\noindent\textbf{WenHai.}\quad WenHai is a $1/12^\circ$ Swin-Transformer forecasting system augmented with
air--sea bulk-formula information~\cite{cui2025forecasting}. It represents
temperature, salinity, zonal and meridional currents at the same 23 upper-ocean
levels as XiHe and includes sea-surface height. Its atmospheric predictors are
10-m winds, mean sea-level pressure, 2-m air and dew-point temperatures, mean
total precipitation rate, net surface solar radiation, and downward surface
thermal radiation. WenHai predicts a one-day ocean-state increment and is
iterated autoregressively to Day~10. The authors release a single
WenHai.onnx checkpoint and the associated inference code.

\medskip
\noindent\textbf{LangYa.}\quad LangYa is a $1/12^\circ$ time-conditioned Transformer that represents
temperature, salinity, and horizontal currents on 32 levels from 0.494 to
approximately 541\,m~\cite{yang2024langya}. Its native atmospheric context
contains pressure-level winds, air temperature, and relative humidity from
1000 to 200\,hPa, supplemented by 10-m winds, sea-surface temperature, and
mean sea-level pressure. A lead-time embedding allows one
langya\_v1.tar checkpoint to issue direct, single-pass forecasts from
Day~1 to Day~7. Days~8--10 are therefore reported as unavailable rather than
extrapolated. The evaluated configuration includes sea-surface height together
with the four three-dimensional ocean variables so that the five common
benchmark outputs can be scored. Table~\ref{tab:forecast-systems} summarizes the comparable settings.

\medskip
\noindent\textbf{Operational-like and reanalysis-based configurations.}\quad
\label{app:initialization-configurations}

The primary, operational-like configuration uses GLO12v4 nowcasts as the ocean
initial state for each data-driven system and IFS forecasts as the atmospheric
inputs required by that system, following the input protocol described
in~\cite{elaouni2025oceanbench}. GLO12v4 retains its own
operational analysis/forecast cycle. The reanalysis-based diagnostic replaces
the ocean initial state with GLORYS12 and the atmospheric inputs with
ERA5. Thus, this diagnostic changes the complete input pipeline and is not
interpreted as an isolated initialization experiment. Forecast dates, lead
times, common outputs, and verification procedures are held fixed whenever
both configurations are available.

\medskip
\noindent\textbf{Forecast initialization dates and lead times.}\quad
\label{app:forecast-dates}

The benchmark uses 52 weekly initialization dates from 3 January to
25 December 2024. Day~1 denotes the first valid forecast date rather than the
initialization timestamp. The valid-date range is therefore 4 January 2024 to
4 January 2025 for GLO12v4, XiHe, and WenHai, which are evaluated through
Day~10; for LangYa, evaluated through Day~7, it ends on 1 January 2025. The
five common forecast variables are potential temperature, salinity, zonal
current, meridional current, and sea-surface height. Their native vertical
grids contain 50 levels for GLO12v4, 23 for XiHe and WenHai, and 32 for LangYa;
diagnostics use the mutually available depths required by each experiment
rather than extrapolating missing layers.

\section{Evaluation Metrics and Implementation}
\label{app:evaluation-details}

\subsection{Event Region Forecast Accuracy}
\label{app:forecast-accuracy-metrics}

\noindent\textbf{Event-region scores.}\quad For reference event $e$, let $\mathcal{M}_e$ be the union of its reference
footprints over all evaluated lead times. At lead $\ell$, the valid subset
$\mathcal{V}_{e,\ell}\subseteq\mathcal{M}_e$ contains the cells shared by the
forecast and reference fields, and $w_i=\cos(\phi_i)$ is the latitude weight.
For model $m$, let $\widehat{y}_{m,\ell,i}$ and $y_{\ell,i}$ denote the
forecast and reference values, respectively, at grid cell $i$. Event-region
RMSE and signed bias are
\begin{equation}
r_{e,m,\ell}
=
\left[
\frac{\sum_{i\in\mathcal{V}_{e,\ell}}
w_i(\widehat{y}_{m,\ell,i}-y_{\ell,i})^2}
{\sum_{i\in\mathcal{V}_{e,\ell}}w_i}
\right]^{1/2},
\label{eq:event-rmse}
\end{equation}
\begin{equation}
b_{e,m,\ell}
=
\frac{\sum_{i\in\mathcal{V}_{e,\ell}}
w_i(\widehat{y}_{m,\ell,i}-y_{\ell,i})}
{\sum_{i\in\mathcal{V}_{e,\ell}}w_i}.
\label{eq:event-bias}
\end{equation}
Positive bias denotes overprediction in the variable's native signed
coordinate; for zonal and meridional currents it denotes eastward and
northward bias, respectively.

\medskip
\noindent\textbf{Aggregation.}\quad
\label{app:forecast-aggregation}
Let $\mathcal{E}_c$ be the set of events of type $c$,
$N_c=|\mathcal{E}_c|$, and $C$ the number of evaluated event types. The
primary benchmark first averages event-wise scores within each event type,
\begin{equation}
R_{c,m,\ell}
=
\frac{1}{N_c}\sum_{e\in\mathcal{E}_c}r_{e,m,\ell},
\label{eq:event-equal}
\end{equation}
and then applies an equal-class macro average,
\begin{equation}
\overline{R}_{m,\ell}=\frac{1}{C}\sum_{c=1}^{C}R_{c,m,\ell}.
\label{eq:class-equal}
\end{equation}
This prevents large events and frequent classes from dominating the benchmark.
The detailed event-type curves additionally report grid-pooled RMSE,
\begin{equation}
R^{\mathrm{pool}}_{c,m,\ell}
=
\left[
\frac{\sum_{e\in\mathcal{E}_c}\sum_{i\in\mathcal{V}_{e,\ell}}
w_i(\widehat{y}_{m,\ell,i}-y_{\ell,i})^2}
{\sum_{e\in\mathcal{E}_c}\sum_{i\in\mathcal{V}_{e,\ell}}w_i}
\right]^{1/2}.
\label{eq:grid-pooled}
\end{equation}
Event-equal and grid-pooled scores answer different questions and are not
interchanged in the main comparisons.

\subsection{Physical Consistency Diagnostics}

\noindent\textbf{Surface density gradient.}\quad
\label{app:density-gradient}
Practical salinity and potential temperature are converted to TEOS-10
potential-density anomaly $\sigma_0$. The diagnostic field is
$G_\rho=\sqrt{(\partial_x\sigma_0)^2+(\partial_y\sigma_0)^2}$, and the reported
score is the area-weighted RMSE between forecast and reference $G_\rho$ fields.
Values poleward of $85^\circ$ are excluded.

\medskip
\noindent\textbf{Velocity structure function error.}\quad
\label{app:velocity-structure-function}
For horizontal separation $r$, the second-order vector velocity structure
function is
\begin{equation}
\begin{aligned}
S_2(r)=\big\langle&
[u(\mathbf{x}+\mathbf{r})-u(\mathbf{x})]^2\\
&+[v(\mathbf{x}+\mathbf{r})-v(\mathbf{x})]^2
\big\rangle_{\mathbf{x},\,|\mathbf{r}|=r}.
\end{aligned}
\label{eq:vsf}
\end{equation}
Eight logarithmically spaced separation bins between 100 and 500~km are sampled
along four directions. Velocity structure function error is the RMSE of
$\log_{10}S_2^{\mathrm{forecast}}(r)-\log_{10}S_2^{\mathrm{reference}}(r)$
over valid separation bins.

\medskip
\noindent\textbf{Mixed-layer depth.}\quad
\label{app:mixed-layer-depth}
Mixed-layer depth is the first depth at which potential density exceeds its
near-surface reference value by $0.03~\mathrm{kg\,m^{-3}}$. Profiles without a
valid threshold crossing are excluded. The reported score is the area-weighted
RMSE between forecast and reference mixed-layer depths.

\medskip
\noindent\textbf{Geostrophic residuals.}\quad
\label{app:geostrophic-residuals}
Using sea-surface height $\eta$, gravitational acceleration $g$, and the
Coriolis parameter $f$, geostrophic velocity is
\begin{equation}
u_g=-\frac{g}{f}\partial_y\eta,
\qquad
v_g=\frac{g}{f}\partial_x\eta.
\label{eq:geostrophic-velocity}
\end{equation}
The diagnostic fields are $u_o-u_g$ and $v_o-v_g$, and their forecast errors
are scored using area-weighted RMSE. Latitudes within $5^\circ$ of the equator
and poleward of $85^\circ$ are excluded.

\subsection{Extreme-Event Verification and Implementation}
\label{app:event-verification-implementation}

\noindent\textbf{Hydrographic events.}\quad
\label{app:hydrographic-verification}
For temperature and salinity extremes, the same reference-climatology P5/P95
thresholds used to construct the event catalog are applied to each forecast.
Let TP, FP, and FN denote the area-weighted true-positive, false-positive, and
false-negative grid-event support. The scores are
\begin{equation}
\begin{aligned}
\mathrm{CSI}&=\frac{\mathrm{TP}}{\mathrm{TP}+\mathrm{FP}+\mathrm{FN}},
&
\mathrm{POD}&=\frac{\mathrm{TP}}{\mathrm{TP}+\mathrm{FN}},\\
\mathrm{FAR}&=\frac{\mathrm{FP}}{\mathrm{TP}+\mathrm{FP}}.
\end{aligned}
\label{eq:event-verification}
\end{equation}
Higher CSI and POD indicate better verification performance, whereas lower FAR
is better.

\medskip
\noindent\textbf{Extreme eddy matching.}\quad
\label{app:eddy-verification}
A forecast eddy is eligible for a strict match when it has the same polarity as
the reference eddy, its center distance is no greater than 100~km, and the
intersection over union of their effective contours is at least 0.50. Track
success rate is the fraction of reference objects with a strict match.
Displacement error, amplitude error, signed amplitude bias, and peak
tangential-velocity error are evaluated over successful matches.

\medskip
\label{app:implementation-details}
\noindent\textbf{Implementation and computational details.}\quad
Forecast and reference fields are aligned by valid date, common evaluation
grid, and physical units before scoring. A score uses only cells for which the
reference and every forecast field required by that diagnostic are finite;
missing values are not imputed. The same reference-event cohorts and fixed
event masks are used across models at a given lead time. These rules prevent
model-dependent sample selection and keep the reported comparisons
deterministic.

\newcommand{\regionalVariabilityBlock}{%
\suppfigure
{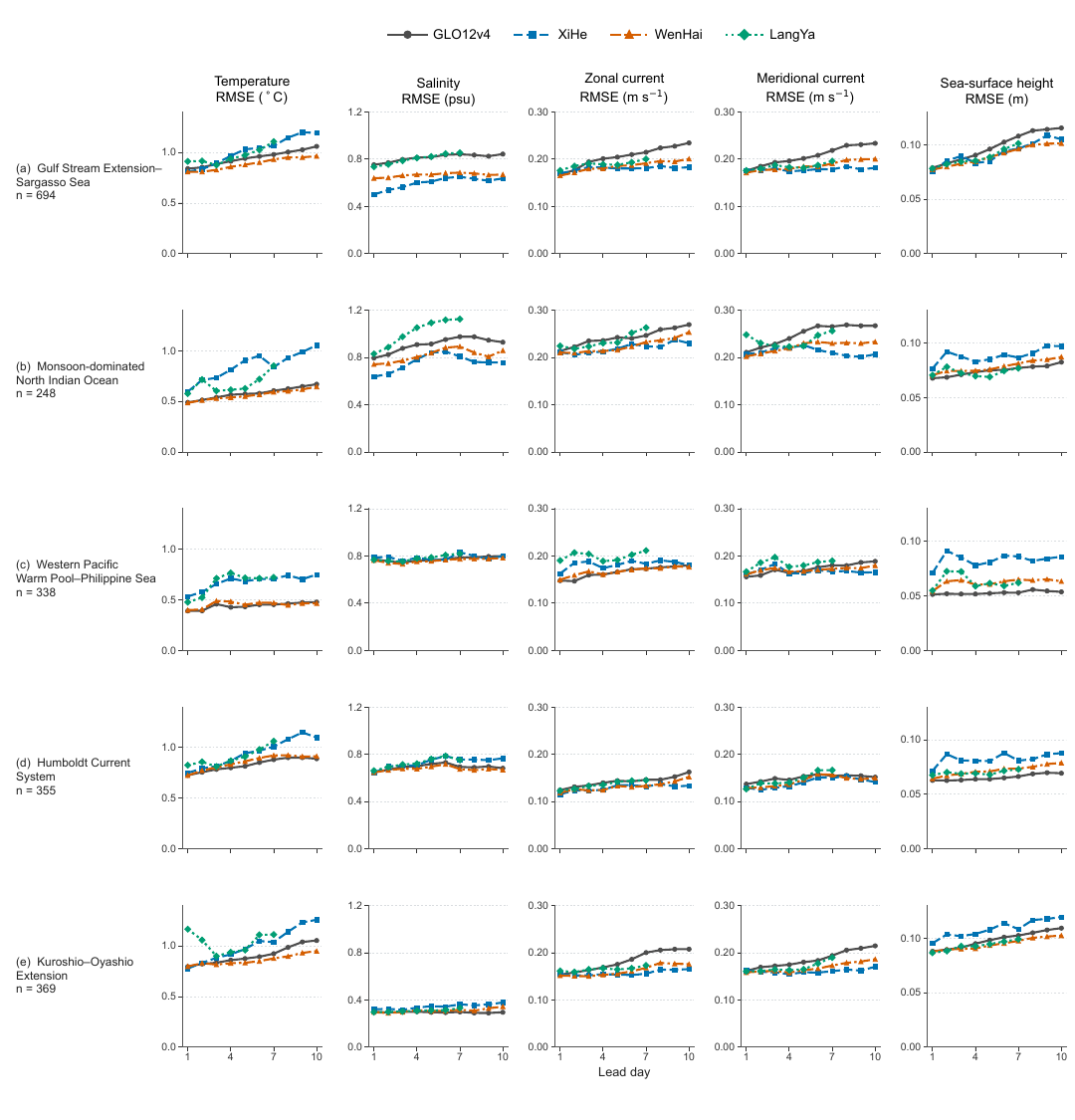}
{Five-region all-event RMSE trajectories for temperature, salinity, zonal current, meridional current, and sea-surface height. Regional names follow Fig.~\ref{fig:regional-hotspot-map}.}
{fig:five-region-all-event-rmse}
}

\newcommand{\seasonalVariabilityBlock}{%
\suppsectionlabeledfigure
{Seasonal Variability}
{app:seasonal-variability}
{Seasonal robustness is evaluated for December--February, March--May, June--August, and September--November in the global domain and separately within the Northern and Southern Hemispheres.}
{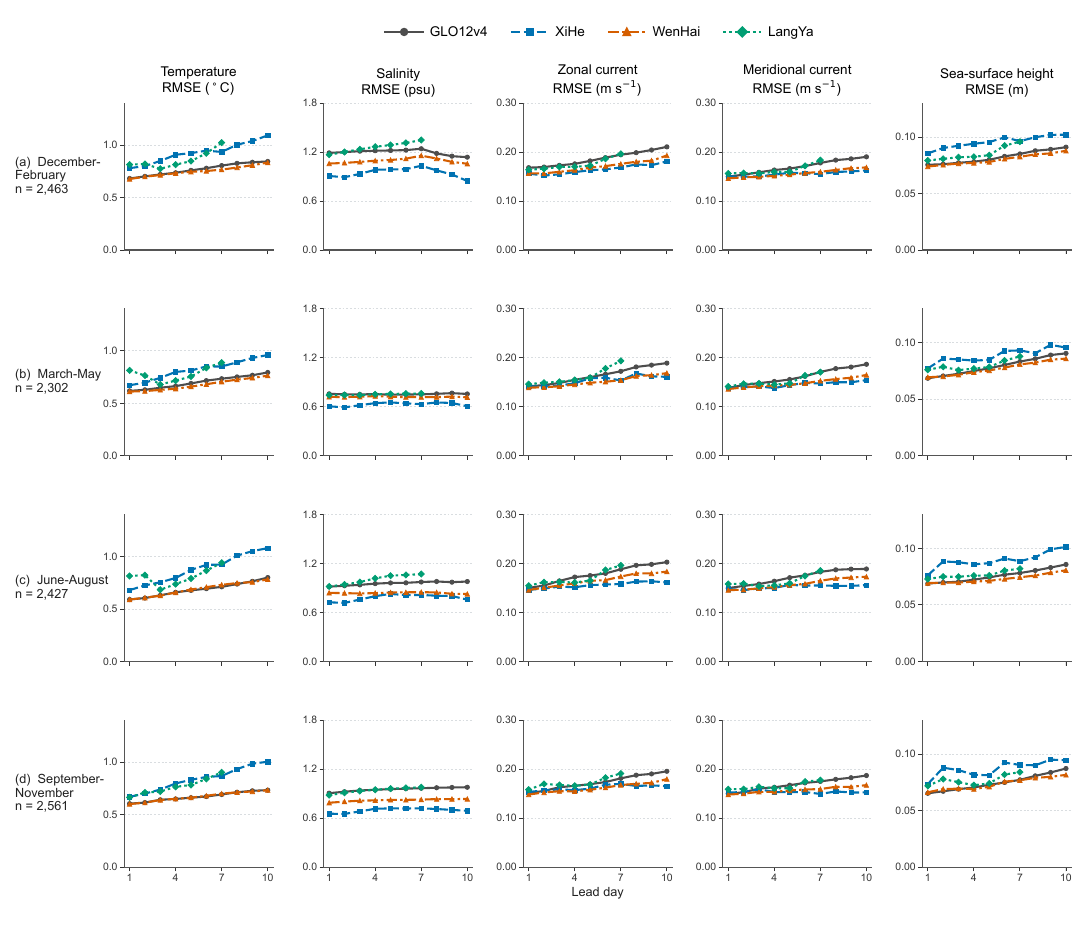}
{Global RMSE trajectories for December--February, March--May, June--August, and September--November.}
{fig:global-calendar-season-rmse}

\suppfigure
{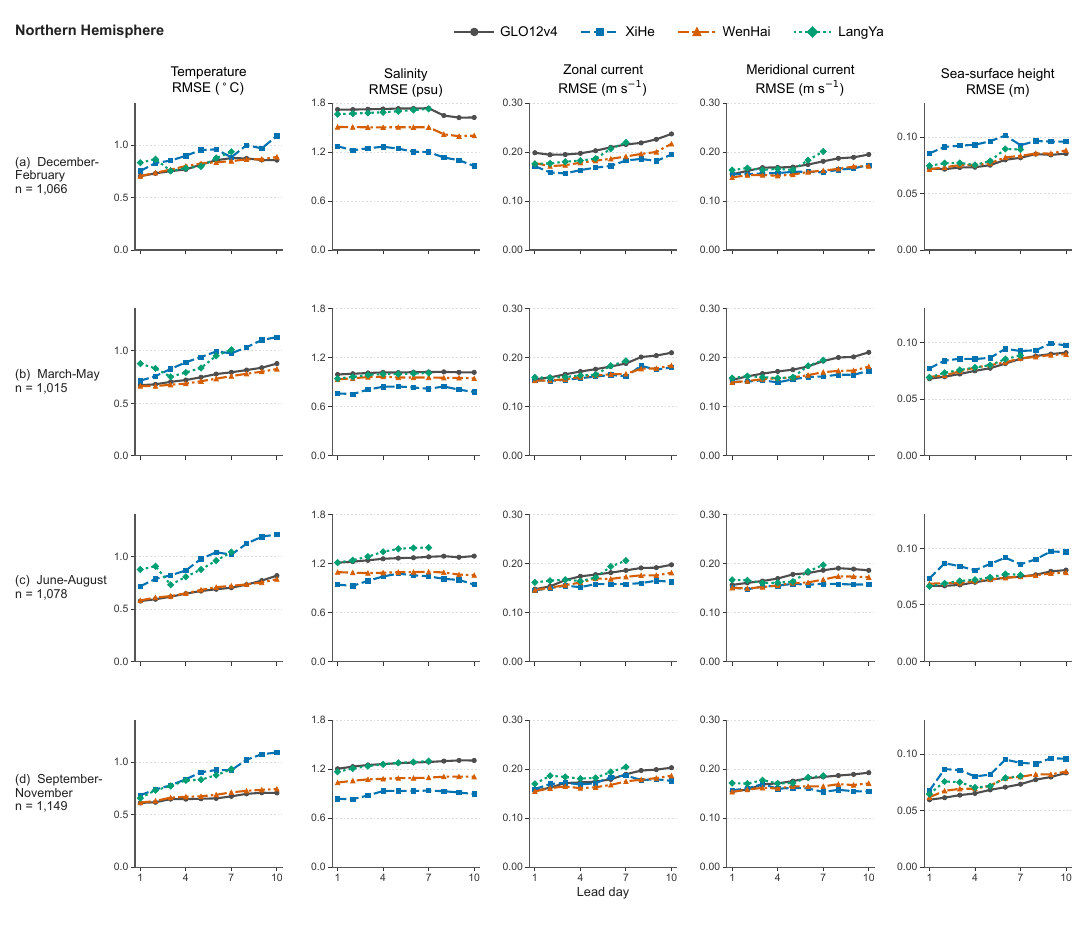}
{Northern Hemisphere RMSE trajectories for December--February, March--May, June--August, and September--November.}
{fig:northern-hemisphere-season-rmse}

\suppfigure
{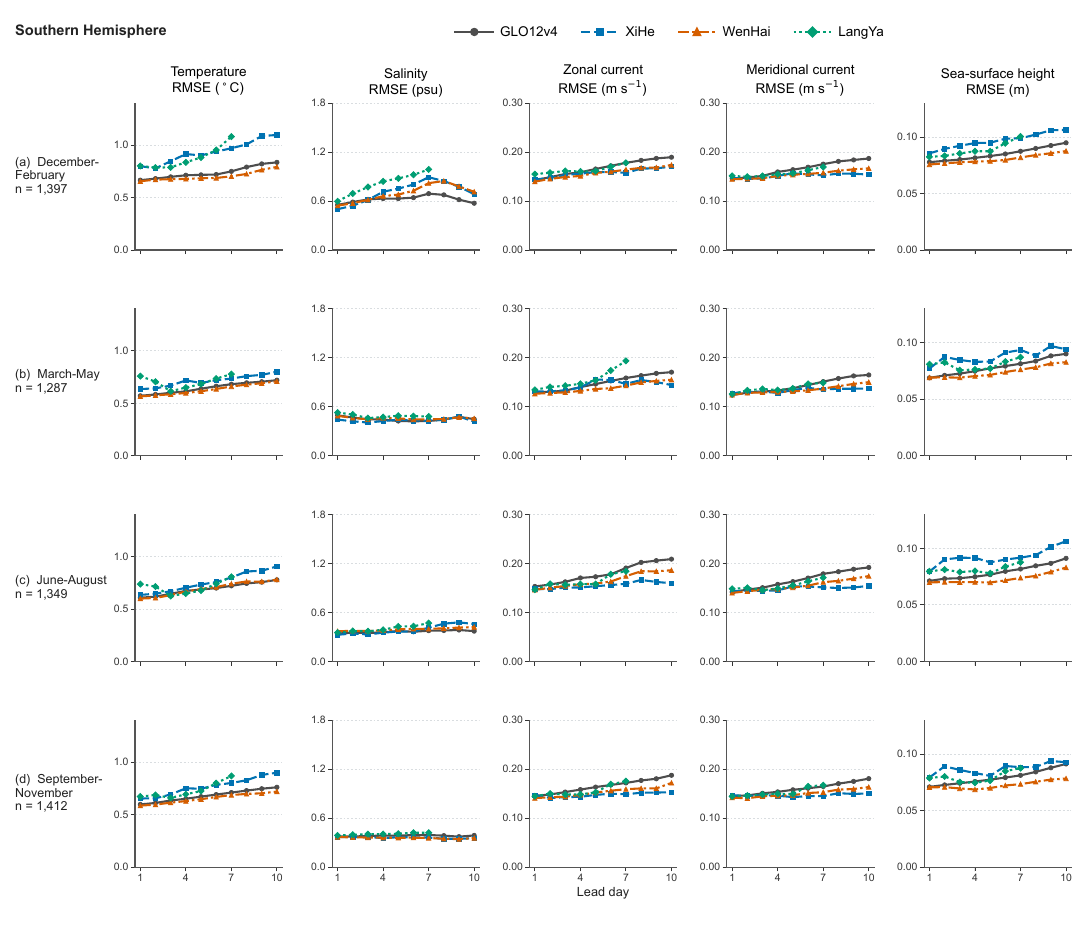}
{Southern Hemisphere RMSE trajectories for December--February, March--May, June--August, and September--November.}
{fig:southern-hemisphere-season-rmse}
}

\newcommand{\forecastAccuracyBlock}{%

\begin{figure*}[p]
\centering
\supppanelmark{a}
\includegraphics[width=0.98\textwidth,height=0.355\textheight,keepaspectratio]
{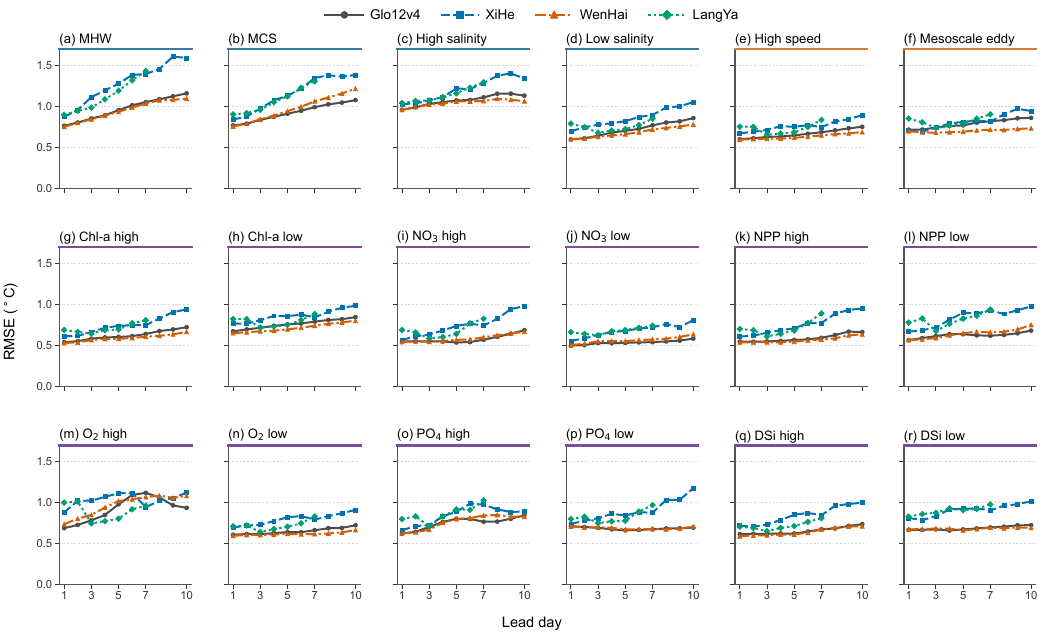}
\par\vspace{2pt}
\supppanelmark{b}
\includegraphics[width=0.98\textwidth,height=0.355\textheight,keepaspectratio]
{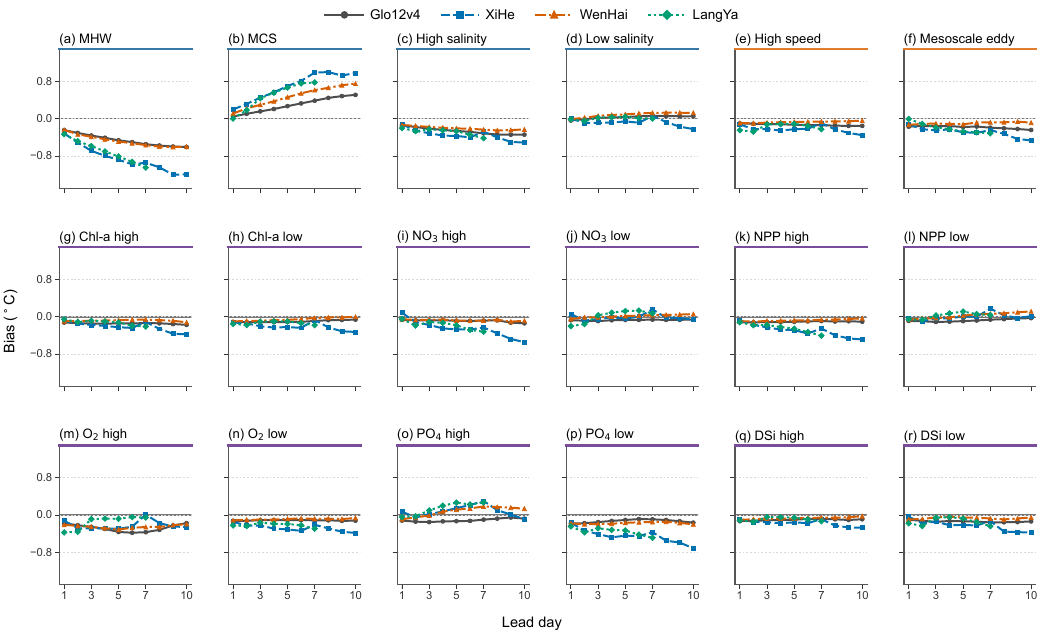}
\caption{Lead-time evolution of grid-pooled event-region temperature error across the 18 extreme-event types. Panel~(a) shows the RMSE trajectories, and panel~(b) shows the signed-bias trajectories.}
\label{fig:supply-temperature-rmse}
\label{fig:supply-temperature-bias}
\end{figure*}

\suppfigurestackpair
{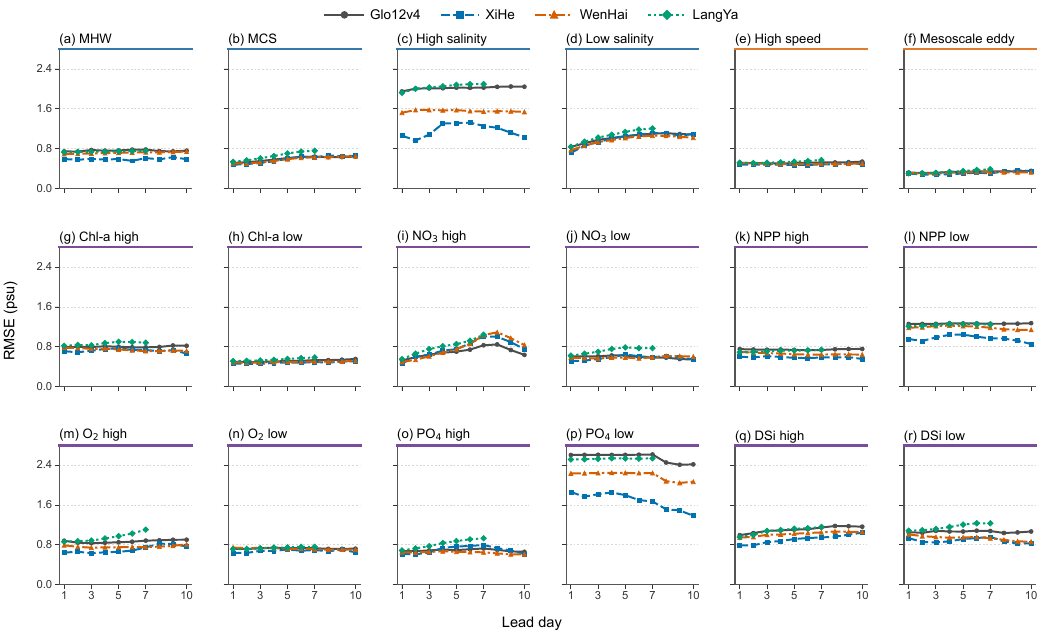}
{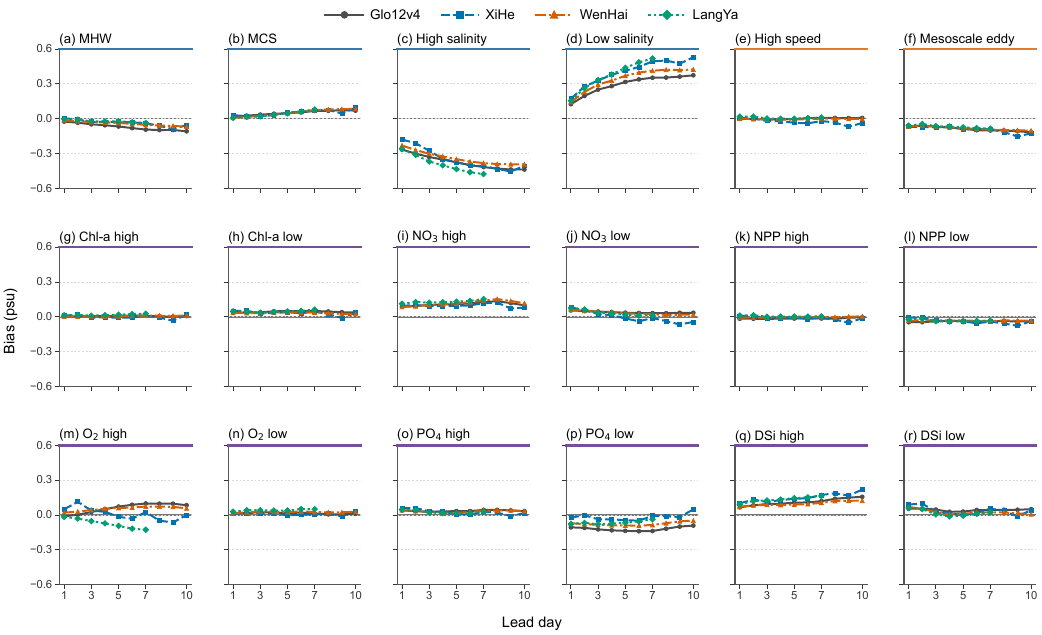}
{Lead-time evolution of grid-pooled event-region salinity error across the 18 extreme-event types. Panel~(a) shows the RMSE trajectories, and panel~(b) shows the signed-bias trajectories.}
{fig:supply-salinity-rmse}
{fig:supply-salinity-bias}

\suppfigurestackpair
{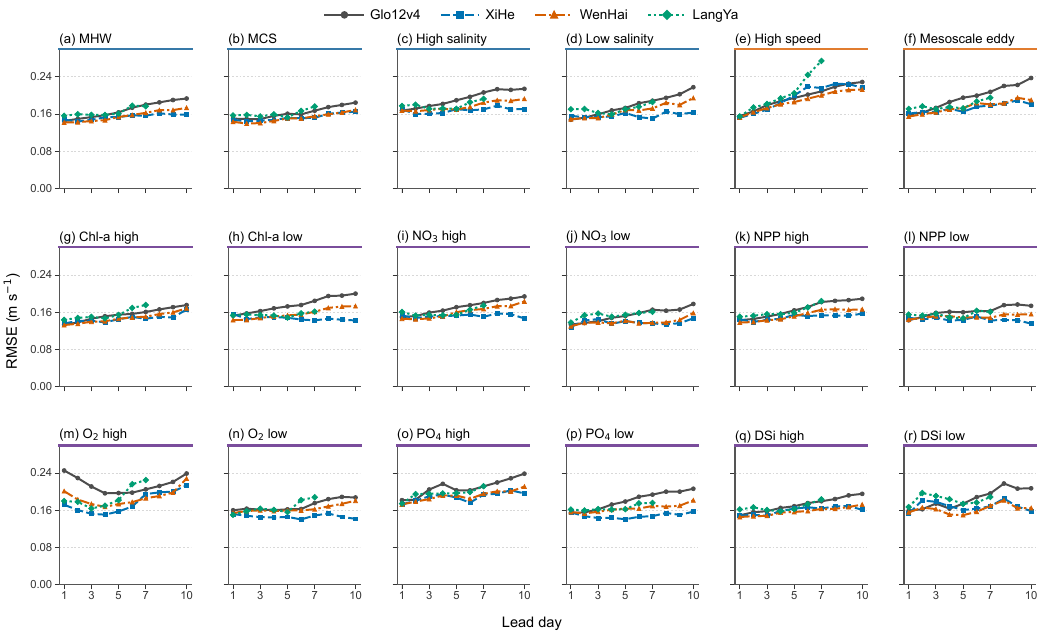}
{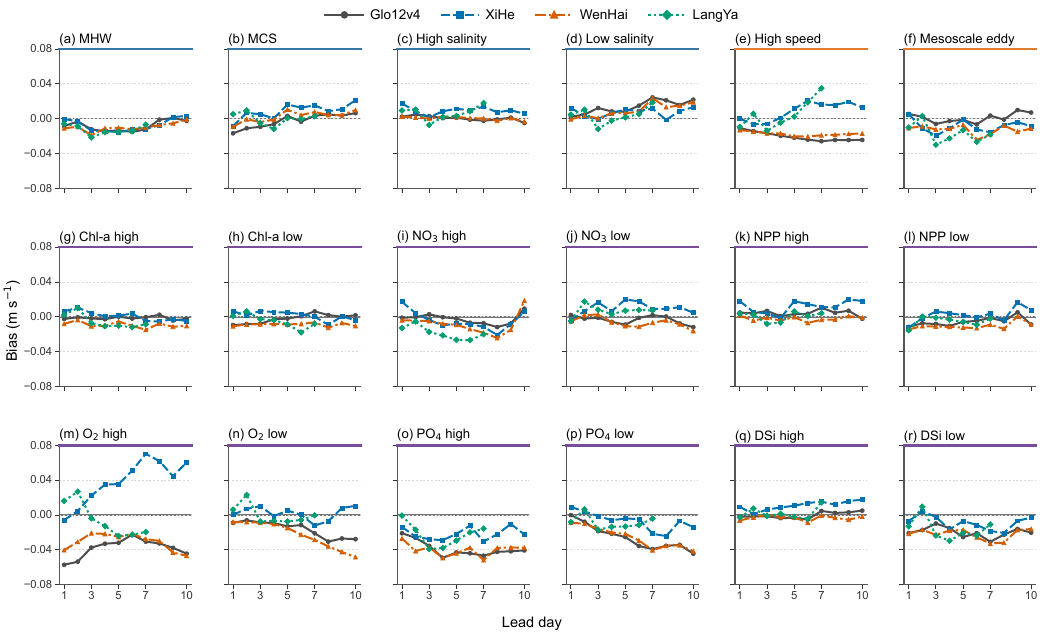}
{Lead-time evolution of grid-pooled event-region zonal-current error across the 18 extreme-event types. Panel~(a) shows the RMSE trajectories, and panel~(b) shows the signed-bias trajectories.}
{fig:supply-zonal-current-rmse}
{fig:supply-zonal-current-bias}

\suppfigurestackpair
{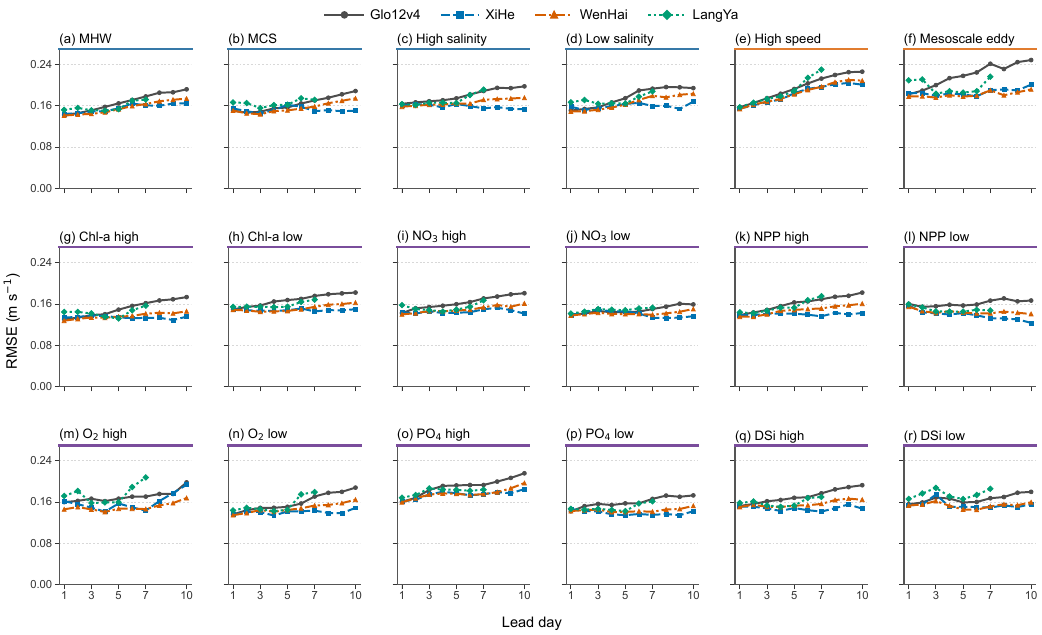}
{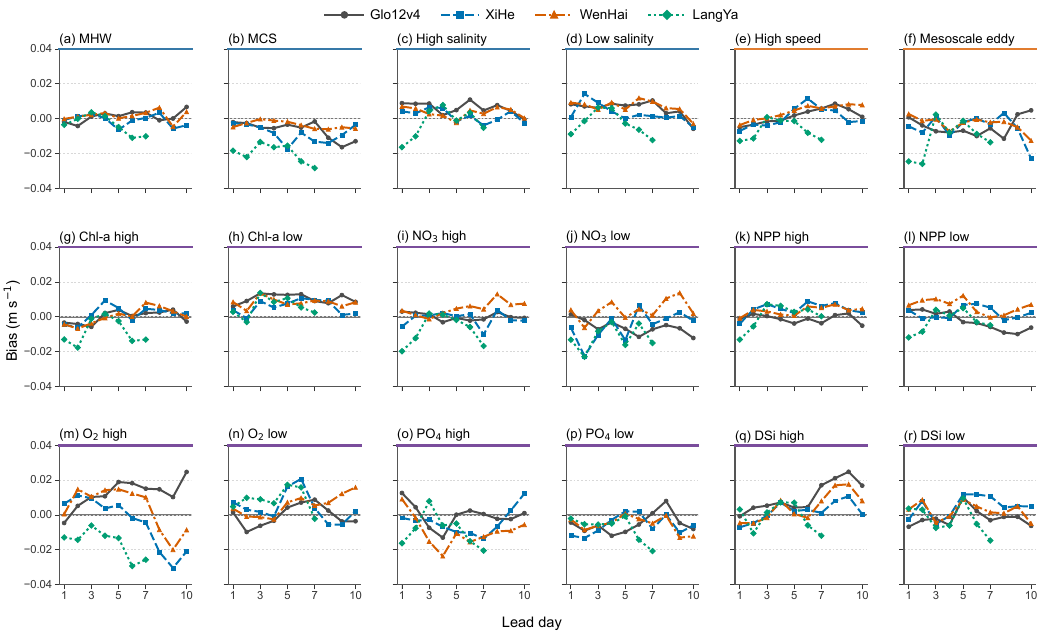}
{Lead-time evolution of grid-pooled event-region meridional-current error across the 18 extreme-event types. Panel~(a) shows the RMSE trajectories, and panel~(b) shows the signed-bias trajectories.}
{fig:supply-meridional-current-rmse}
{fig:supply-meridional-current-bias}

\suppfigurestackpair
{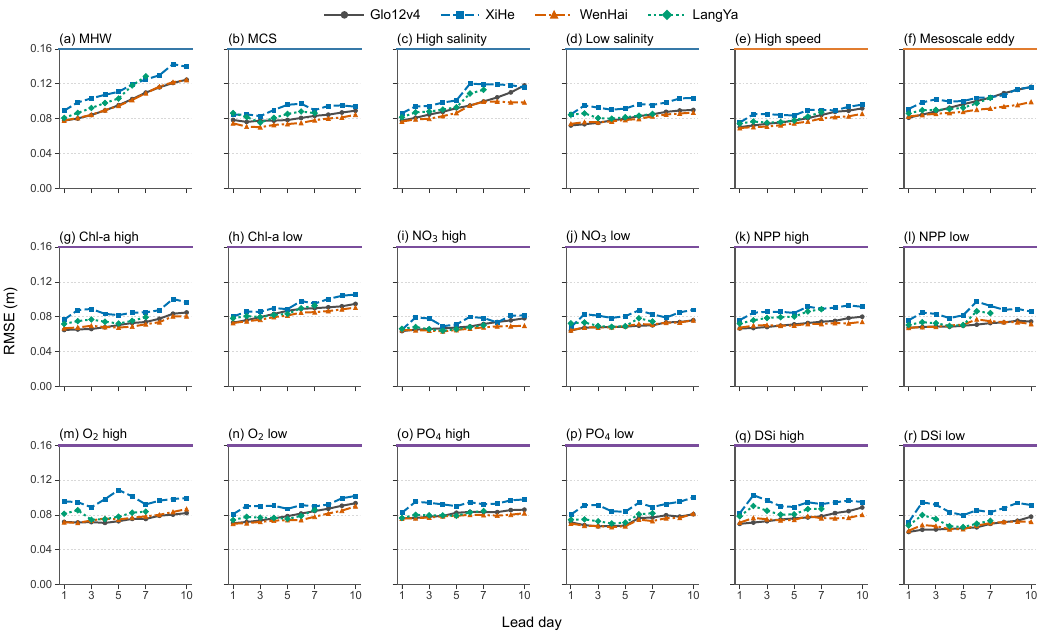}
{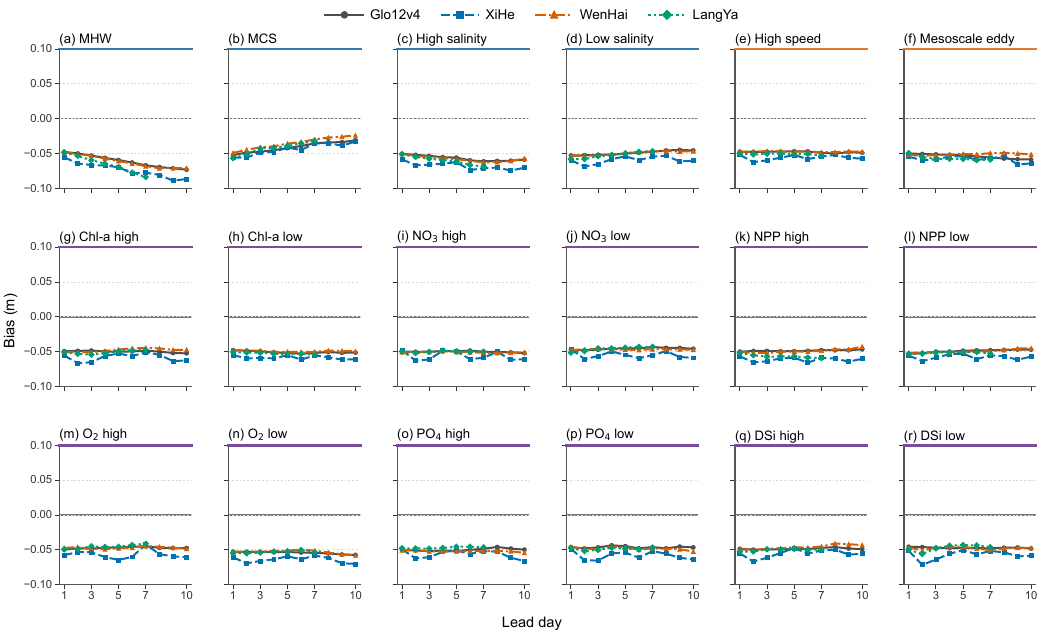}
{Lead-time evolution of grid-pooled event-region sea-surface-height error across the 18 extreme-event types. Panel~(a) shows the RMSE trajectories, and panel~(b) shows the signed-bias trajectories.}
{fig:supply-sea-surface-height-rmse}
{fig:supply-sea-surface-height-bias}
}

\newcommand{\reanalysisInitializationBlock}{%
\suppsectionstackpair
{Reanalysis-Based Configuration Results}
{app:reanalysis-input-results}
{Figures~\ref{fig:reanalysis-temperature-rmse}--\ref{fig:reanalysis-sea-surface-height-bias} report matched-valid reanalysis-input results for XiHe and WenHai using GLORYS12 ocean states and ERA5 forcing. The same fixed event cohorts, Day-1--10 union regions, valid dates, and latitude weighting are retained. Of 180 model--event-type--variable RMSE trajectories, 178 increase from Day~1 to Day~10; WenHai is lower than XiHe in 896 of 900 matched comparisons. These comparisons diagnose sensitivity to the complete input pipeline rather than an isolated causal effect of initialization.}
{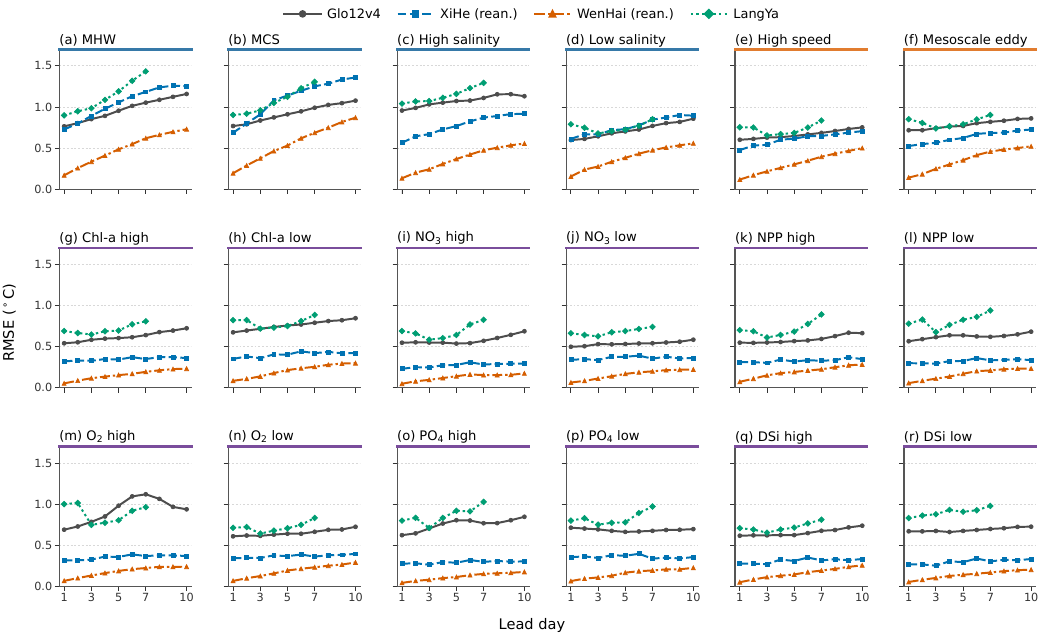}
{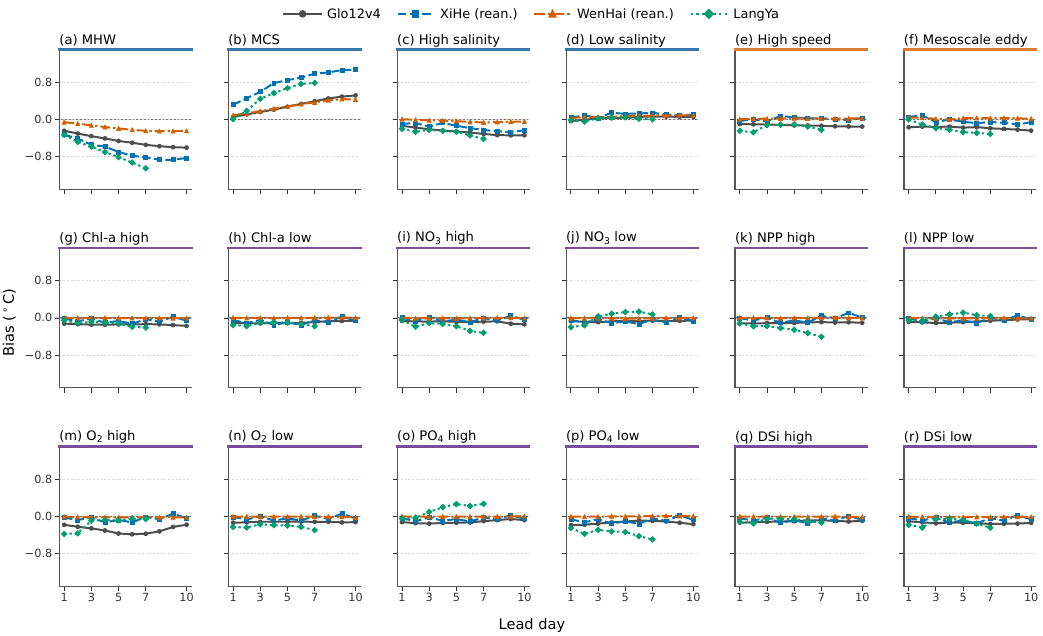}
{Matched-valid reanalysis-input temperature error across the 18 extreme-event types. Panel~(a) shows the RMSE trajectories, and panel~(b) shows the signed-bias trajectories. XiHe and WenHai use GLORYS12 ocean states and ERA5 forcing; Glo12v4 and LangYa are retained visual anchors.}
{fig:reanalysis-temperature-rmse}
{fig:reanalysis-temperature-bias}

\suppfigurestackpair
{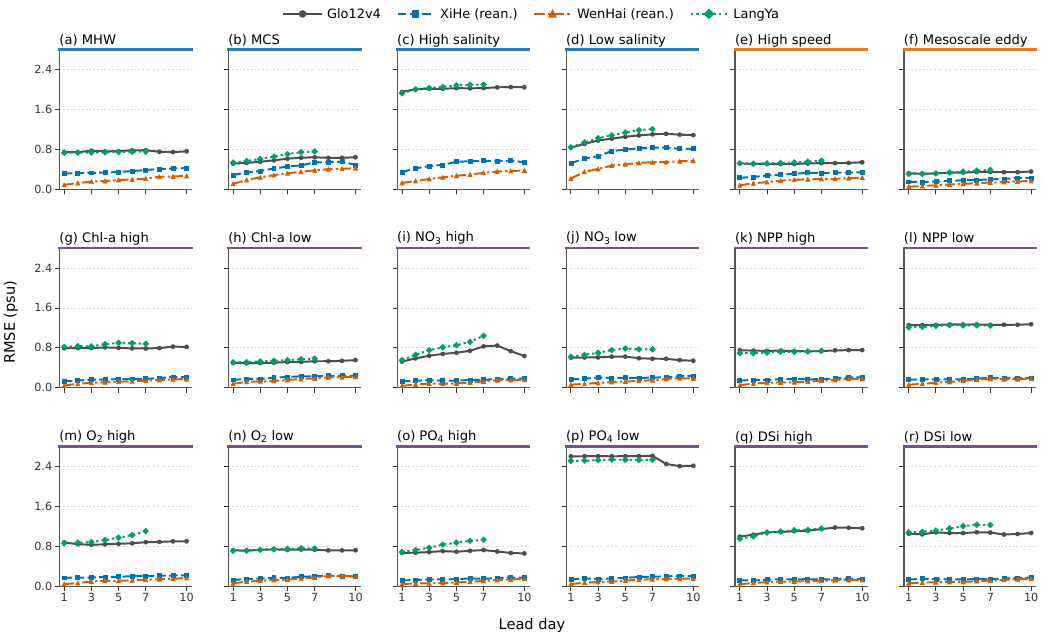}
{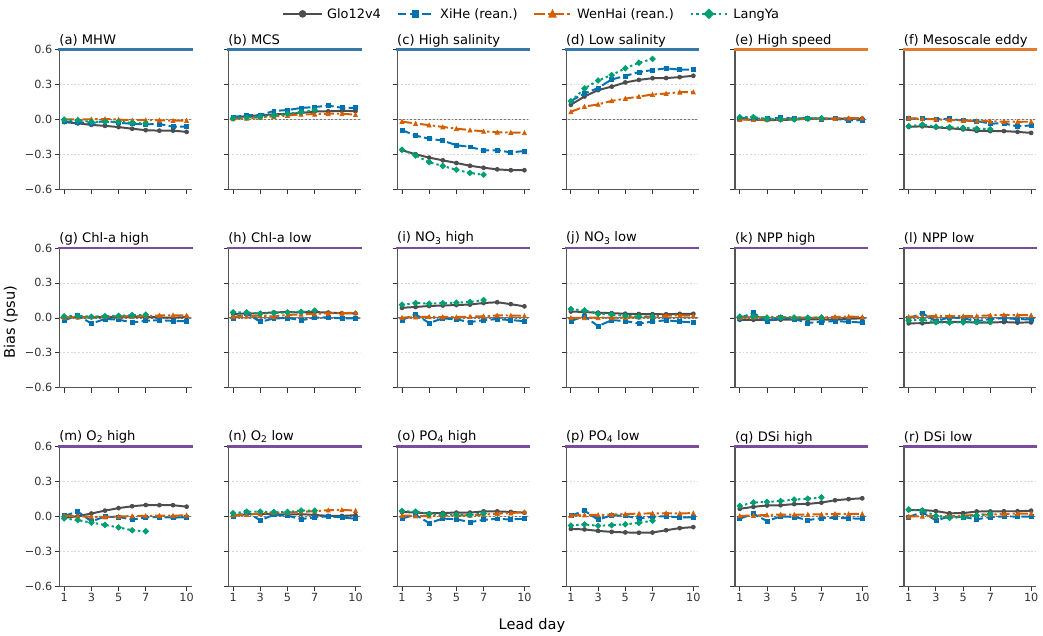}
{Matched-valid reanalysis-input salinity error across the 18 extreme-event types. Panel~(a) shows the RMSE trajectories, and panel~(b) shows the signed-bias trajectories. XiHe and WenHai use GLORYS12 ocean states and ERA5 forcing; Glo12v4 and LangYa are retained visual anchors.}
{fig:reanalysis-salinity-rmse}
{fig:reanalysis-salinity-bias}

\suppfigurestackpair
{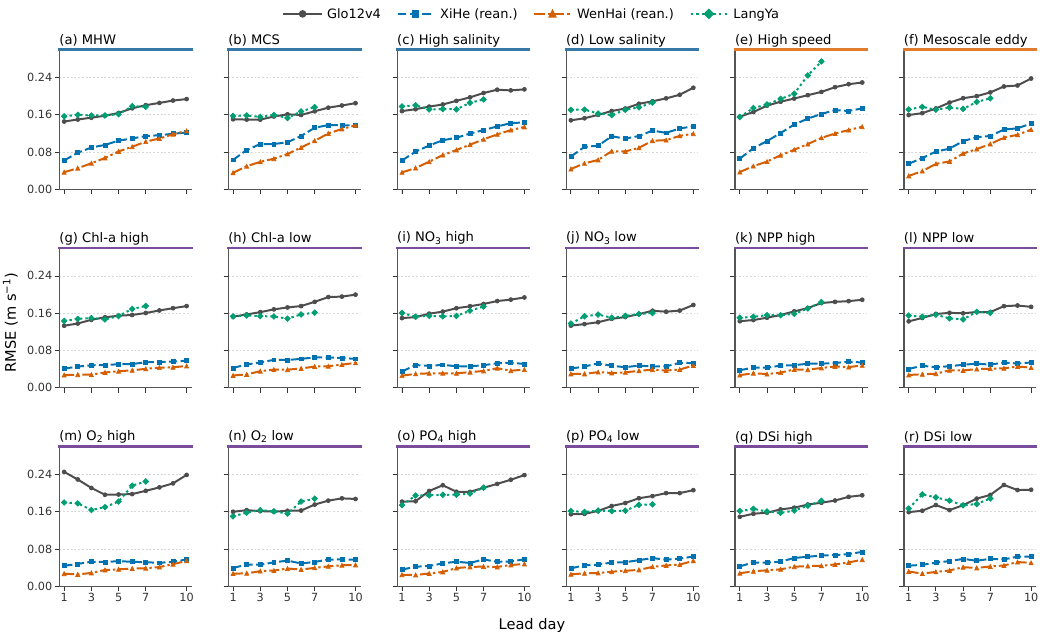}
{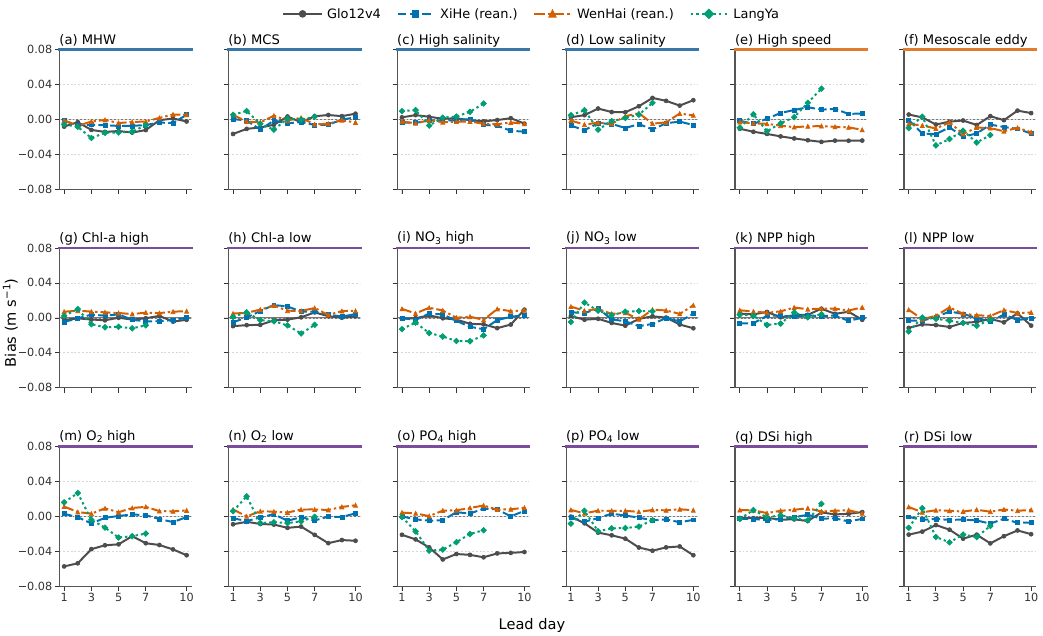}
{Matched-valid reanalysis-input zonal-current error across the 18 extreme-event types. Panel~(a) shows the RMSE trajectories, and panel~(b) shows the signed-bias trajectories. XiHe and WenHai use GLORYS12 ocean states and ERA5 forcing; Glo12v4 and LangYa are retained visual anchors.}
{fig:reanalysis-zonal-current-rmse}
{fig:reanalysis-zonal-current-bias}

\suppfigurestackpair
{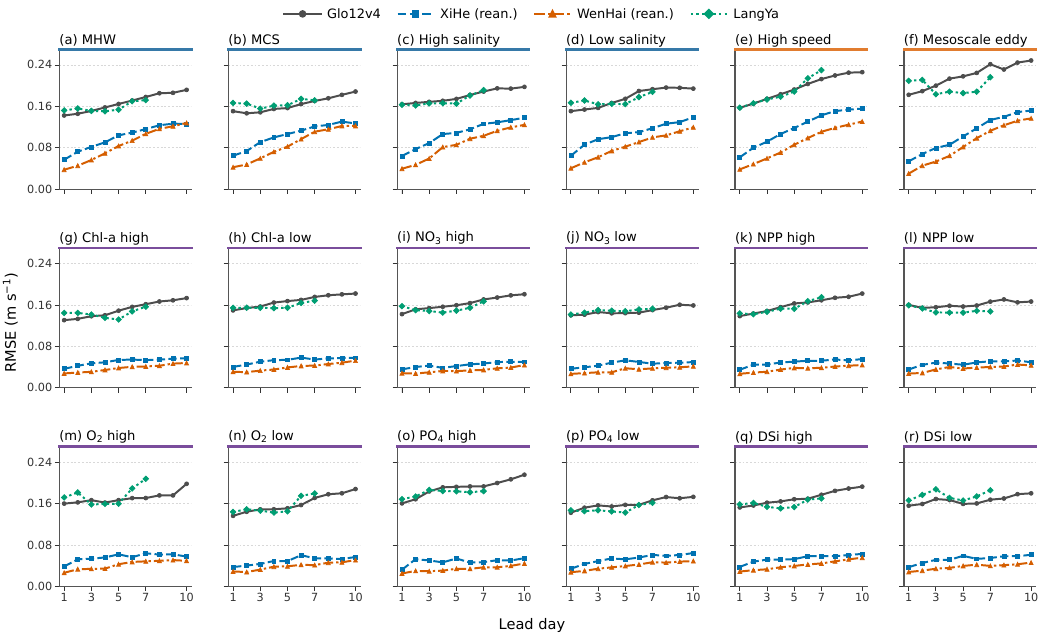}
{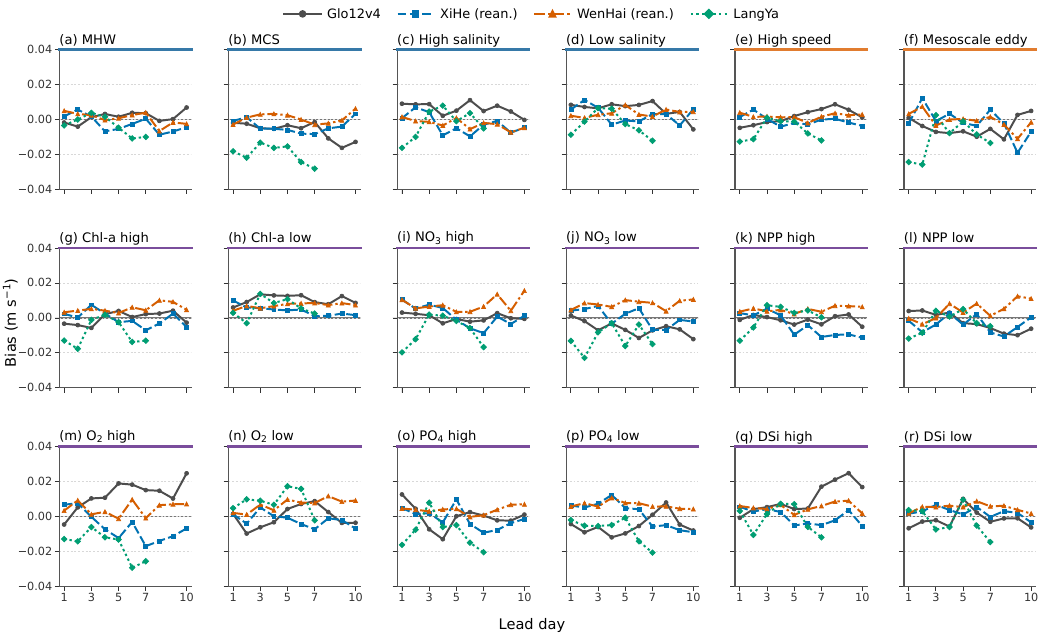}
{Matched-valid reanalysis-input meridional-current error across the 18 extreme-event types. Panel~(a) shows the RMSE trajectories, and panel~(b) shows the signed-bias trajectories. XiHe and WenHai use GLORYS12 ocean states and ERA5 forcing; Glo12v4 and LangYa are retained visual anchors.}
{fig:reanalysis-meridional-current-rmse}
{fig:reanalysis-meridional-current-bias}

\suppfigurestackpair
{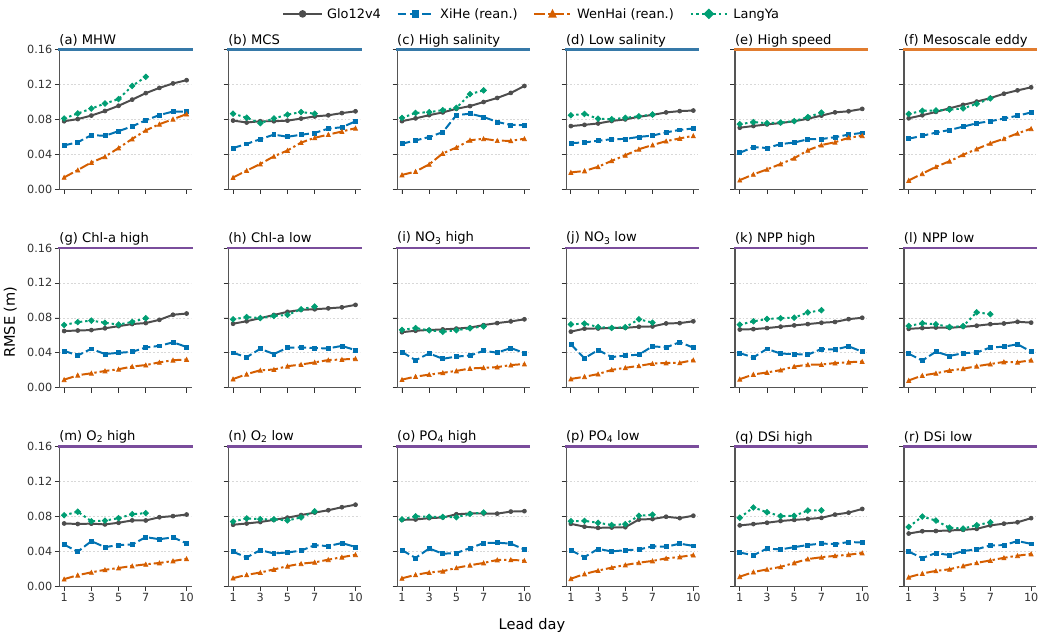}
{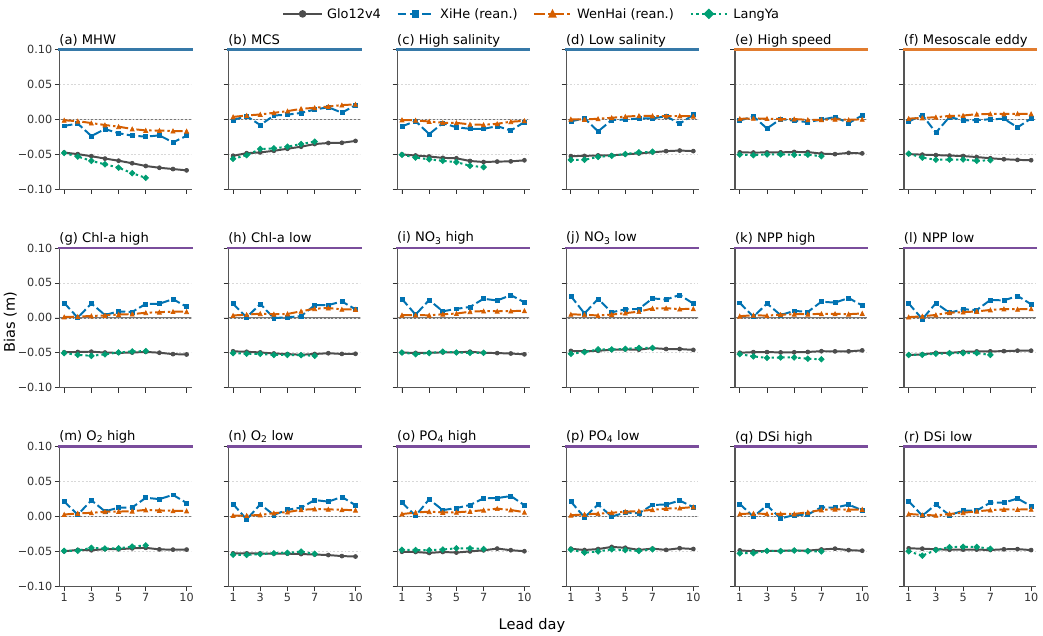}
{Matched-valid reanalysis-input sea-surface-height error across the 18 extreme-event types. Panel~(a) shows the RMSE trajectories, and panel~(b) shows the signed-bias trajectories. XiHe and WenHai use GLORYS12 ocean states and ERA5 forcing; Glo12v4 and LangYa are retained visual anchors.}
{fig:reanalysis-sea-surface-height-rmse}
{fig:reanalysis-sea-surface-height-bias}
}

\newcommand{\physicalConsistencyBlock}{%
\suppfigurestackpair
{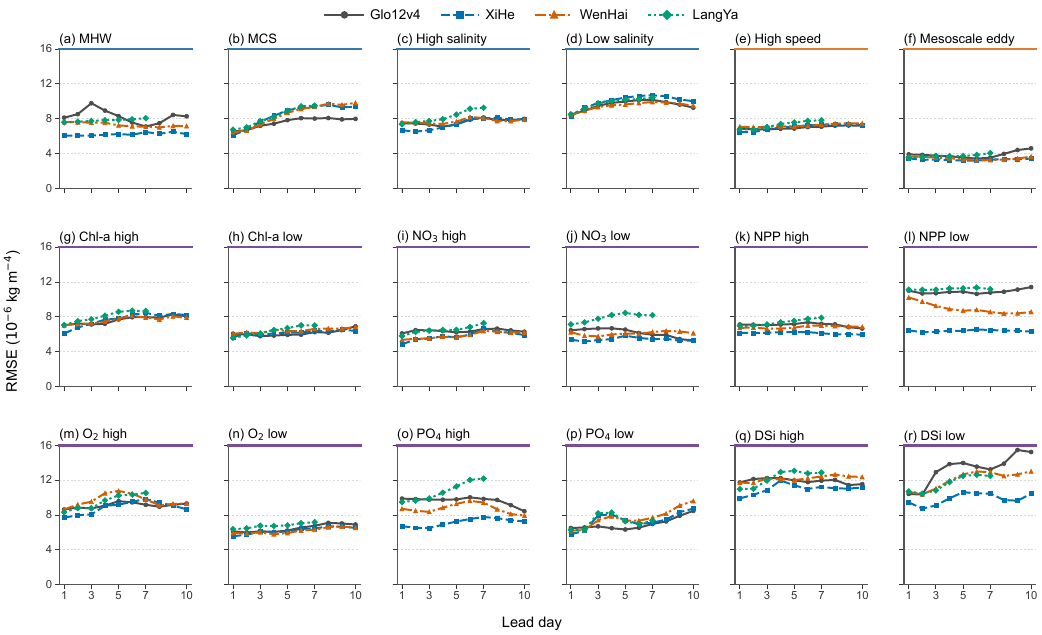}
{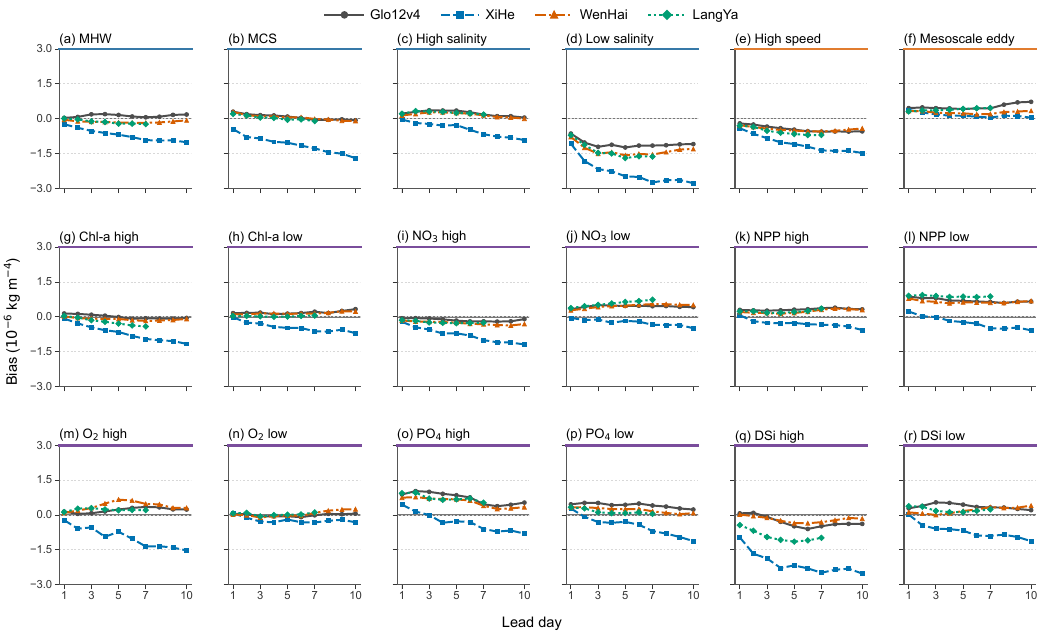}
{Lead-time evolution of event-instance pooled surface density-gradient-magnitude error across the 18 extreme-event types. Panel~(a) shows the RMSE trajectories, and panel~(b) shows the signed-bias trajectories.}
{fig:supply-density-gradient-rmse}
{fig:supply-density-gradient-bias}

\suppfigurestackpair
{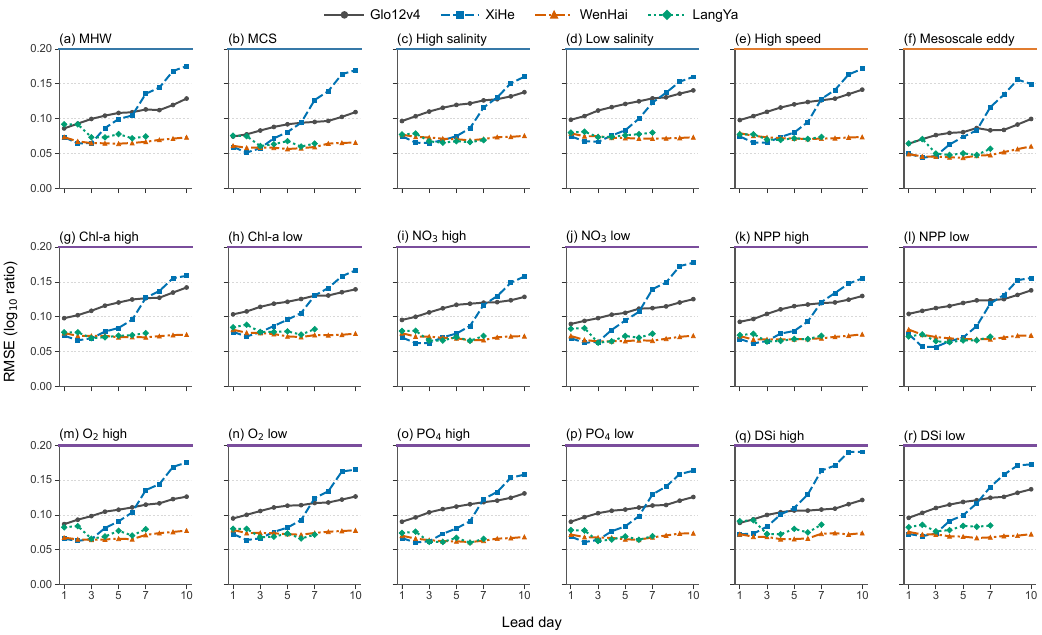}
{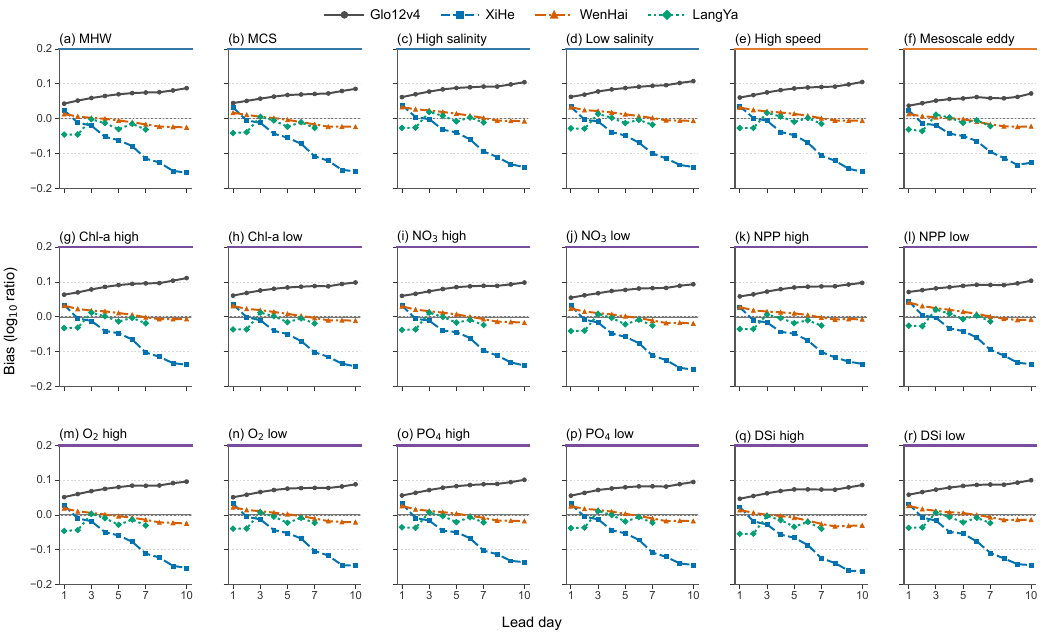}
{Lead-time evolution of event-instance pooled velocity structure-function error across the 18 extreme-event types. Panel~(a) shows the unsigned-error trajectories, and panel~(b) shows the signed-bias trajectories.}
{fig:supply-velocity-structure-rmse}
{fig:supply-velocity-structure-bias}

\suppfigurestackpair
{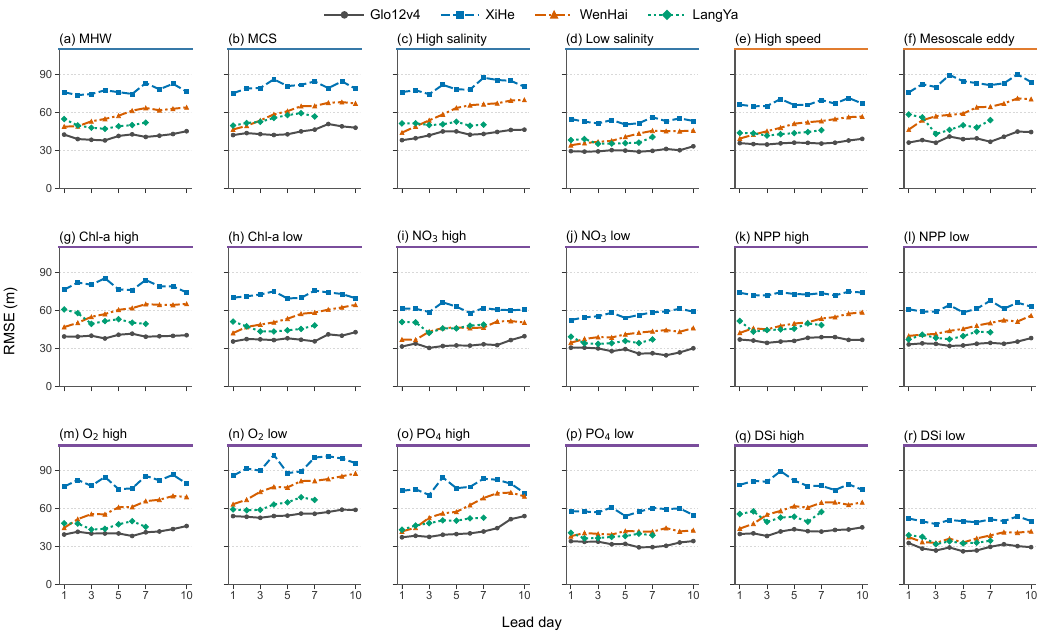}
{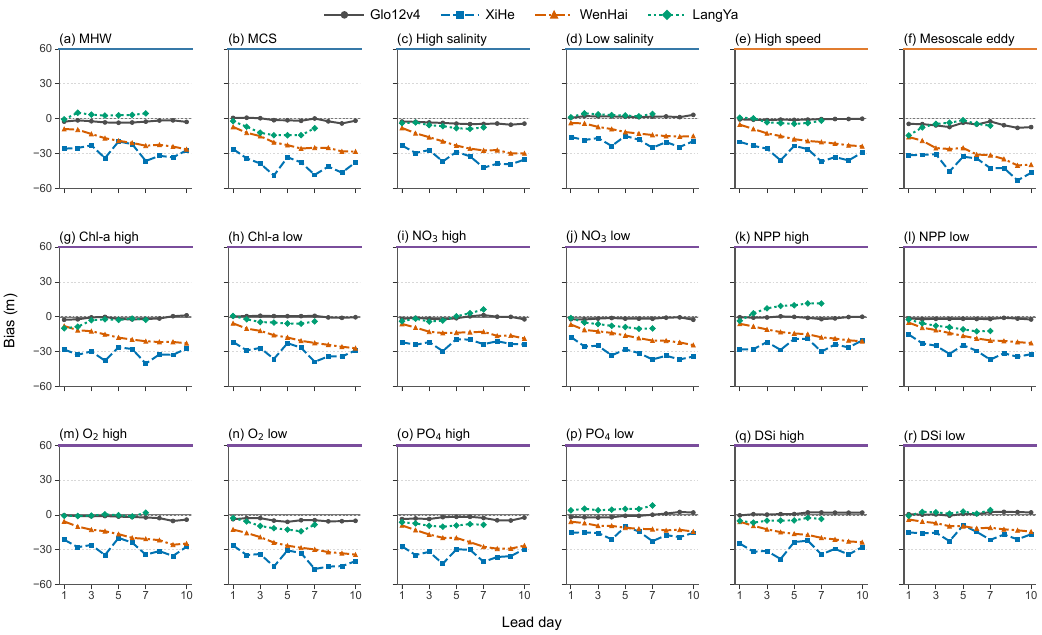}
{Lead-time evolution of event-instance pooled mixed-layer-depth error across the 18 extreme-event types. Panel~(a) shows the RMSE trajectories, and panel~(b) shows the signed-bias trajectories.}
{fig:supply-mixed-layer-depth-rmse}
{fig:supply-mixed-layer-depth-bias}

\suppfigurestackpair
{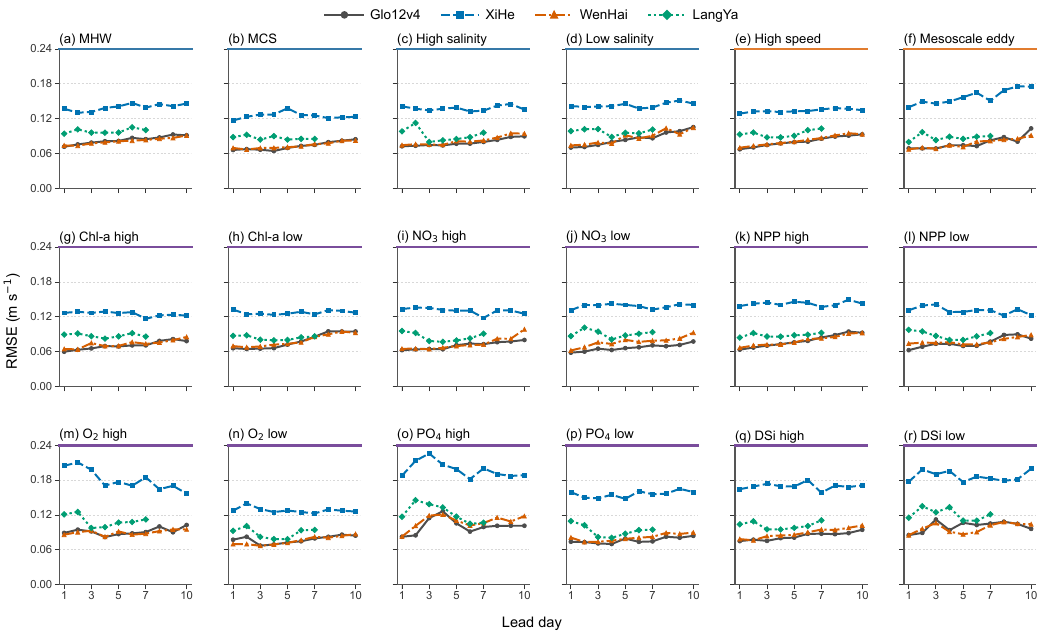}
{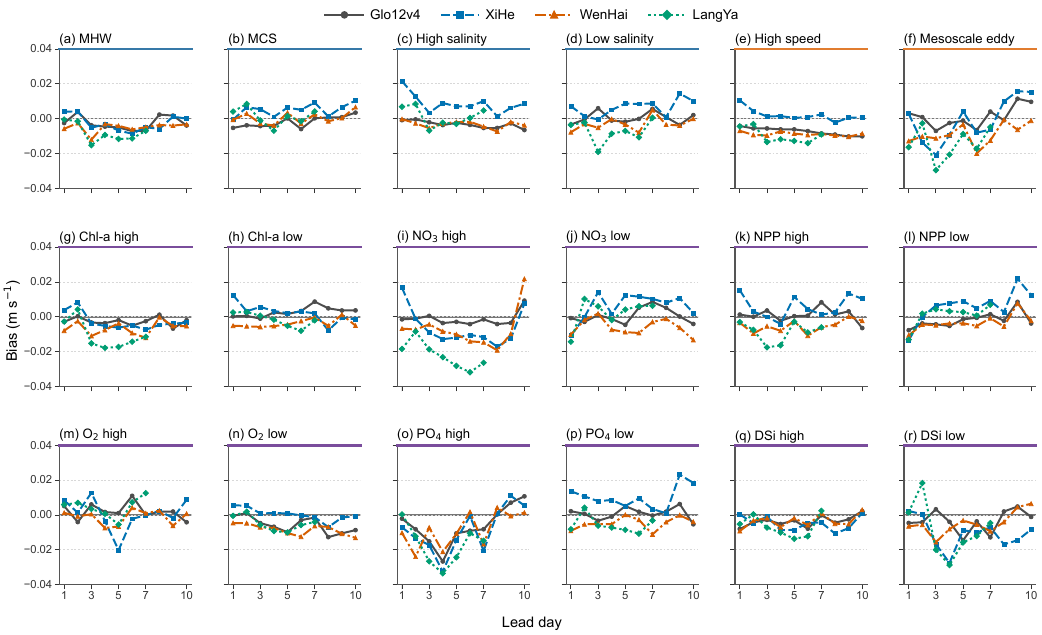}
{Lead-time evolution of the event-instance pooled zonal geostrophic-residual error across the 18 extreme-event types. Panel~(a) shows the RMSE trajectories, and panel~(b) shows the signed-bias trajectories.}
{fig:supply-zonal-geostrophic-residual-rmse}
{fig:supply-zonal-geostrophic-residual-bias}

\suppfigurestackpair
{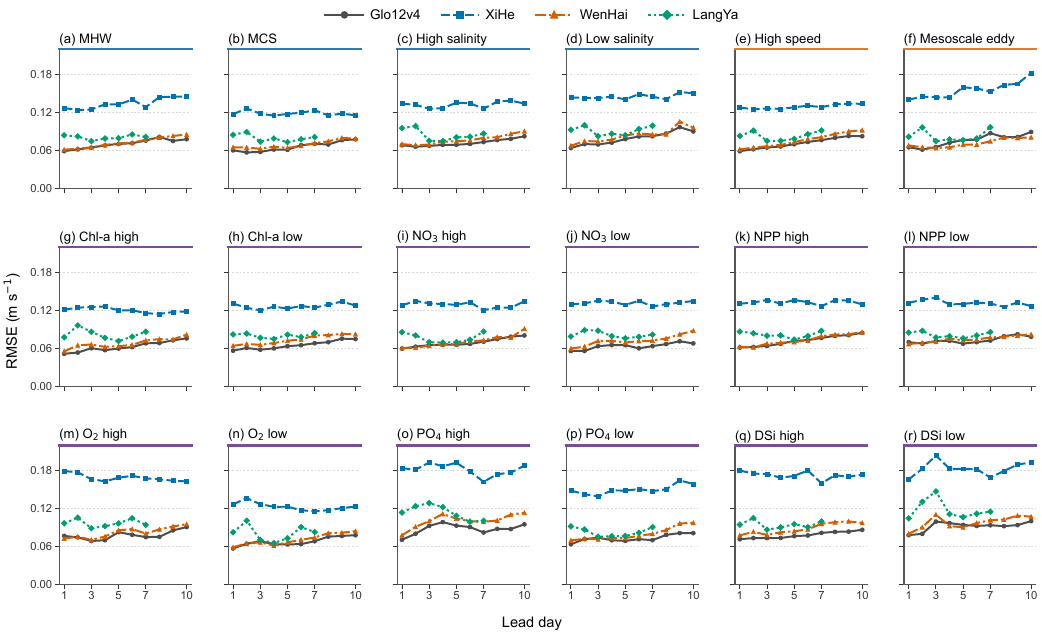}
{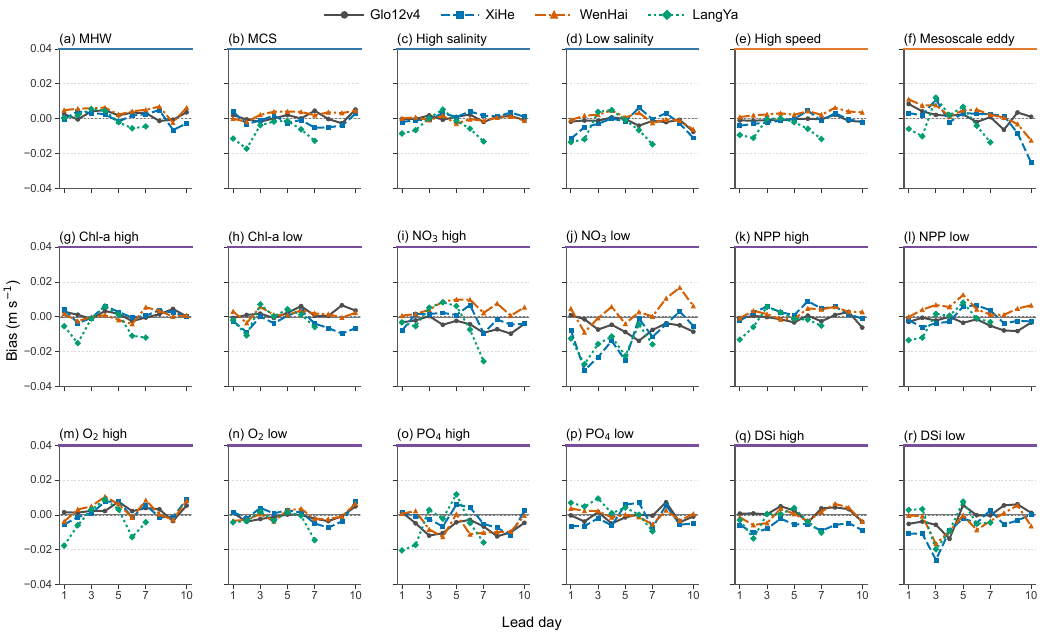}
{Lead-time evolution of the event-instance pooled meridional geostrophic-residual error across the 18 extreme-event types. Panel~(a) shows the RMSE trajectories, and panel~(b) shows the signed-bias trajectories.}
{fig:supply-meridional-geostrophic-residual-rmse}
{fig:supply-meridional-geostrophic-residual-bias}
}

\newcommand{\compoundEventBlock}{%
\suppsectionfigurepair
{Compound-Event Evaluation}
{\label{app:compound-event-results}The compound-event analysis reports RMSE and signed bias for all five forecast variables across the five predefined compound-event cohorts.}
{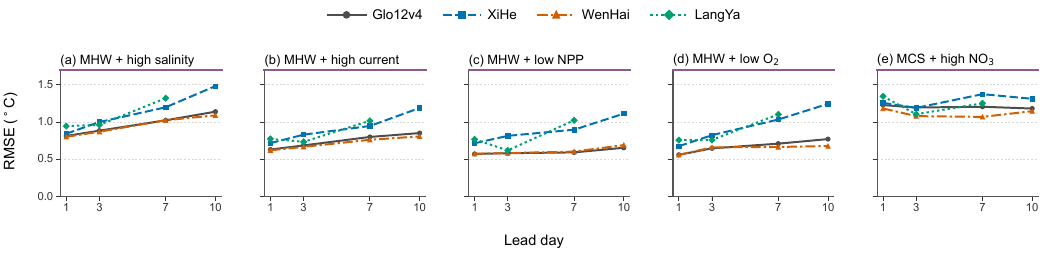}
{Grid-pooled temperature RMSE across the five compound-event cohorts.}
{fig:compound-temperature-rmse}
{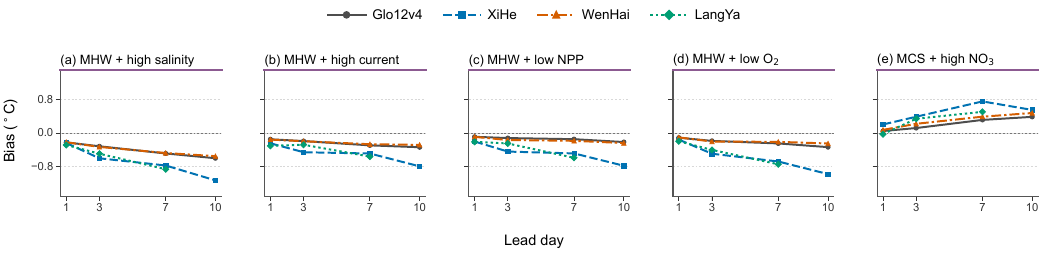}
{Signed grid-pooled temperature bias across the five compound-event cohorts.}
{fig:compound-temperature-bias}

\suppfigurepair
{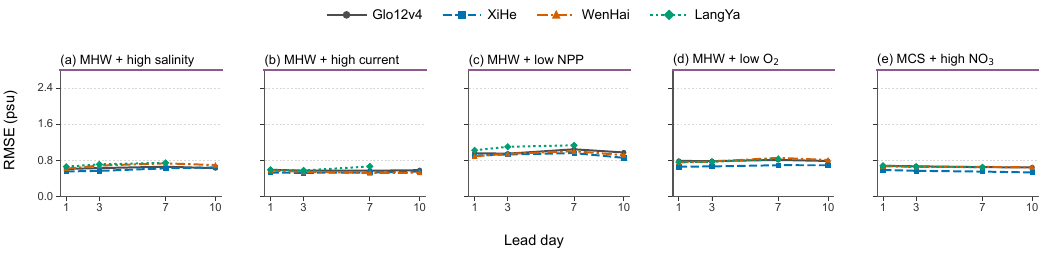}
{Grid-pooled salinity RMSE across the five compound-event cohorts.}
{fig:compound-salinity-rmse}
{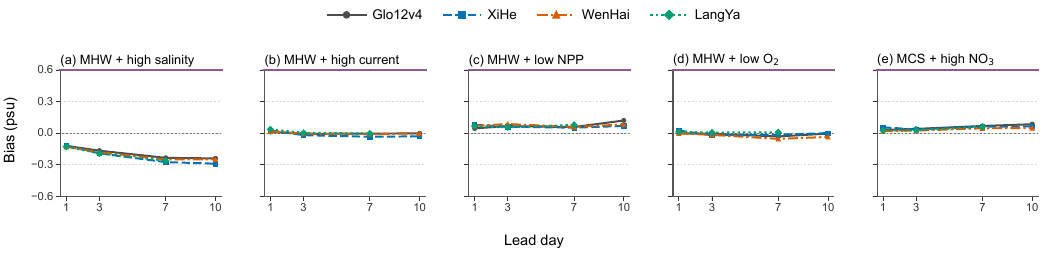}
{Signed grid-pooled salinity bias across the five compound-event cohorts.}
{fig:compound-salinity-bias}

\suppfigurepair
{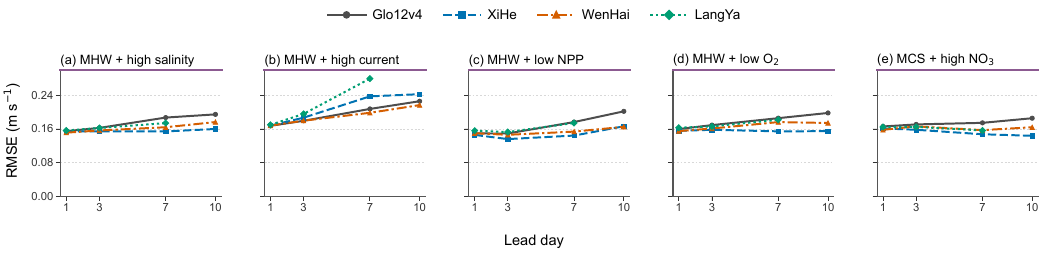}
{Grid-pooled zonal-current RMSE across the five compound-event cohorts.}
{fig:compound-zonal-current-rmse}
{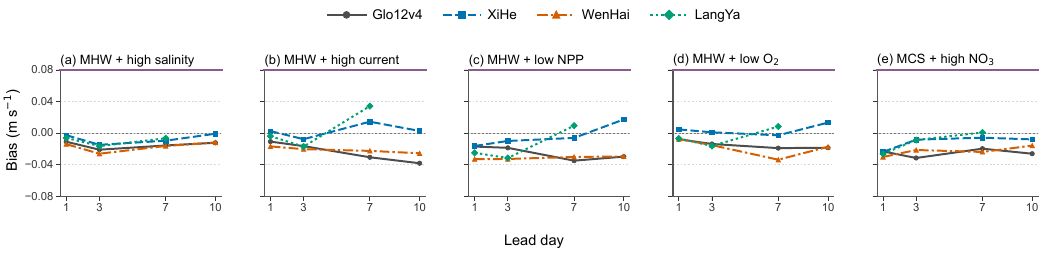}
{Signed grid-pooled zonal-current bias across the five compound-event cohorts.}
{fig:compound-zonal-current-bias}

\suppfigurepair
{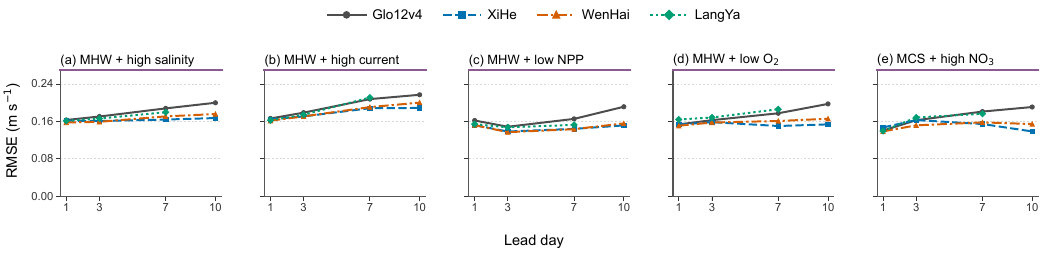}
{Grid-pooled meridional-current RMSE across the five compound-event cohorts.}
{fig:compound-meridional-current-rmse}
{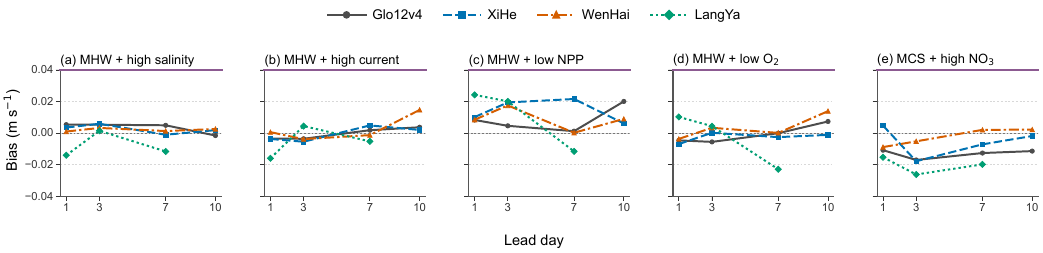}
{Signed grid-pooled meridional-current bias across the five compound-event cohorts.}
{fig:compound-meridional-current-bias}

\suppfigurepair
{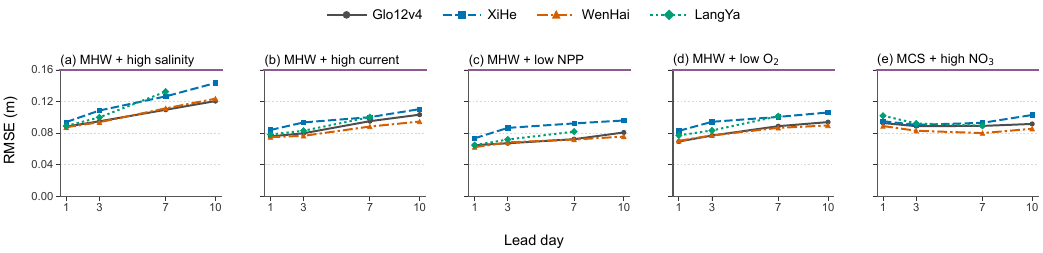}
{Grid-pooled sea-surface-height RMSE across the five compound-event cohorts.}
{fig:compound-sea-surface-height-rmse}
{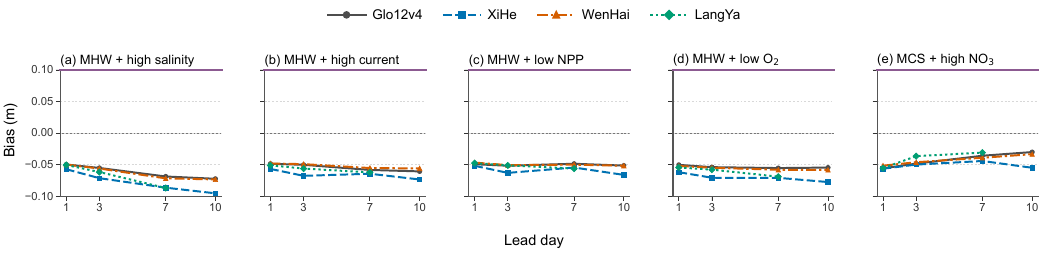}
{Signed grid-pooled sea-surface-height bias across the five compound-event cohorts.}
{fig:compound-sea-surface-height-bias}
}

\newcommand{\eventVerificationBlock}{%
\begin{table*}[t]
\centering
{\small
\setlength{\tabcolsep}{1.8pt}
\begin{tabular}{@{}ll*{10}{r}@{}}
\toprule
\multicolumn{12}{@{}l}{\textit{(a) Marine heatwave (MHW)}} \\
\addlinespace[1pt]
\multirow{2}{*}{Model} & \multirow{2}{*}{Metric} & \multicolumn{10}{c}{Lead day} \\
\cmidrule(lr){3-12}
& & 1 & 2 & 3 & 4 & 5 & 6 & 7 & 8 & 9 & 10 \\
\midrule
\multirow{3}{*}{GLO12v4} & CSI $\uparrow$ & 0.5183 & 0.5263 & 0.5300 & 0.5315 & \textbf{0.5301} & 0.5204 & 0.5100 & 0.4998 & 0.4908 & 0.4840 \\
 & POD $\uparrow$ & 0.6450 & 0.6524 & 0.6587 & 0.6627 & 0.6625 & 0.6539 & 0.6437 & 0.6306 & 0.6187 & 0.6085 \\
 & FAR $\downarrow$ & 0.2748 & 0.2686 & 0.2693 & 0.2714 & 0.2737 & 0.2818 & 0.2894 & \textbf{0.2932} & \textbf{0.2964} & \textbf{0.2973} \\
\addlinespace[1.5pt]
\multirow{3}{*}{WenHai} & CSI $\uparrow$ & \textbf{0.5233} & \textbf{0.5297} & \textbf{0.5319} & \textbf{0.5319} & 0.5301 & \textbf{0.5218} & \textbf{0.5131} & \textbf{0.5043} & \textbf{0.4968} & \textbf{0.4910} \\
 & POD $\uparrow$ & \textbf{0.6799} & \textbf{0.6844} & \textbf{0.6886} & \textbf{0.6915} & \textbf{0.6919} & \textbf{0.6877} & \textbf{0.6828} & \textbf{0.6752} & \textbf{0.6684} & \textbf{0.6647} \\
 & FAR $\downarrow$ & 0.3056 & 0.2991 & 0.2996 & 0.3026 & 0.3062 & 0.3162 & 0.3264 & 0.3342 & 0.3407 & 0.3473 \\
\addlinespace[1.5pt]
\multirow{3}{*}{XiHe} & CSI $\uparrow$ & 0.2998 & 0.2908 & 0.2881 & 0.2911 & 0.2993 & 0.2734 & 0.2706 & 0.2581 & 0.2357 & 0.1992 \\
 & POD $\uparrow$ & 0.3496 & 0.3389 & 0.3345 & 0.3407 & 0.3531 & 0.3213 & 0.3204 & 0.3059 & 0.2773 & 0.2318 \\
 & FAR $\downarrow$ & 0.3218 & 0.3276 & 0.3247 & 0.3331 & 0.3374 & 0.3532 & 0.3647 & 0.3769 & 0.3888 & 0.4137 \\
\addlinespace[1.5pt]
\multirow{3}{*}{LangYa} & CSI $\uparrow$ & 0.4408 & 0.4544 & 0.4742 & 0.4695 & 0.4617 & 0.4531 & 0.4377 & -- & -- & -- \\
 & POD $\uparrow$ & 0.5214 & 0.5385 & 0.5704 & 0.5581 & 0.5427 & 0.5473 & 0.5276 & -- & -- & -- \\
 & FAR $\downarrow$ & \textbf{0.2595} & \textbf{0.2557} & \textbf{0.2624} & \textbf{0.2528} & \textbf{0.2442} & \textbf{0.2755} & \textbf{0.2802} & -- & -- & -- \\
\midrule
\multicolumn{12}{@{}l}{\textit{(b) Marine cold spell (MCS)}} \\
\addlinespace[1pt]
\multirow{2}{*}{Model} & \multirow{2}{*}{Metric} & \multicolumn{10}{c}{Lead day} \\
\cmidrule(lr){3-12}
& & 1 & 2 & 3 & 4 & 5 & 6 & 7 & 8 & 9 & 10 \\
\midrule
\multirow{3}{*}{GLO12v4} & CSI $\uparrow$ & \textbf{0.1518} & \textbf{0.1687} & \textbf{0.1829} & \textbf{0.1908} & \textbf{0.1948} & \textbf{0.1899} & \textbf{0.1827} & \textbf{0.1700} & \textbf{0.1607} & \textbf{0.1508} \\
 & POD $\uparrow$ & \textbf{0.2900} & \textbf{0.2986} & \textbf{0.3045} & \textbf{0.3066} & \textbf{0.3017} & \textbf{0.2873} & \textbf{0.2758} & \textbf{0.2573} & \textbf{0.2403} & \textbf{0.2241} \\
 & FAR $\downarrow$ & \textbf{0.7583} & \textbf{0.7205} & \textbf{0.6859} & \textbf{0.6645} & \textbf{0.6451} & \textbf{0.6411} & \textbf{0.6489} & \textbf{0.6662} & \textbf{0.6732} & \textbf{0.6844} \\
\addlinespace[1.5pt]
\multirow{3}{*}{WenHai} & CSI $\uparrow$ & 0.1388 & 0.1471 & 0.1548 & 0.1590 & 0.1588 & 0.1539 & 0.1445 & 0.1329 & 0.1206 & 0.1120 \\
 & POD $\uparrow$ & 0.2517 & 0.2442 & 0.2410 & 0.2384 & 0.2302 & 0.2178 & 0.2046 & 0.1900 & 0.1724 & 0.1616 \\
 & FAR $\downarrow$ & 0.7638 & 0.7300 & 0.6980 & 0.6767 & 0.6615 & 0.6557 & 0.6703 & 0.6934 & 0.7138 & 0.7326 \\
\addlinespace[1.5pt]
\multirow{3}{*}{XiHe} & CSI $\uparrow$ & 0.0808 & 0.0819 & 0.0815 & 0.0838 & 0.0831 & 0.0793 & 0.0759 & 0.0714 & 0.0707 & 0.0687 \\
 & POD $\uparrow$ & 0.1397 & 0.1292 & 0.1218 & 0.1207 & 0.1154 & 0.1062 & 0.0991 & 0.0928 & 0.0932 & 0.0920 \\
 & FAR $\downarrow$ & 0.8393 & 0.8174 & 0.8021 & 0.7849 & 0.7710 & 0.7619 & 0.7552 & 0.7640 & 0.7731 & 0.7863 \\
\addlinespace[1.5pt]
\multirow{3}{*}{LangYa} & CSI $\uparrow$ & 0.1305 & 0.1346 & 0.1382 & 0.1381 & 0.1366 & 0.1364 & 0.1302 & -- & -- & -- \\
 & POD $\uparrow$ & 0.2658 & 0.2470 & 0.2338 & 0.2197 & 0.2065 & 0.2213 & 0.2149 & -- & -- & -- \\
 & FAR $\downarrow$ & 0.7959 & 0.7718 & 0.7472 & 0.7288 & 0.7125 & 0.7376 & 0.7518 & -- & -- & -- \\
\bottomrule
\end{tabular}
}
\caption{Daily temporal event verification for marine heatwaves and marine cold spells over Lead Days 1--10. CSI, POD, and FAR are area-weighted temporal grid-event scores. LangYa Days 8--10 are unavailable; boldface marks the best score within each event type, lead, and metric.}
\label{tab:temperature-event-verification-1-10day}
\end{table*}

\begin{table*}[t]
\centering
{\small
\setlength{\tabcolsep}{1.8pt}
\begin{tabular}{@{}ll*{10}{r}@{}}
\toprule
\multicolumn{12}{@{}l}{\textit{(a) High-salinity extreme}} \\
\addlinespace[1pt]
\multirow{2}{*}{Model} & \multirow{2}{*}{Metric} & \multicolumn{10}{c}{Lead day} \\
\cmidrule(lr){3-12}
& & 1 & 2 & 3 & 4 & 5 & 6 & 7 & 8 & 9 & 10 \\
\midrule
\multirow{3}{*}{GLO12v4} & CSI $\uparrow$ & 0.2429 & 0.2460 & 0.2486 & 0.2503 & 0.2521 & 0.2508 & 0.2470 & 0.2419 & 0.2345 & 0.2292 \\
 & POD $\uparrow$ & 0.3765 & 0.3766 & 0.3772 & 0.3770 & 0.3769 & 0.3716 & 0.3648 & 0.3567 & 0.3464 & 0.3376 \\
 & FAR $\downarrow$ & 0.5936 & 0.5850 & 0.5782 & 0.5732 & 0.5676 & 0.5646 & 0.5667 & 0.5708 & 0.5794 & 0.5835 \\
\addlinespace[1.5pt]
\multirow{3}{*}{WenHai} & CSI $\uparrow$ & 0.2474 & 0.2499 & 0.2517 & 0.2535 & 0.2551 & \textbf{0.2532} & \textbf{0.2502} & \textbf{0.2467} & \textbf{0.2412} & \textbf{0.2372} \\
 & POD $\uparrow$ & 0.3943 & 0.3904 & 0.3872 & 0.3853 & 0.3829 & 0.3765 & 0.3721 & \textbf{0.3681} & \textbf{0.3630} & \textbf{0.3592} \\
 & FAR $\downarrow$ & 0.6009 & 0.5902 & 0.5816 & 0.5743 & 0.5668 & 0.5640 & 0.5670 & 0.5720 & 0.5817 & 0.5889 \\
\addlinespace[1.5pt]
\multirow{3}{*}{XiHe} & CSI $\uparrow$ & 0.2102 & 0.2052 & 0.2001 & 0.1971 & 0.1943 & 0.1833 & 0.1796 & 0.1744 & 0.1655 & 0.1652 \\
 & POD $\uparrow$ & 0.2637 & 0.2547 & 0.2450 & 0.2406 & 0.2362 & 0.2209 & 0.2149 & 0.2068 & 0.1940 & 0.1946 \\
 & FAR $\downarrow$ & \textbf{0.4916} & \textbf{0.4862} & \textbf{0.4778} & \textbf{0.4786} & \textbf{0.4773} & \textbf{0.4812} & \textbf{0.4776} & \textbf{0.4731} & \textbf{0.4701} & \textbf{0.4772} \\
\addlinespace[1.5pt]
\multirow{3}{*}{LangYa} & CSI $\uparrow$ & \textbf{0.2491} & \textbf{0.2535} & \textbf{0.2573} & \textbf{0.2573} & \textbf{0.2573} & 0.2523 & 0.2482 & -- & -- & -- \\
 & POD $\uparrow$ & \textbf{0.4421} & \textbf{0.4276} & \textbf{0.4178} & \textbf{0.4178} & \textbf{0.4178} & \textbf{0.4200} & \textbf{0.4239} & -- & -- & -- \\
 & FAR $\downarrow$ & 0.6366 & 0.6162 & 0.5990 & 0.5990 & 0.5990 & 0.6127 & 0.6254 & -- & -- & -- \\
\midrule
\multicolumn{12}{@{}l}{\textit{(b) Low-salinity extreme}} \\
\addlinespace[1pt]
\multirow{2}{*}{Model} & \multirow{2}{*}{Metric} & \multicolumn{10}{c}{Lead day} \\
\cmidrule(lr){3-12}
& & 1 & 2 & 3 & 4 & 5 & 6 & 7 & 8 & 9 & 10 \\
\midrule
\multirow{3}{*}{GLO12v4} & CSI $\uparrow$ & 0.2207 & 0.2244 & 0.2293 & \textbf{0.2334} & \textbf{0.2376} & \textbf{0.2366} & \textbf{0.2348} & \textbf{0.2321} & \textbf{0.2298} & \textbf{0.2257} \\
 & POD $\uparrow$ & 0.3745 & 0.3719 & 0.3734 & 0.3743 & 0.3754 & 0.3722 & 0.3717 & \textbf{0.3714} & \textbf{0.3722} & \textbf{0.3715} \\
 & FAR $\downarrow$ & 0.6504 & 0.6386 & 0.6273 & 0.6171 & 0.6069 & 0.6062 & 0.6107 & 0.6178 & 0.6249 & \textbf{0.6348} \\
\addlinespace[1.5pt]
\multirow{3}{*}{WenHai} & CSI $\uparrow$ & 0.2218 & 0.2236 & 0.2263 & 0.2286 & 0.2321 & 0.2298 & 0.2281 & 0.2269 & 0.2250 & 0.2217 \\
 & POD $\uparrow$ & 0.3786 & 0.3716 & 0.3685 & 0.3652 & 0.3643 & 0.3588 & 0.3592 & 0.3619 & 0.3639 & 0.3649 \\
 & FAR $\downarrow$ & 0.6513 & 0.6404 & 0.6302 & 0.6206 & 0.6098 & 0.6101 & 0.6154 & 0.6218 & 0.6292 & 0.6391 \\
\addlinespace[1.5pt]
\multirow{3}{*}{XiHe} & CSI $\uparrow$ & 0.2117 & 0.2134 & 0.2159 & 0.2168 & 0.2180 & 0.2154 & 0.2101 & 0.2080 & 0.2065 & 0.1907 \\
 & POD $\uparrow$ & 0.3331 & 0.3299 & 0.3268 & 0.3232 & 0.3211 & 0.3164 & 0.3079 & 0.3079 & 0.3119 & 0.2892 \\
 & FAR $\downarrow$ & \textbf{0.6324} & \textbf{0.6234} & \textbf{0.6111} & \textbf{0.6028} & \textbf{0.5955} & \textbf{0.5970} & \textbf{0.6019} & \textbf{0.6095} & \textbf{0.6207} & 0.6410 \\
\addlinespace[1.5pt]
\multirow{3}{*}{LangYa} & CSI $\uparrow$ & \textbf{0.2280} & \textbf{0.2294} & \textbf{0.2322} & 0.2322 & 0.2322 & 0.2265 & 0.2213 & -- & -- & -- \\
 & POD $\uparrow$ & \textbf{0.4221} & \textbf{0.4074} & \textbf{0.4002} & \textbf{0.4002} & \textbf{0.4002} & \textbf{0.4032} & \textbf{0.4082} & -- & -- & -- \\
 & FAR $\downarrow$ & 0.6685 & 0.6558 & 0.6439 & 0.6439 & 0.6439 & 0.6592 & 0.6741 & -- & -- & -- \\
\bottomrule
\end{tabular}
}
\caption{Daily temporal event verification for high- and low-salinity extremes over Lead Days 1--10. CSI, POD, and FAR are area-weighted temporal grid-event scores. LangYa Days 8--10 are unavailable; boldface marks the best score within each event type, lead, and metric.}
\label{tab:salinity-event-verification-10day}
\end{table*}

\begin{table*}[!t]
\centering
{
\scriptsize
\setlength{\tabcolsep}{2.2pt}
\renewcommand{\arraystretch}{1.00}
\resizebox{0.99\textwidth}{!}{%
\begin{tabular}{@{}ll*{10}{r}@{}}
\toprule
\multirow{2}{*}{Model} & \multirow{2}{*}{Metric} & \multicolumn{10}{c}{Lead day} \\
\cmidrule(lr){3-12}
& & 1 & 2 & 3 & 4 & 5 & 6 & 7 & 8 & 9 & 10 \\
\midrule
\multirow{4}{*}{GLO12v4} & Matched / ref. & 292/399 & 265/397 & 250/399 & 235/398 & 225/397 & 213/398 & 205/399 & 187/397 & 177/397 & 171/399 \\
 & TSR (\%) $\uparrow$ & \textbf{73.2} & 66.8 & 62.7 & 59.0 & 56.7 & 53.5 & 51.4 & \textbf{47.1} & \textbf{44.6} & \textbf{42.9} \\
 & Amp.\ MAE (m) $\downarrow$ & 0.0453 & \textbf{0.0430} & 0.0469 & 0.0468 & 0.0463 & 0.0457 & \textbf{0.0418} & \textbf{0.0441} & \textbf{0.0448} & \textbf{0.0437} \\
 & $V_{\max}$ MAE (m\,s$^{-1}$) $\downarrow$ & 0.1244 & 0.1230 & 0.1202 & 0.1203 & 0.1211 & 0.1204 & 0.1175 & 0.1308 & 0.1335 & 0.1518 \\
\addlinespace[2pt]
\multirow{4}{*}{WenHai} & Matched / ref. & 275/399 & 246/397 & 226/399 & 196/398 & 188/397 & 167/398 & 146/399 & 142/397 & 132/397 & 121/399 \\
 & TSR (\%) $\uparrow$ & 68.9 & 62.0 & 56.6 & 49.2 & 47.4 & 42.0 & 36.6 & 35.8 & 33.2 & 30.3 \\
 & Amp.\ MAE (m) $\downarrow$ & 0.0450 & 0.0453 & 0.0446 & 0.0463 & \textbf{0.0454} & 0.0467 & 0.0487 & 0.0510 & 0.0493 & 0.0493 \\
 & $V_{\max}$ MAE (m\,s$^{-1}$) $\downarrow$ & \textbf{0.1194} & \textbf{0.1153} & 0.1122 & \textbf{0.1080} & \textbf{0.1089} & \textbf{0.1134} & \textbf{0.1149} & \textbf{0.1189} & \textbf{0.1272} & \textbf{0.1233} \\
\addlinespace[2pt]
\multirow{4}{*}{XiHe} & Matched / ref. & 116/399 & 90/397 & 86/399 & 71/398 & 66/397 & 69/398 & 58/399 & 56/397 & 52/397 & 46/399 \\
 & TSR (\%) $\uparrow$ & 29.1 & 22.7 & 21.6 & 17.8 & 16.6 & 17.3 & 14.5 & 14.1 & 13.1 & 11.5 \\
 & Amp.\ MAE (m) $\downarrow$ & 0.0657 & 0.0614 & 0.0673 & 0.0693 & 0.0718 & 0.0791 & 0.0896 & 0.0839 & 0.0754 & 0.0758 \\
 & $V_{\max}$ MAE (m\,s$^{-1}$) $\downarrow$ & 0.1229 & 0.1239 & 0.1325 & 0.1254 & 0.1415 & 0.1369 & 0.1446 & 0.1563 & 0.1694 & 0.1843 \\
\addlinespace[2pt]
\multirow{4}{*}{LangYa} & Matched / ref. & 271/399 & 271/397 & 276/399 & 271/398 & 269/397 & 242/398 & 225/399 & -- & -- & -- \\
 & TSR (\%) $\uparrow$ & 67.9 & \textbf{68.3} & \textbf{69.2} & \textbf{68.1} & \textbf{67.8} & \textbf{60.8} & \textbf{56.4} & -- & -- & -- \\
 & Amp.\ MAE (m) $\downarrow$ & \textbf{0.0438} & 0.0441 & \textbf{0.0446} & \textbf{0.0459} & 0.0481 & \textbf{0.0439} & 0.0462 & -- & -- & -- \\
 & $V_{\max}$ MAE (m\,s$^{-1}$) $\downarrow$ & 0.1211 & 0.1282 & \textbf{0.1068} & 0.1113 & 0.1213 & 0.1148 & 0.1218 & -- & -- & -- \\
\bottomrule
\end{tabular}%
}
}
\caption{Day-wise strict object- and track-based verification of the fixed 399-event high-mobility extreme mesoscale-eddy cohort. A successful forecast match requires equal polarity, center distance no greater than 100~km, and effective-contour IoU of at least 0.50. Matched/ref. reports the strict-match count and the available reference-object count; TSR uses the latter as its denominator. Amplitude and peak-tangential-velocity errors are averaged only over strict matches. Day-specific GLORYS12 reference-detection failures are excluded uniformly across models and retained in the source-data audit. LangYa Days 8--10 are unavailable. Boldface identifies the best score at each lead.}
\label{tab:eddy-event-verification-all-leads}
\end{table*}
}

\section{Additional Experimental Results}
\label{app:additional-results}

The supplementary experiments vary one evaluation axis at a time: event type
and forecast lead time, regional and seasonal context, event attributes,
depth, compound-event membership, input configuration, and individual event
cases. The figures and tables associated with each analysis are identified
below.

\subsection{Results by Event Type and Forecast Lead Time}
\label{app:detailed-event-results}
\label{app:lead-time-results}

Figures~\ref{fig:supply-temperature-rmse}--%
\ref{fig:supply-sea-surface-height-bias} show the full lead-time trajectories
of event-region RMSE and signed bias for temperature, salinity, zonal current,
meridional current, and sea-surface height across all 18 event types. In each
figure, panel~(a) reports RMSE and panel~(b) reports signed bias. Figures~%
\ref{fig:supply-density-gradient-rmse}--%
\ref{fig:supply-meridional-geostrophic-residual-bias} use the same event-type
and lead-time layout for density-gradient magnitude, velocity structure,
mixed-layer depth, and zonal and meridional geostrophic residuals; panel~(a)
reports RMSE or unsigned error and panel~(b) reports signed bias.

Table~\ref{tab:temperature-event-verification-1-10day} reports daily CSI, POD,
and FAR for marine heatwaves and marine cold spells, and
Table~\ref{tab:salinity-event-verification-10day} reports the same metrics for
high- and low-salinity extremes. Table~%
\ref{tab:eddy-event-verification-all-leads} complements these grid-based
scores with daily matched/reference counts, track success rate, amplitude
MAE, and peak-tangential-velocity MAE for the fixed extreme-eddy cohort. All
three tables cover forecast Days~1--10 and therefore show how event detection
and object matching change with forecast lead time.

\subsection{Regional and Seasonal Variability}
\label{app:regional-variability}
\label{app:seasonal-variability}

\begin{figure}[H]
\centering
\includegraphics[width=\columnwidth]{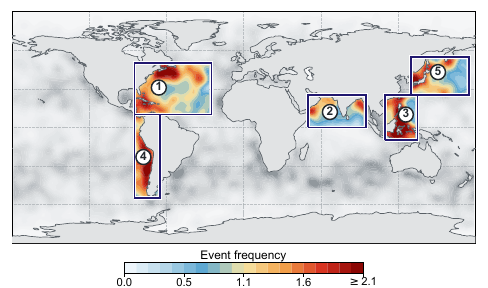}
\caption{Five process-aligned regional evaluation domains: (1) Gulf Stream
Extension--Sargasso Sea, (2) monsoon-dominated North Indian Ocean, (3) Western
Pacific Warm Pool--Philippine Sea, (4) Humboldt Current System, and (5)
Kuroshio--Oyashio Extension.}
\label{fig:regional-hotspot-map}
\end{figure}

The regional analysis compares forecast errors across five process-aligned
ocean domains represented in the regional error trajectories: (1) the Gulf
Stream Extension--Sargasso Sea, (2) the monsoon-dominated North Indian Ocean,
(3) the Western Pacific Warm Pool--Philippine Sea, (4) the Humboldt Current
System, and (5) the Kuroshio--Oyashio Extension. Figure~%
\ref{fig:regional-hotspot-map} shows their spatial extent and fixed-cohort
event-frequency context, while Figure~%
\ref{fig:five-region-all-event-rmse} compares the lead-time RMSE trajectories
of all four models for the five forecast variables in each region.

Seasonal robustness is evaluated for December--February, March--May,
June--August, and September--November. Figure~%
\ref{fig:global-calendar-season-rmse} reports the global seasonal RMSE
trajectories, and Figures~\ref{fig:northern-hemisphere-season-rmse} and~%
\ref{fig:southern-hemisphere-season-rmse} repeat the comparison within the
Northern and Southern Hemispheres, respectively. Together, these regional and
seasonal panels show whether model differences persist across distinct ocean
regimes and annual-cycle phases.
\FloatBarrier

\subsection{Additional Evaluations and Case Studies}
\label{app:additional-evaluations}

\label{app:event-attribute-sensitivity}
\noindent\textbf{Event attribute sensitivity.}\quad
Figures~\ref{fig:attribute-temperature-plate-01}--%
\ref{fig:attribute-sea_surface_height-plate-03} comprise 15 plates (three per
forecast variable) showing class-specific associations of normalized
intensity, duration, and maximum affected area with mean event-region RMSE over
Days~1--7. The three log-transformed attributes are standardized and entered
jointly within each event class. Curves span the
empirical P5--P95 raw-attribute range; shading denotes 95\% issue-date
cluster-bootstrap intervals from 5,000 resamples, and $q$ values use
Benjamini--Hochberg correction. These profiles are adjusted associations, not
causal effects.

\medskip
\label{app:ocean-depth-results}
\noindent\textbf{Depth-dependent forecast accuracy.}\quad
Figure~\ref{fig:depth-event-class-radars} resolves event-class error profiles
at five nominal subsurface depths (50, 100, 200, 300, and 500~m). Rows denote
depth and columns denote temperature, salinity, and zonal and meridional
currents. For each event class, model, variable, depth, and lead day, RMSE is
first pooled over the event-region cells and available issue dates using
cosine-latitude weights. Each radar value is then the arithmetic mean of the
seven class-specific daily RMSE values on Days~1--7, and each spoke denotes
one of the 17 gridded event classes.

Figure~\ref{fig:depth-class-equal-lead-rmse} uses the same class-specific
scores to show their lead-time evolution. At each depth, variable, model, and
lead day, the plotted value is the equal arithmetic mean of the 17 event-class
RMSE values, so every event class receives the same weight. Glo12v4, XiHe, and
WenHai are evaluated through Day~10 and LangYa through Day~7. The radial and
vertical scales are fixed within each variable across all five depth rows to
support direct depth comparison.

Both figures use the nearest model-native depth level. The nominal 50-m row
corresponds to approximately 40.34~m for XiHe and WenHai and 47.37~m for
Glo12v4 and LangYa; the other rows use the listed OceanBench depth levels.
Across models and leads, temperature RMSE is largest near 100~m, whereas
salinity and current RMSE generally decrease with depth.

\medskip
\label{app:compound-event-results}
\noindent\textbf{Compound event evaluation.}\quad
The five cohorts are (1) a marine heatwave (MHW) with a high-salinity extreme,
(2) an MHW with an extreme current (high current speed), (3) an MHW with a
low-primary-production extreme, (4) an MHW with a low-oxygen extreme, and
(5) a marine cold spell (MCS) with a high-nitrate extreme. Each cohort is the
same-day overlap of its two parent extremes in the same $0.25^\circ$ grid
cell. Figures~\ref{fig:compound-temperature-rmse}--%
\ref{fig:compound-sea-surface-height-bias} contain one RMSE--bias pair for
each of the five forecast variables across the five predefined compound-event
cohorts. The trajectories show how errors in temperature, salinity, zonal and
meridional currents, and sea-surface height evolve over Days~1--10 when two
extreme conditions occur together.

\medskip
\label{app:reanalysis-input-results}
\noindent\textbf{Reanalysis-based configuration.}\quad
Figures~\ref{fig:reanalysis-temperature-rmse}--%
\ref{fig:reanalysis-sea-surface-height-bias} provide one RMSE--bias panel for
each of the five forecast variables under the matched-valid reanalysis-input
configuration. XiHe and WenHai use GLORYS12 ocean states and ERA5 forcing; the
same fixed event cohorts, Days~1--10 union regions, valid dates, and latitude
weighting are retained. Of 180
model--event-type--variable RMSE trajectories, 178 increase from Day~1 to
Day~10; WenHai is lower than XiHe in 896 of 900 matched comparisons. These
comparisons diagnose sensitivity to the complete input pipeline rather than an
isolated causal effect of initialization.

\medskip
\label{app:additional-case-studies}
\noindent\textbf{Extreme event case studies.}\quad
Figures~\ref{fig:case-studies-temperature-extremes}--%
\ref{fig:case-studies-silicate-extremes} comprise nine plates covering all 18
event types, with two paired event types in each plate. For each type,
the three rows progress from the global evaluation cohort to the most populous
eligible cohort among the five predefined regions and then to one regional
event. The representative event is selected solely by spatial morphology: we
retain single-component fixed evaluation regions and choose the largest by
physical area, without using any forecast error. All curves report surface
temperature so that model behaviour remains comparable across event types.
Global and regional curves are event-equal means of area-weighted event
scores; the final row reports the selected event directly. LangYa is available
through Day~7, whereas the other systems are available through Day~10.

\section{Limitations and Broader Impacts}
\label{app:limitations-impacts}

\subsection{Limitations}

The benchmark evaluates four forecasting systems over a one-year weekly
forecast period and is restricted to variables shared across those systems.
Biogeochemical event types are included in event-region forecast and physical
diagnostic analyses but cannot be directly verified from forecast
biogeochemical masks because the evaluated systems do not provide the required
outputs. Attribute-response profiles are adjusted associations rather than
causal effects. Finally, the reanalysis-based comparison changes both ocean
initial states and atmospheric forcing and should therefore be interpreted as
an input-pipeline sensitivity analysis rather than an isolated initialization
effect.

\subsection{Broader Impacts}

ExtremeOceanBench is intended to support more transparent evaluation of ocean
forecasting systems under rare and high-impact conditions. The benchmark may
help identify failure modes relevant to marine ecosystem monitoring,
navigation, fisheries, and other operational applications. Its scores do not
constitute guarantees of safety or event predictability and should not be used
as the sole basis for high-stakes decisions. Differences in observing systems,
reference products, regional data coverage, and climatological threshold
choices should be considered when interpreting model rankings.

\clearpage

\forecastAccuracyBlock
\FloatBarrier

\physicalConsistencyBlock
\FloatBarrier

\eventVerificationBlock
\FloatBarrier

\regionalVariabilityBlock
\FloatBarrier

\seasonalVariabilityBlock
\FloatBarrier

\begingroup
\makeatletter
\setlength{\@dblfptop}{0pt}
\setlength{\@dblfpsep}{8pt}
\setlength{\@dblfpbot}{0pt plus 1fil}
\makeatother
\eventattributesfirstfigure
{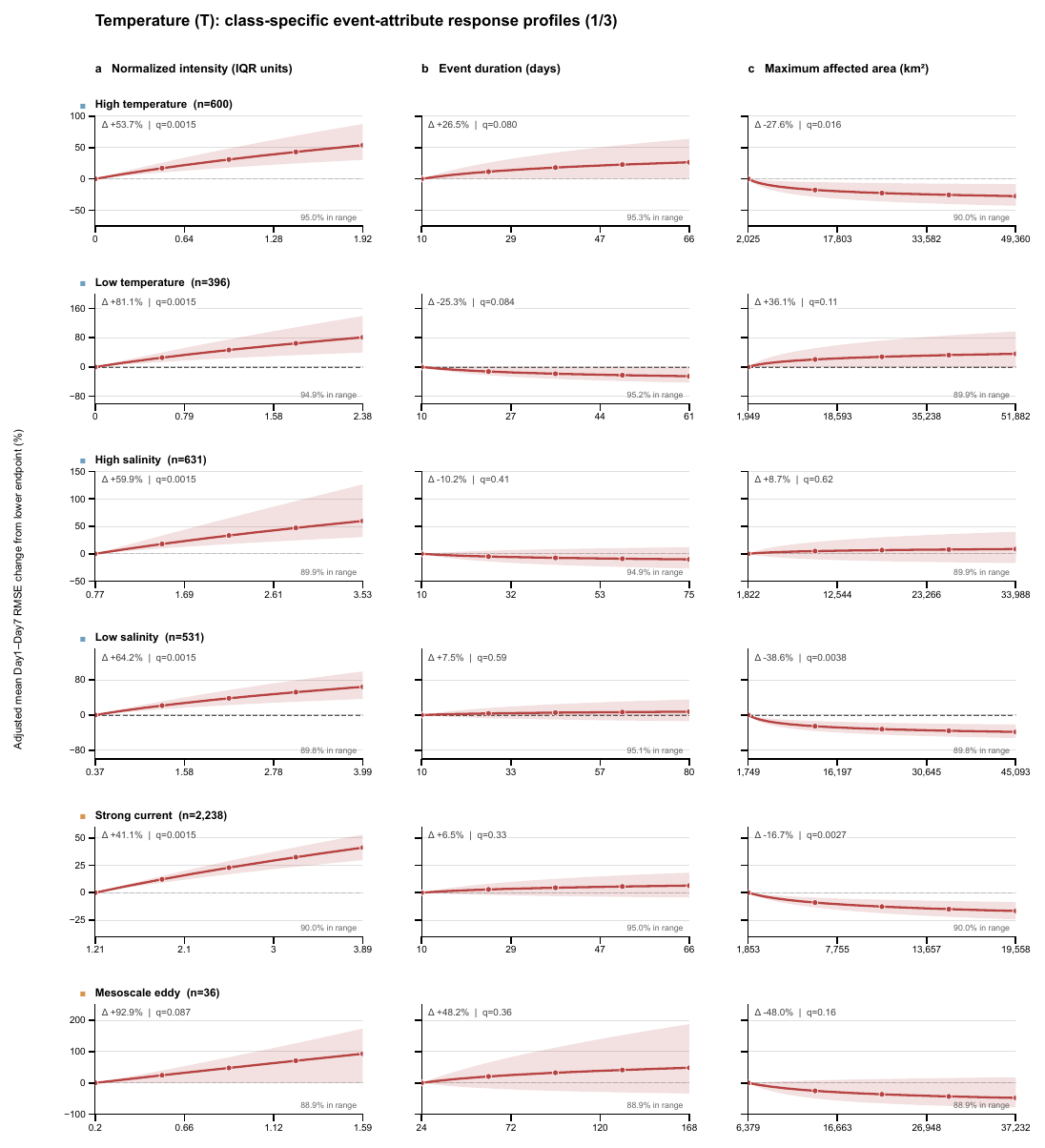}
{Class-specific profiles of mean Day~1--Day~7 temperature RMSE for the 6 event classes listed by row. Columns show normalized intensity, duration, and maximum affected area; shading denotes 95\% issue-date cluster-bootstrap intervals. $\Delta$ is the P5--P95 endpoint change; $q$ is BH-FDR-adjusted across 54 tests.}
{fig:attribute-temperature-plate-01}

\suppfigurecompact
{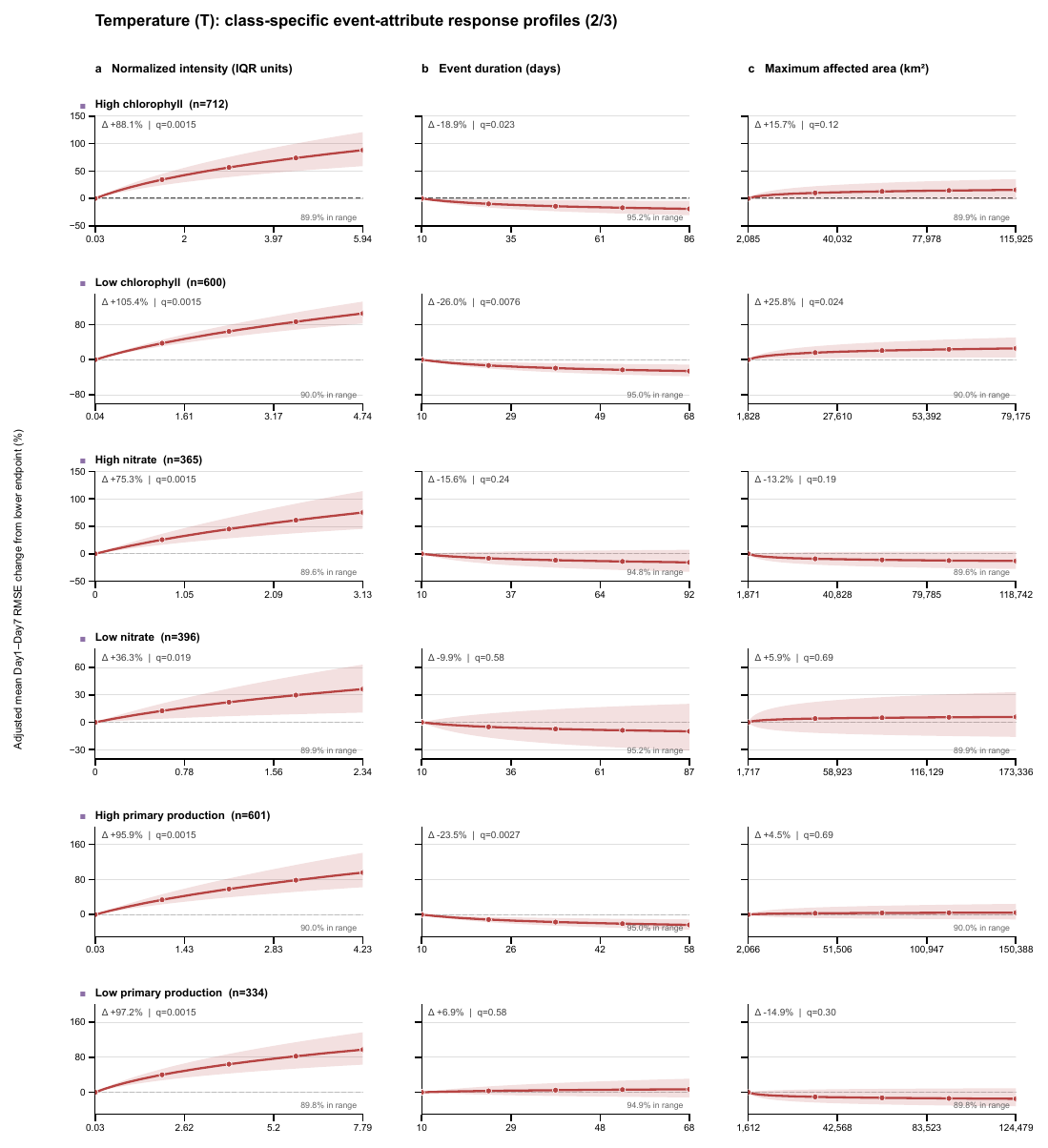}
{Class-specific profiles of mean Day~1--Day~7 temperature RMSE for the 6 event classes listed by row. Columns show normalized intensity, duration, and maximum affected area; shading denotes 95\% issue-date cluster-bootstrap intervals. $\Delta$ is the P5--P95 endpoint change; $q$ is BH-FDR-adjusted across 54 tests.}
{fig:attribute-temperature-plate-02}

\suppfigurecompact
{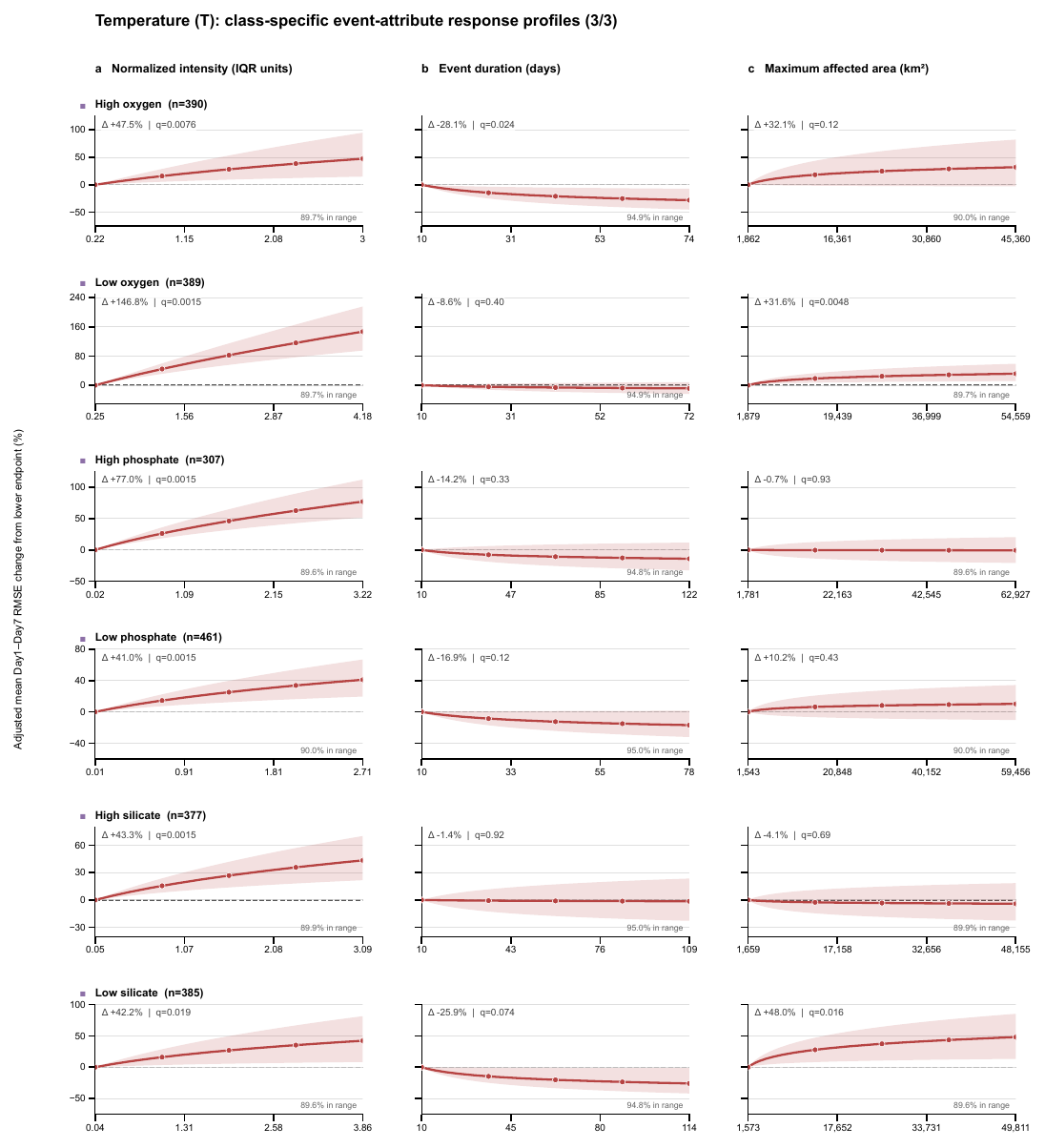}
{Class-specific profiles of mean Day~1--Day~7 temperature RMSE for the 6 event classes listed by row. Columns show normalized intensity, duration, and maximum affected area; shading denotes 95\% issue-date cluster-bootstrap intervals. $\Delta$ is the P5--P95 endpoint change; $q$ is BH-FDR-adjusted across 54 tests.}
{fig:attribute-temperature-plate-03}

\suppfigurecompact
{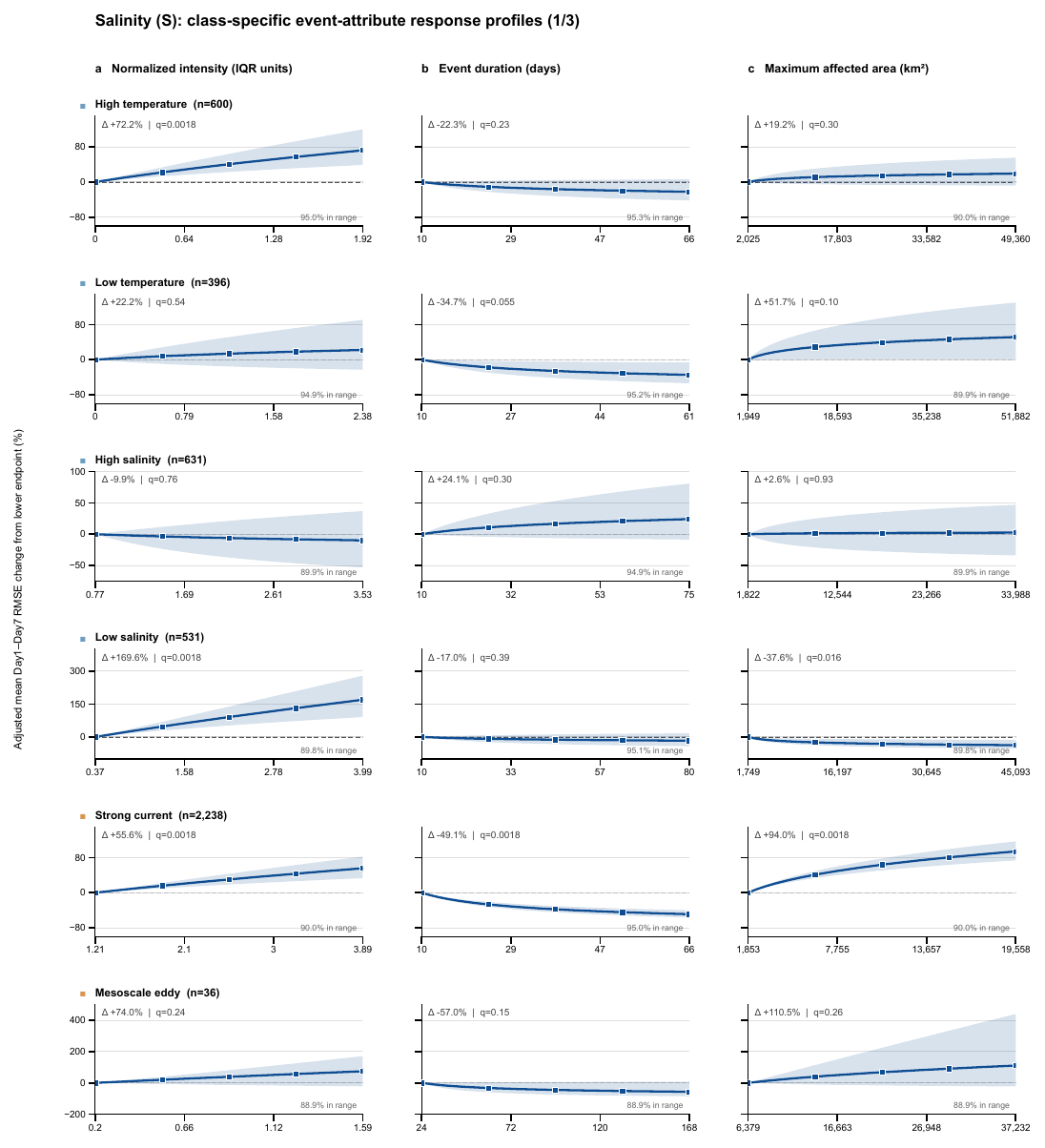}
{Class-specific profiles of mean Day~1--Day~7 salinity RMSE for the 6 event classes listed by row. Columns show normalized intensity, duration, and maximum affected area; shading denotes 95\% issue-date cluster-bootstrap intervals. $\Delta$ is the P5--P95 endpoint change; $q$ is BH-FDR-adjusted across 54 tests.}
{fig:attribute-salinity-plate-01}

\suppfigurecompact
{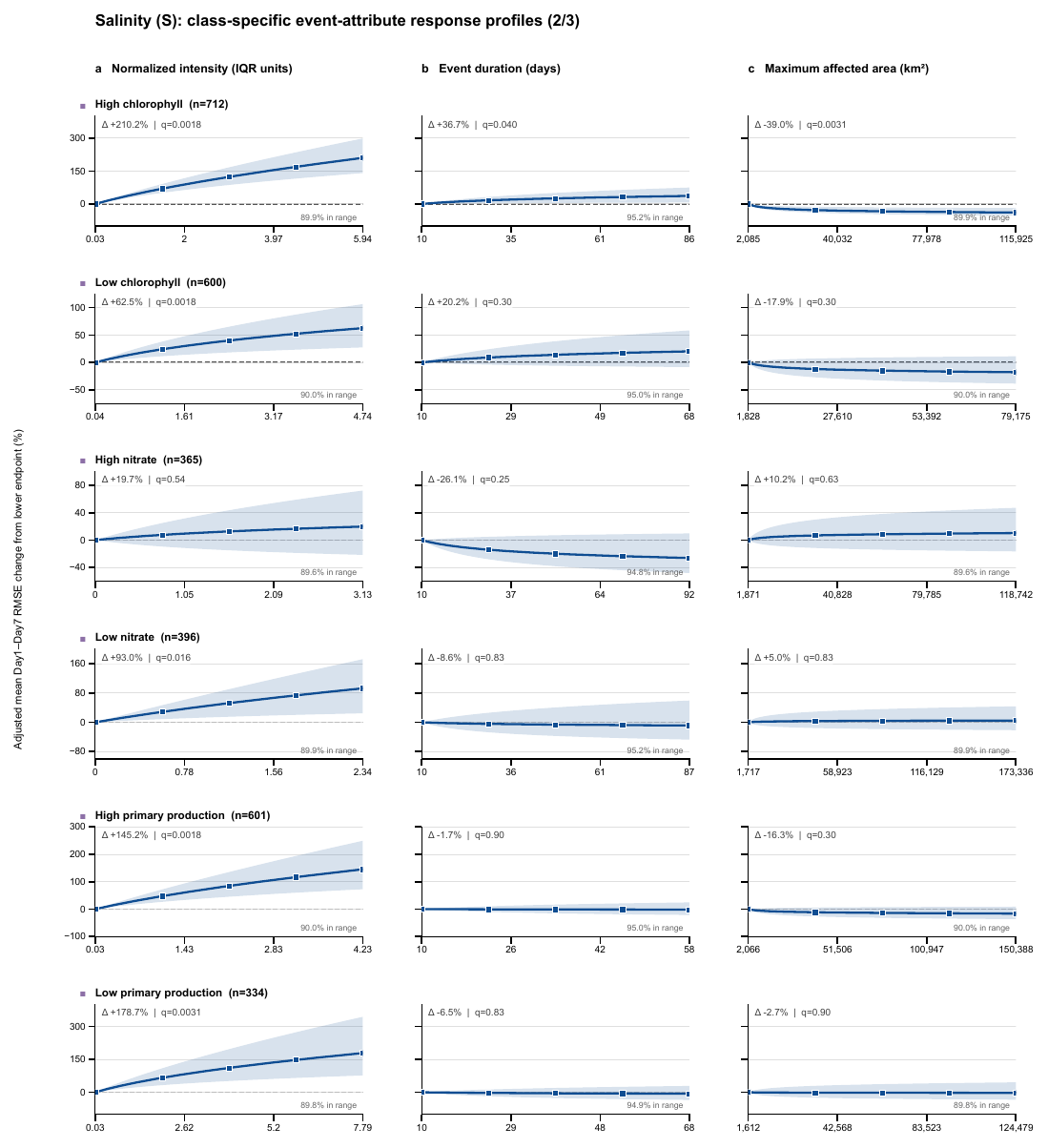}
{Class-specific profiles of mean Day~1--Day~7 salinity RMSE for the 6 event classes listed by row. Columns show normalized intensity, duration, and maximum affected area; shading denotes 95\% issue-date cluster-bootstrap intervals. $\Delta$ is the P5--P95 endpoint change; $q$ is BH-FDR-adjusted across 54 tests.}
{fig:attribute-salinity-plate-02}

\suppfigurecompact
{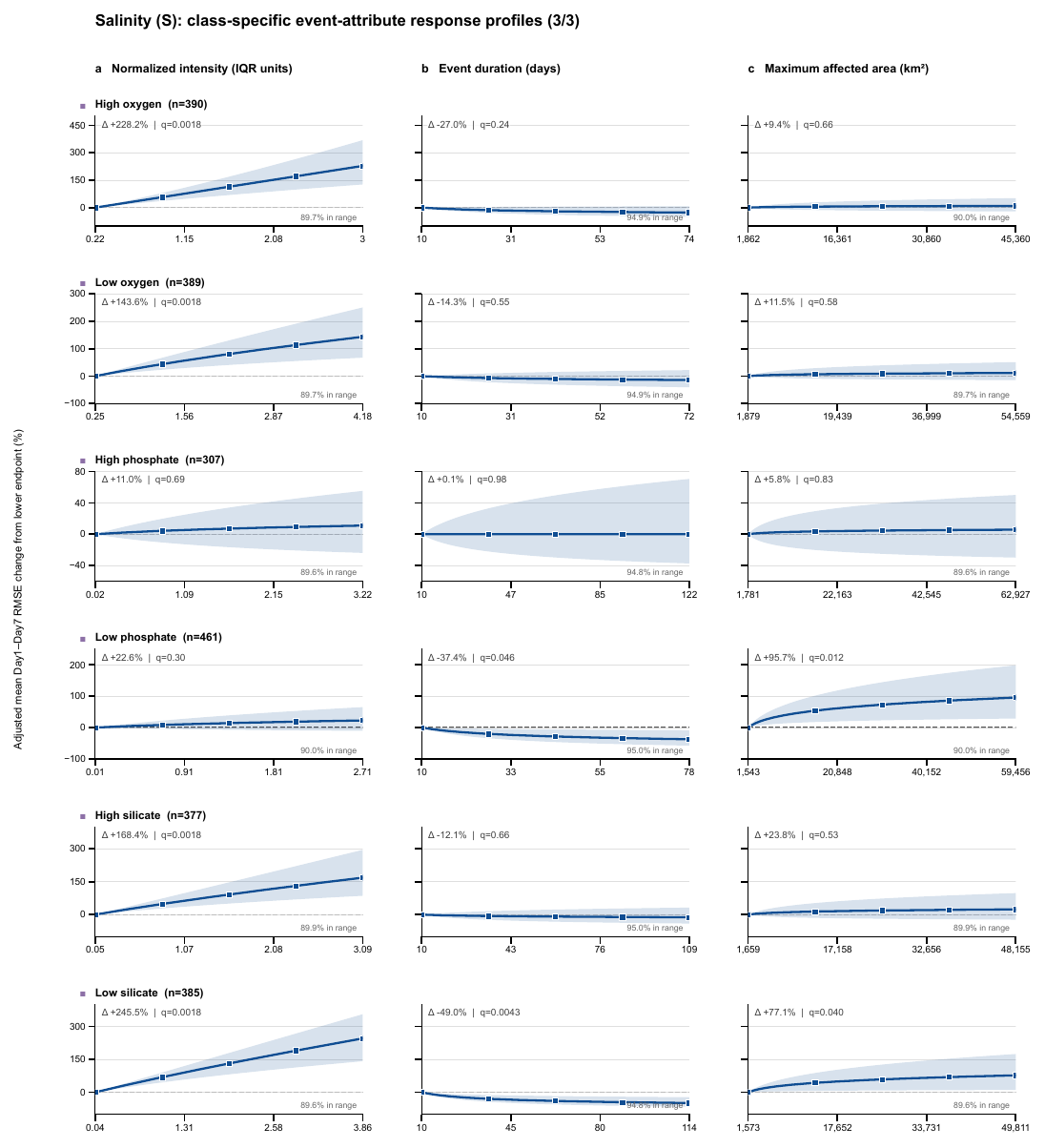}
{Class-specific profiles of mean Day~1--Day~7 salinity RMSE for the 6 event classes listed by row. Columns show normalized intensity, duration, and maximum affected area; shading denotes 95\% issue-date cluster-bootstrap intervals. $\Delta$ is the P5--P95 endpoint change; $q$ is BH-FDR-adjusted across 54 tests.}
{fig:attribute-salinity-plate-03}

\suppfigurecompact
{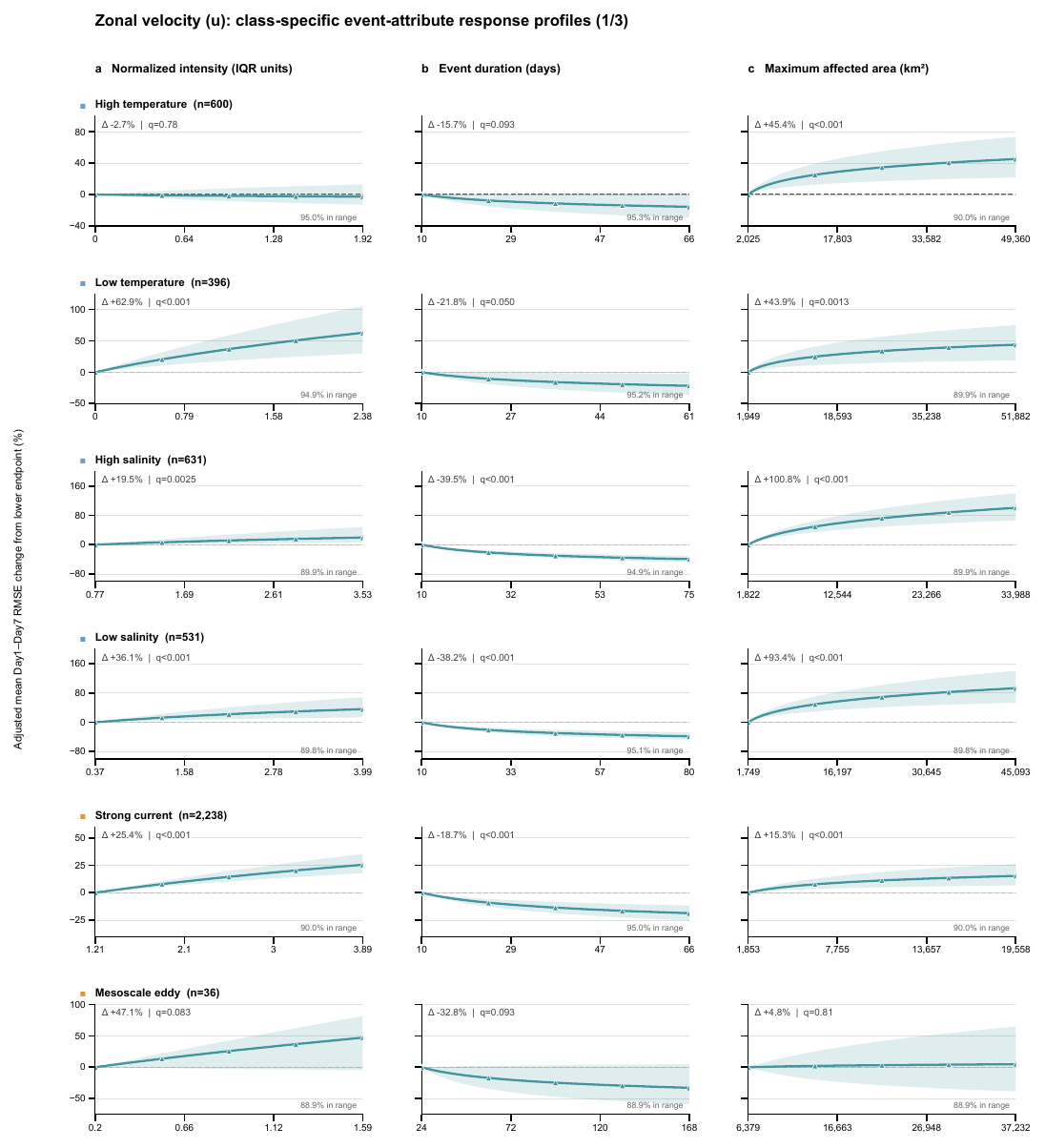}
{Class-specific profiles of mean Day~1--Day~7 zonal-current RMSE for the 6 event classes listed by row. Columns show normalized intensity, duration, and maximum affected area; shading denotes 95\% issue-date cluster-bootstrap intervals. $\Delta$ is the P5--P95 endpoint change; $q$ is BH-FDR-adjusted across 54 tests.}
{fig:attribute-zonal_velocity-plate-01}

\suppfigurecompact
{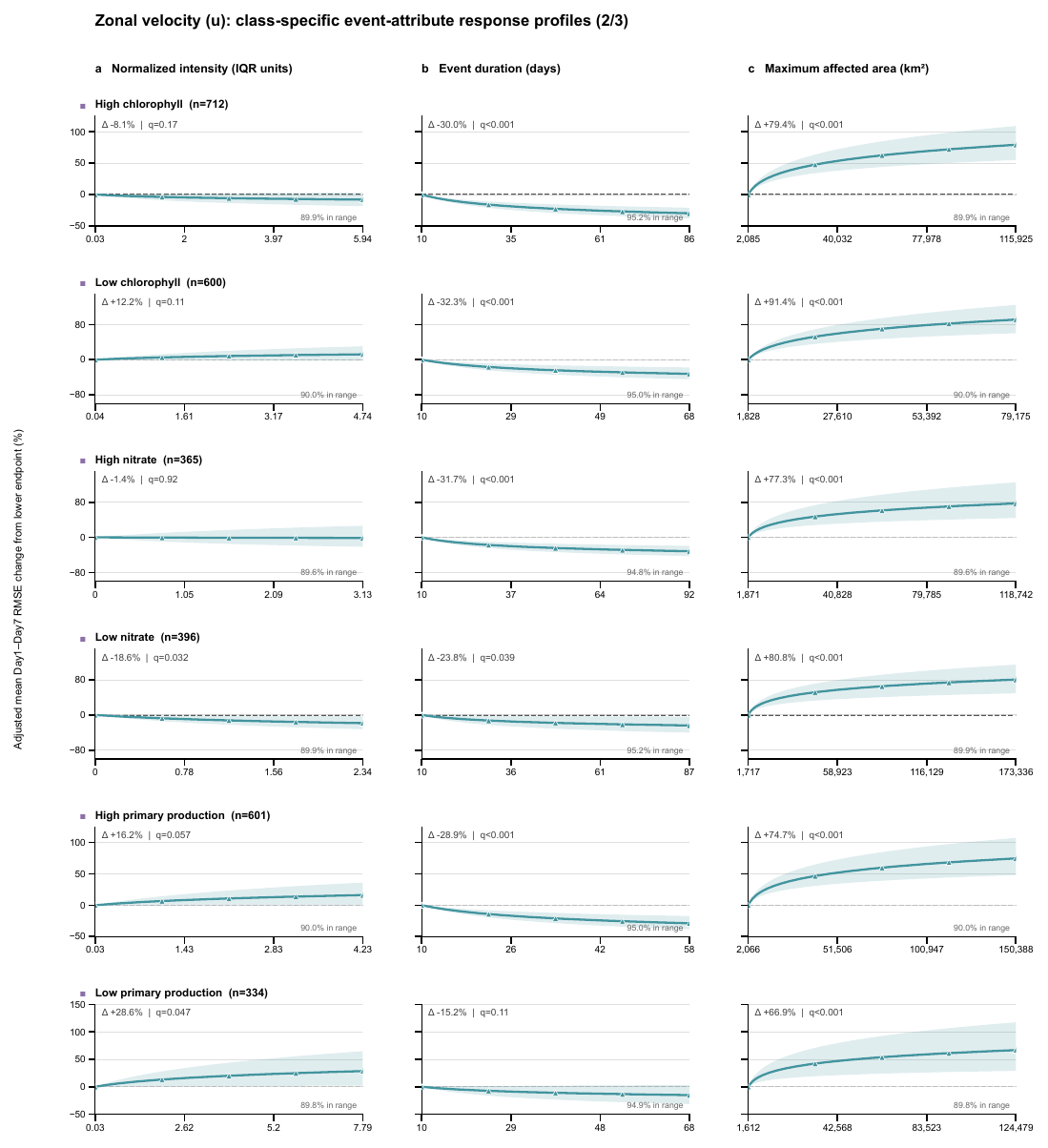}
{Class-specific profiles of mean Day~1--Day~7 zonal-current RMSE for the 6 event classes listed by row. Columns show normalized intensity, duration, and maximum affected area; shading denotes 95\% issue-date cluster-bootstrap intervals. $\Delta$ is the P5--P95 endpoint change; $q$ is BH-FDR-adjusted across 54 tests.}
{fig:attribute-zonal_velocity-plate-02}

\suppfigurecompact
{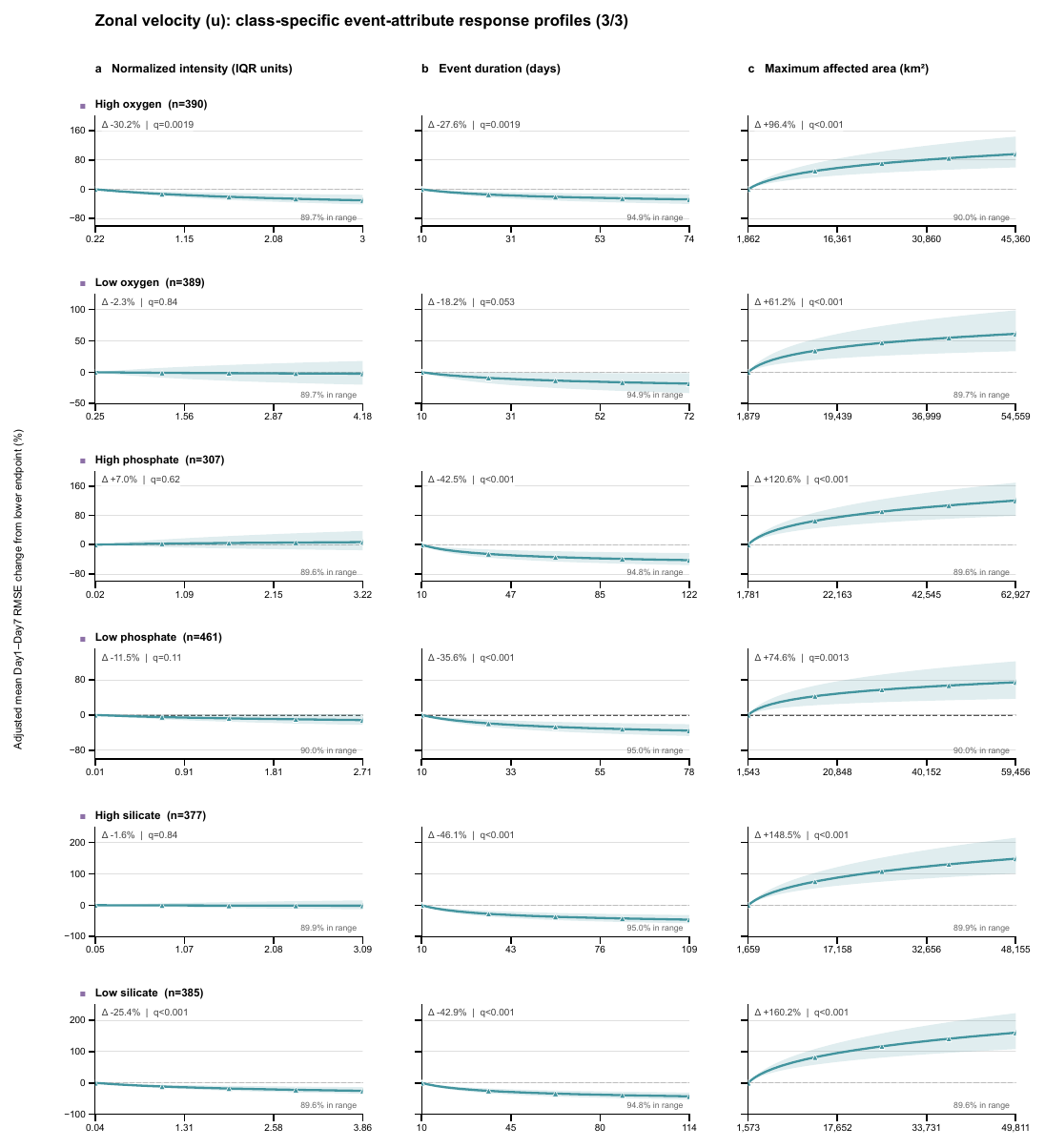}
{Class-specific profiles of mean Day~1--Day~7 zonal-current RMSE for the 6 event classes listed by row. Columns show normalized intensity, duration, and maximum affected area; shading denotes 95\% issue-date cluster-bootstrap intervals. $\Delta$ is the P5--P95 endpoint change; $q$ is BH-FDR-adjusted across 54 tests.}
{fig:attribute-zonal_velocity-plate-03}

\suppfigurecompact
{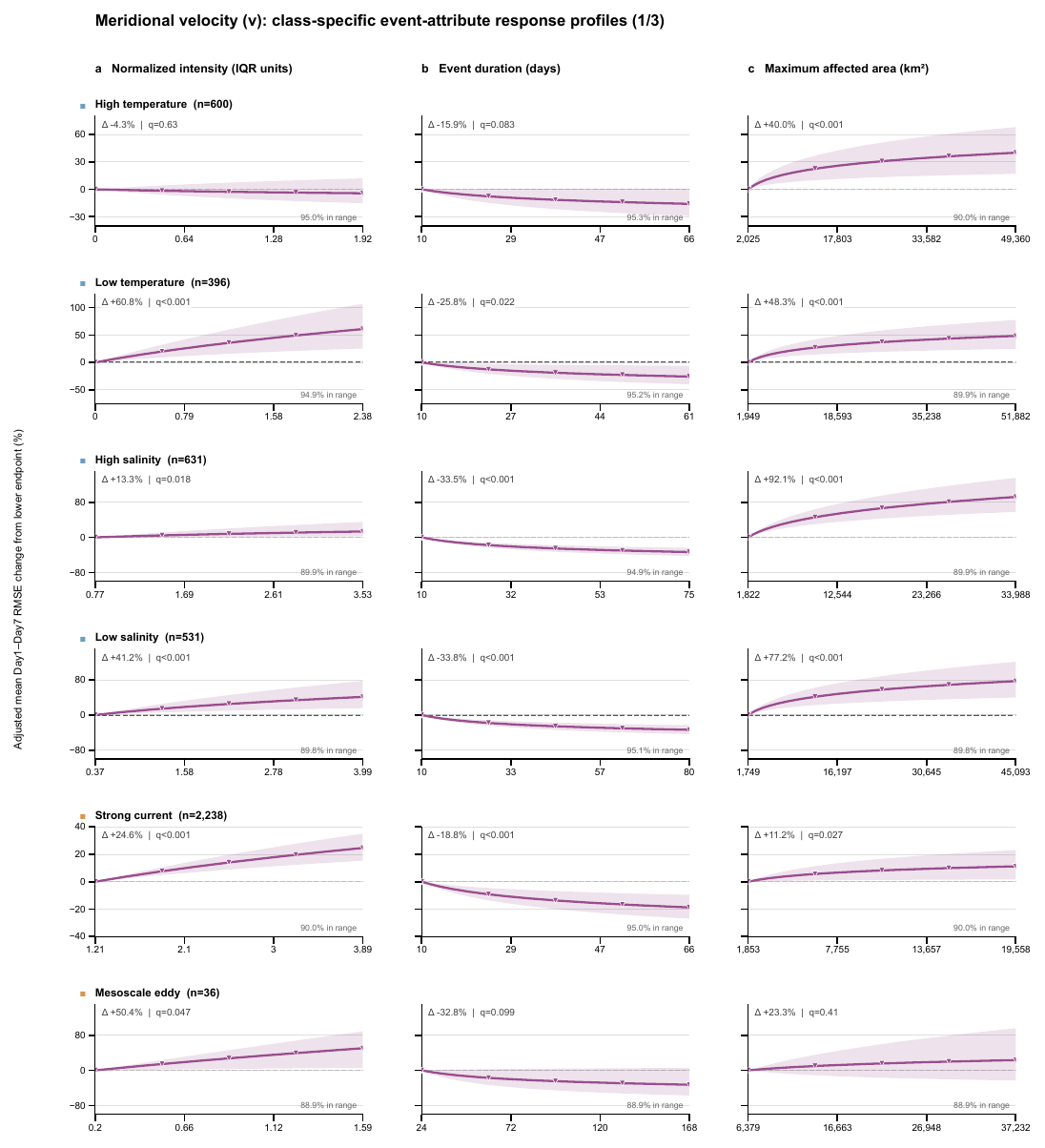}
{Class-specific profiles of mean Day~1--Day~7 meridional-current RMSE for the 6 event classes listed by row. Columns show normalized intensity, duration, and maximum affected area; shading denotes 95\% issue-date cluster-bootstrap intervals. $\Delta$ is the P5--P95 endpoint change; $q$ is BH-FDR-adjusted across 54 tests.}
{fig:attribute-meridional_velocity-plate-01}

\suppfigurecompact
{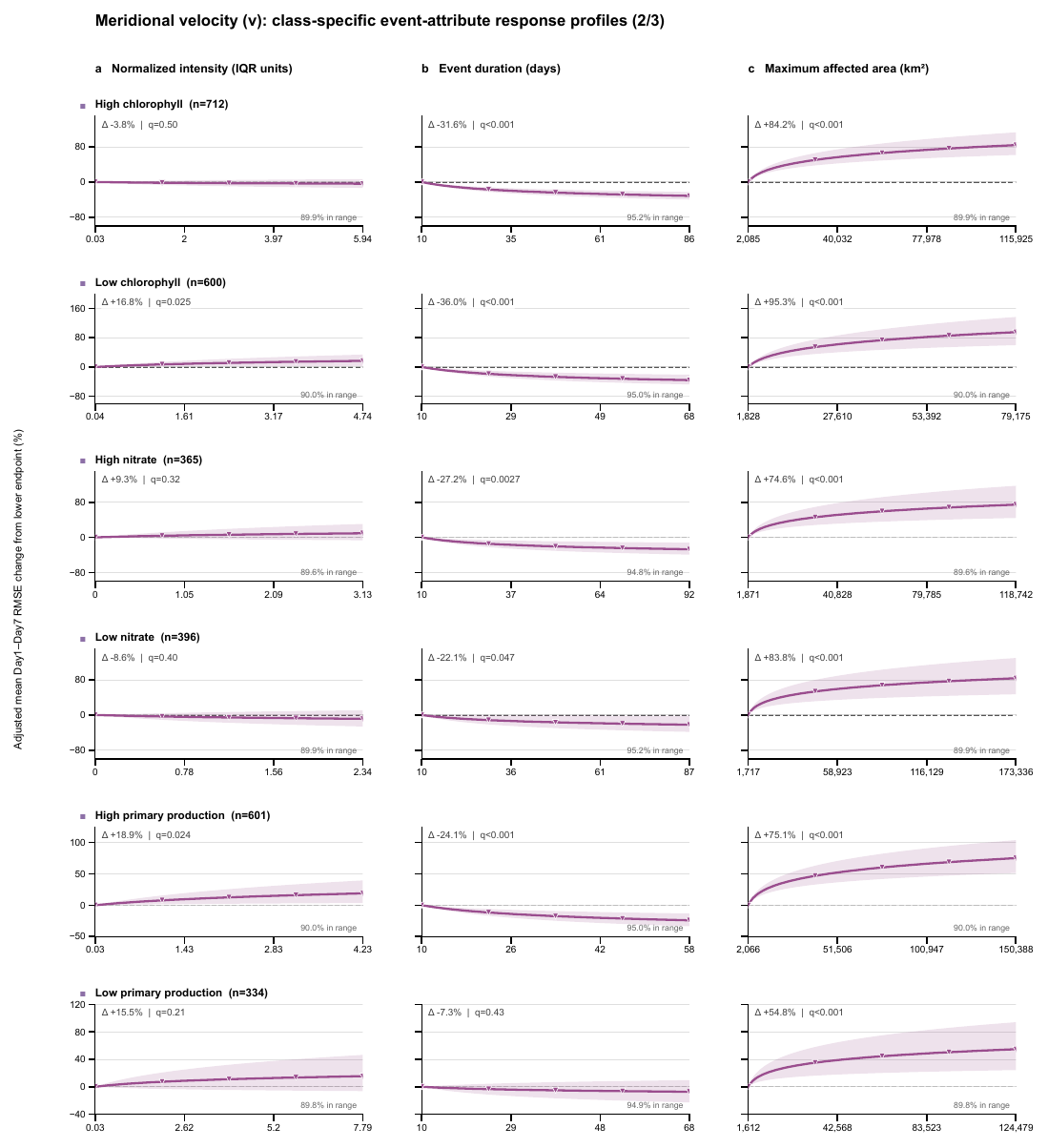}
{Class-specific profiles of mean Day~1--Day~7 meridional-current RMSE for the 6 event classes listed by row. Columns show normalized intensity, duration, and maximum affected area; shading denotes 95\% issue-date cluster-bootstrap intervals. $\Delta$ is the P5--P95 endpoint change; $q$ is BH-FDR-adjusted across 54 tests.}
{fig:attribute-meridional_velocity-plate-02}

\suppfigurecompact
{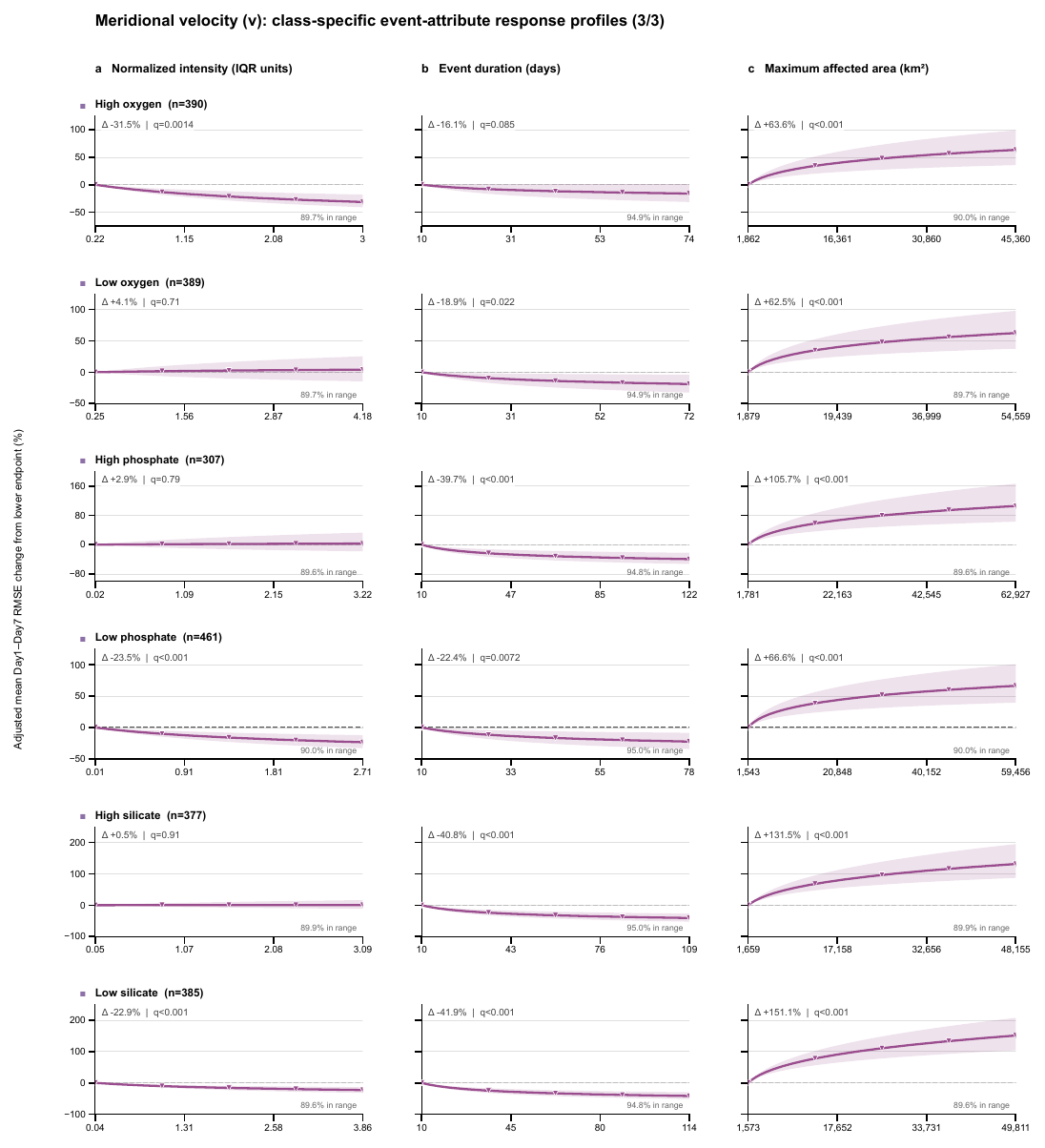}
{Class-specific profiles of mean Day~1--Day~7 meridional-current RMSE for the 6 event classes listed by row. Columns show normalized intensity, duration, and maximum affected area; shading denotes 95\% issue-date cluster-bootstrap intervals. $\Delta$ is the P5--P95 endpoint change; $q$ is BH-FDR-adjusted across 54 tests.}
{fig:attribute-meridional_velocity-plate-03}

\suppfigurecompact
{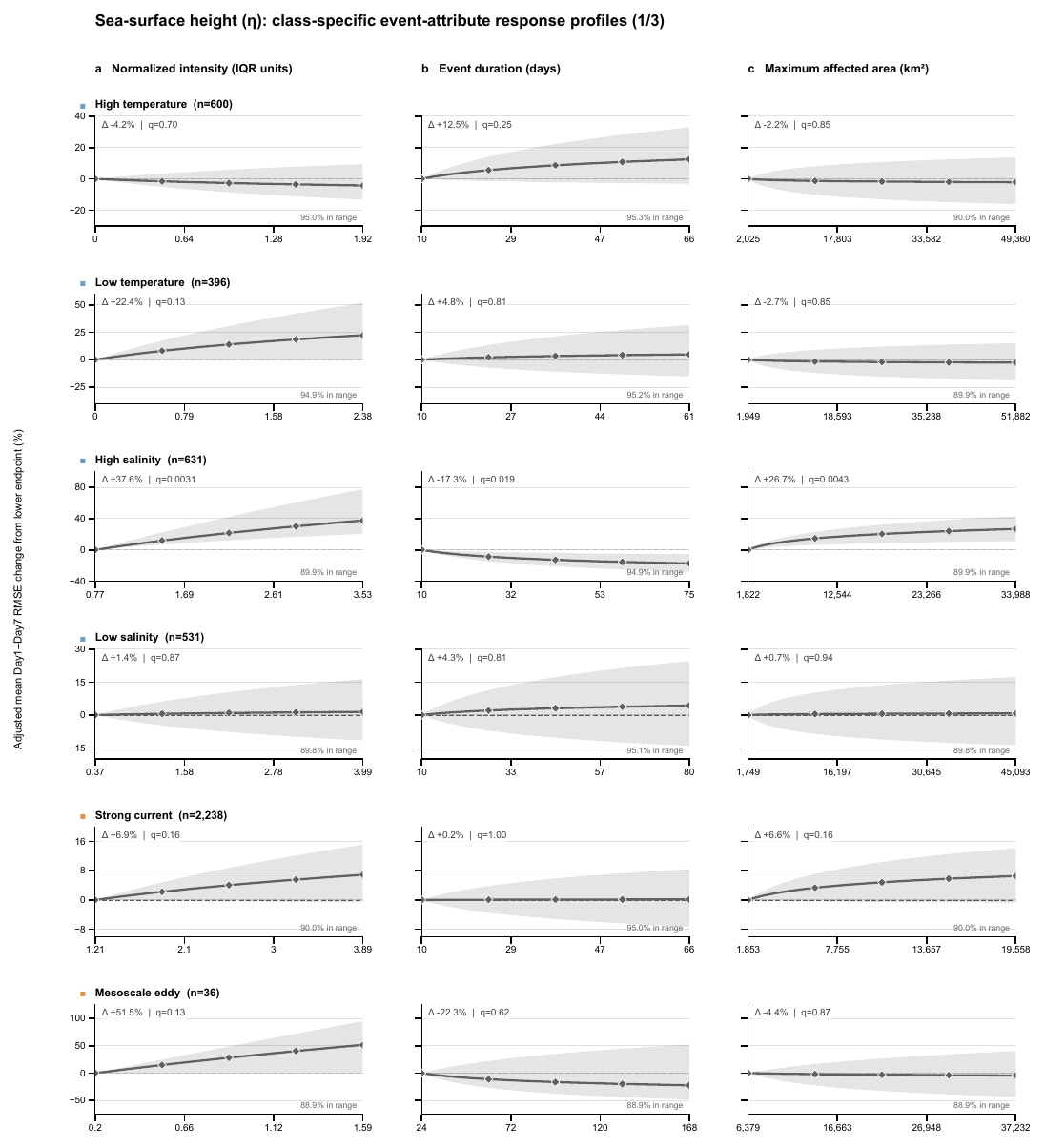}
{Class-specific profiles of mean Day~1--Day~7 sea-surface-height RMSE for the 6 event classes listed by row. Columns show normalized intensity, duration, and maximum affected area; shading denotes 95\% issue-date cluster-bootstrap intervals. $\Delta$ is the P5--P95 endpoint change; $q$ is BH-FDR-adjusted across 54 tests.}
{fig:attribute-sea_surface_height-plate-01}

\suppfigurecompact
{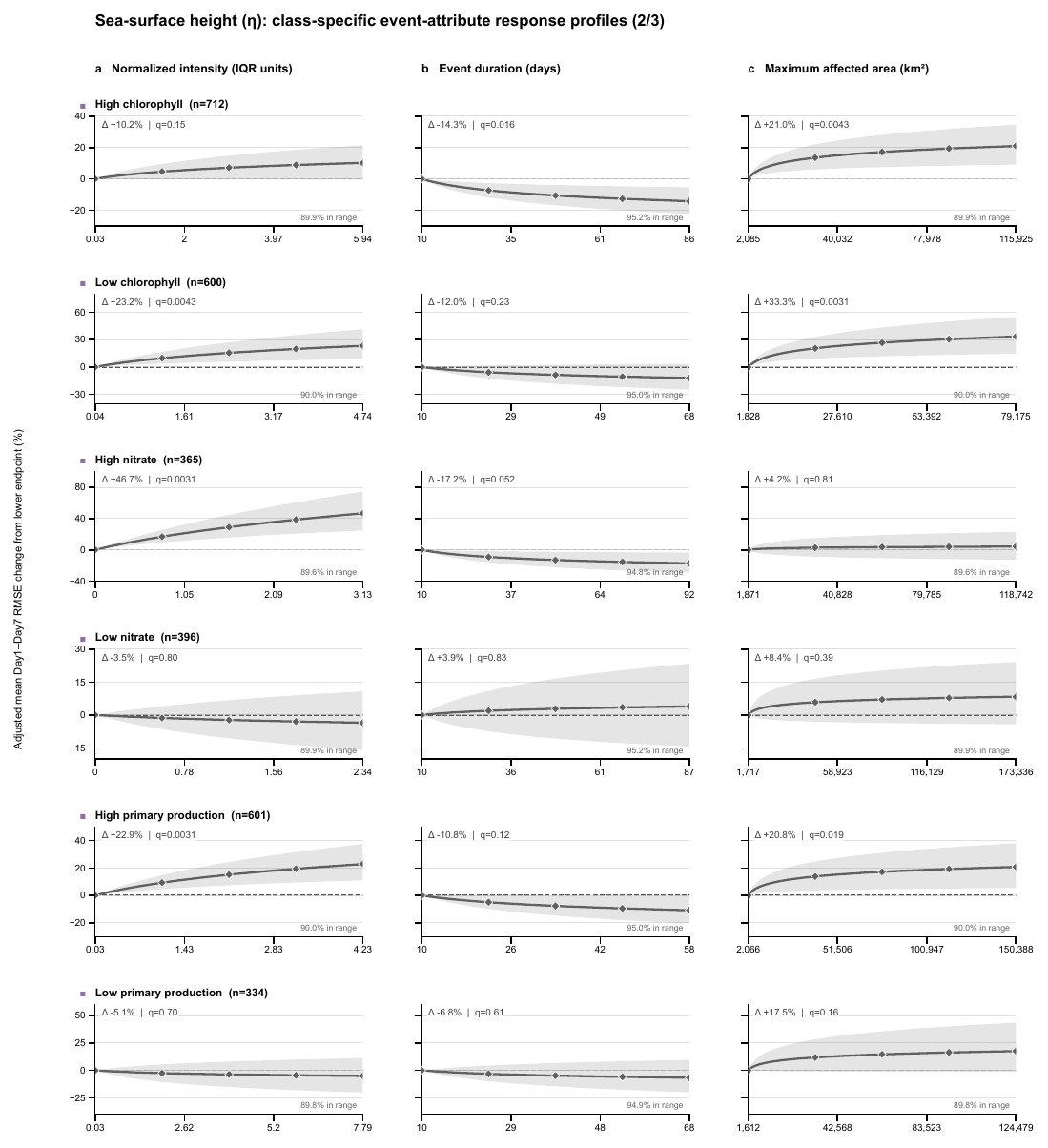}
{Class-specific profiles of mean Day~1--Day~7 sea-surface-height RMSE for the 6 event classes listed by row. Columns show normalized intensity, duration, and maximum affected area; shading denotes 95\% issue-date cluster-bootstrap intervals. $\Delta$ is the P5--P95 endpoint change; $q$ is BH-FDR-adjusted across 54 tests.}
{fig:attribute-sea_surface_height-plate-02}

\suppfigurecompact
{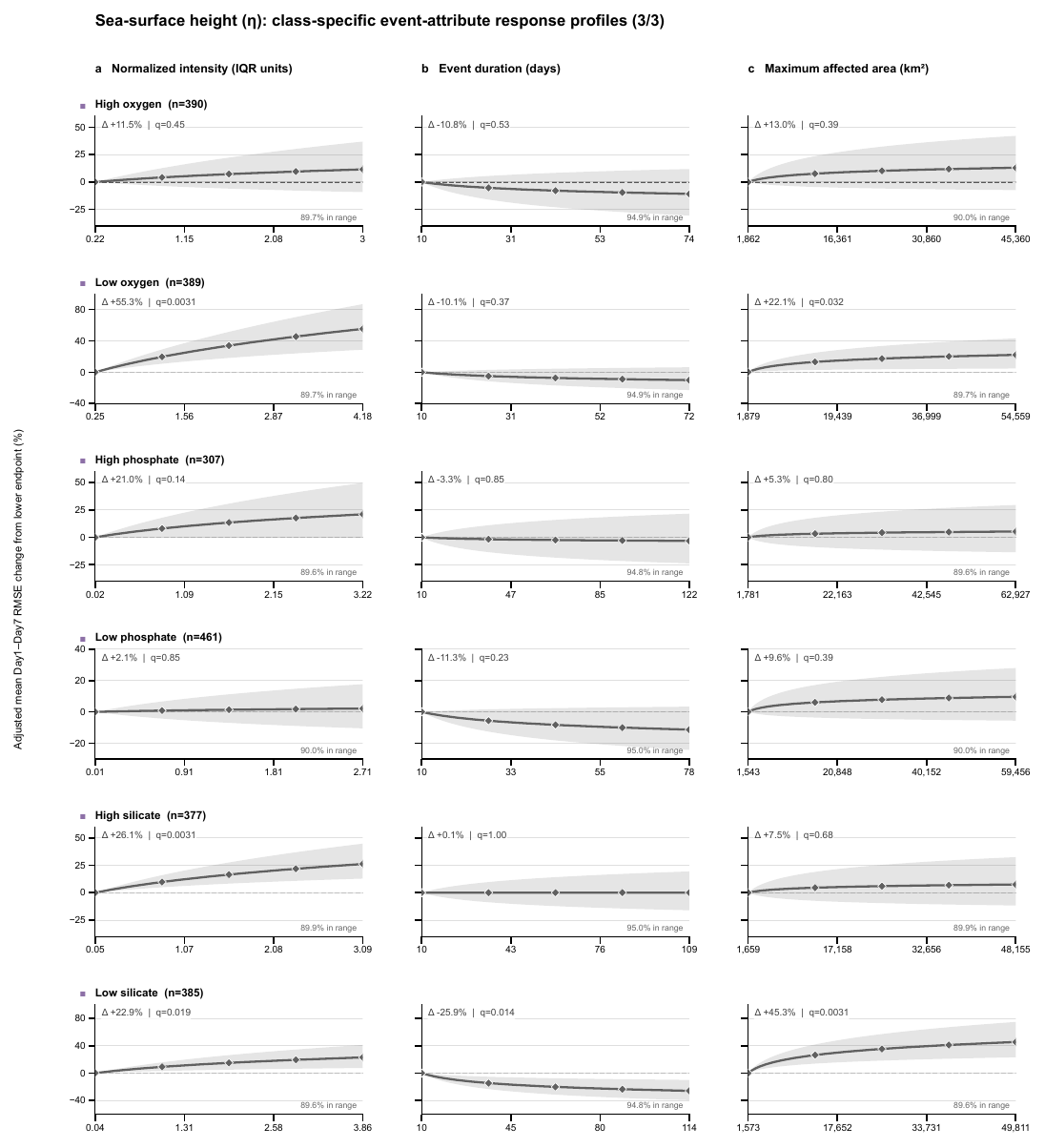}
{Class-specific profiles of mean Day~1--Day~7 sea-surface-height RMSE for the 6 event classes listed by row. Columns show normalized intensity, duration, and maximum affected area; shading denotes 95\% issue-date cluster-bootstrap intervals. $\Delta$ is the P5--P95 endpoint change; $q$ is BH-FDR-adjusted across 54 tests.}
{fig:attribute-sea_surface_height-plate-03}
\FloatBarrier
\endgroup

\suppfigurecompact
{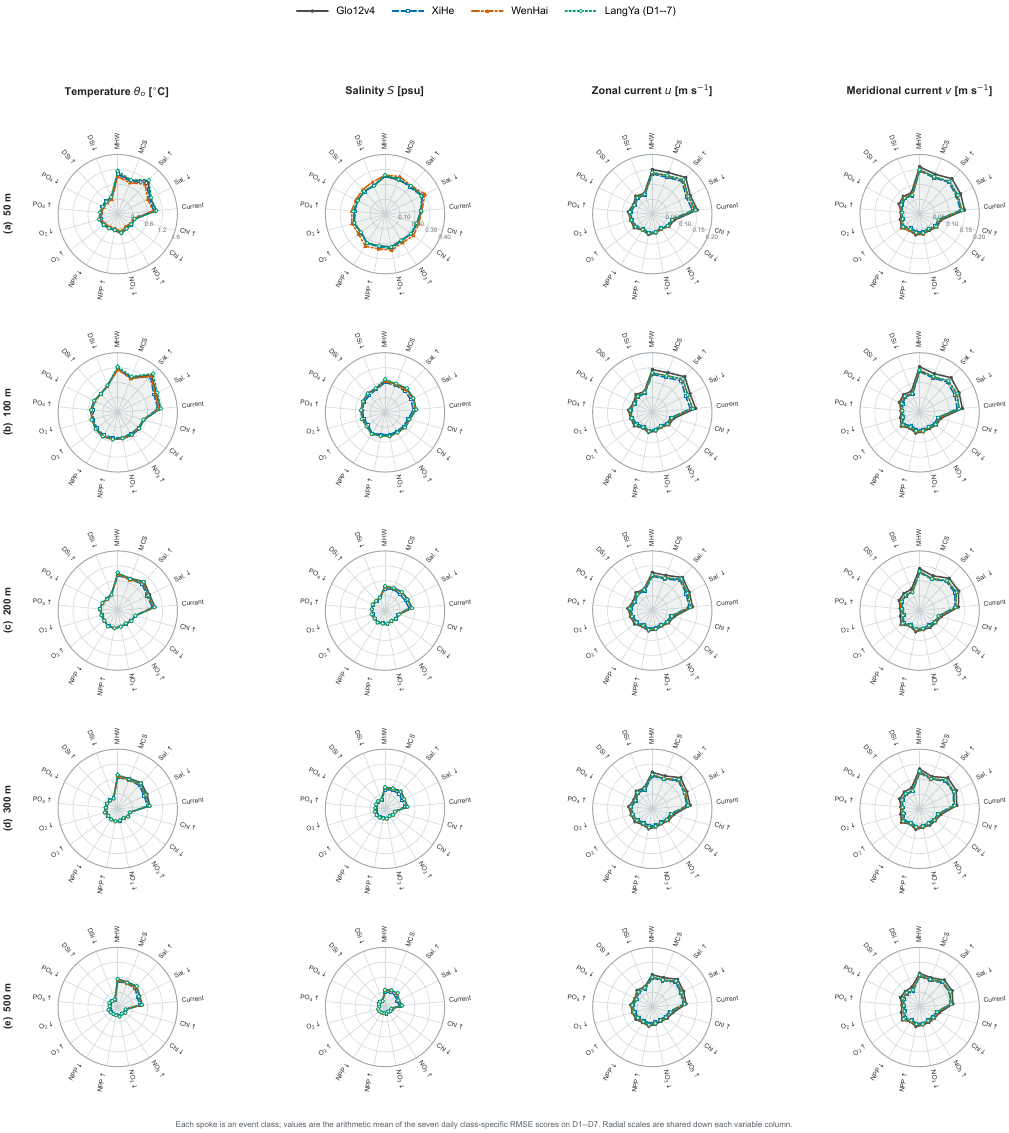}
{Event-class-resolved forecast RMSE at five subsurface depth labels. Rows show nominal depths of 50, 100, 200, 300, and 500~m, and columns show temperature, salinity, zonal current, and meridional current. Each spoke is one of the 17 gridded event classes and each curve is a forecasting model. A plotted value is the arithmetic mean over Days~1--7 of the daily cosine-latitude-weighted, class-specific event-region RMSE. Radial scales are shared down each variable column; values closer to the center indicate lower error.}
{fig:depth-event-class-radars}

\suppfigurecompact
{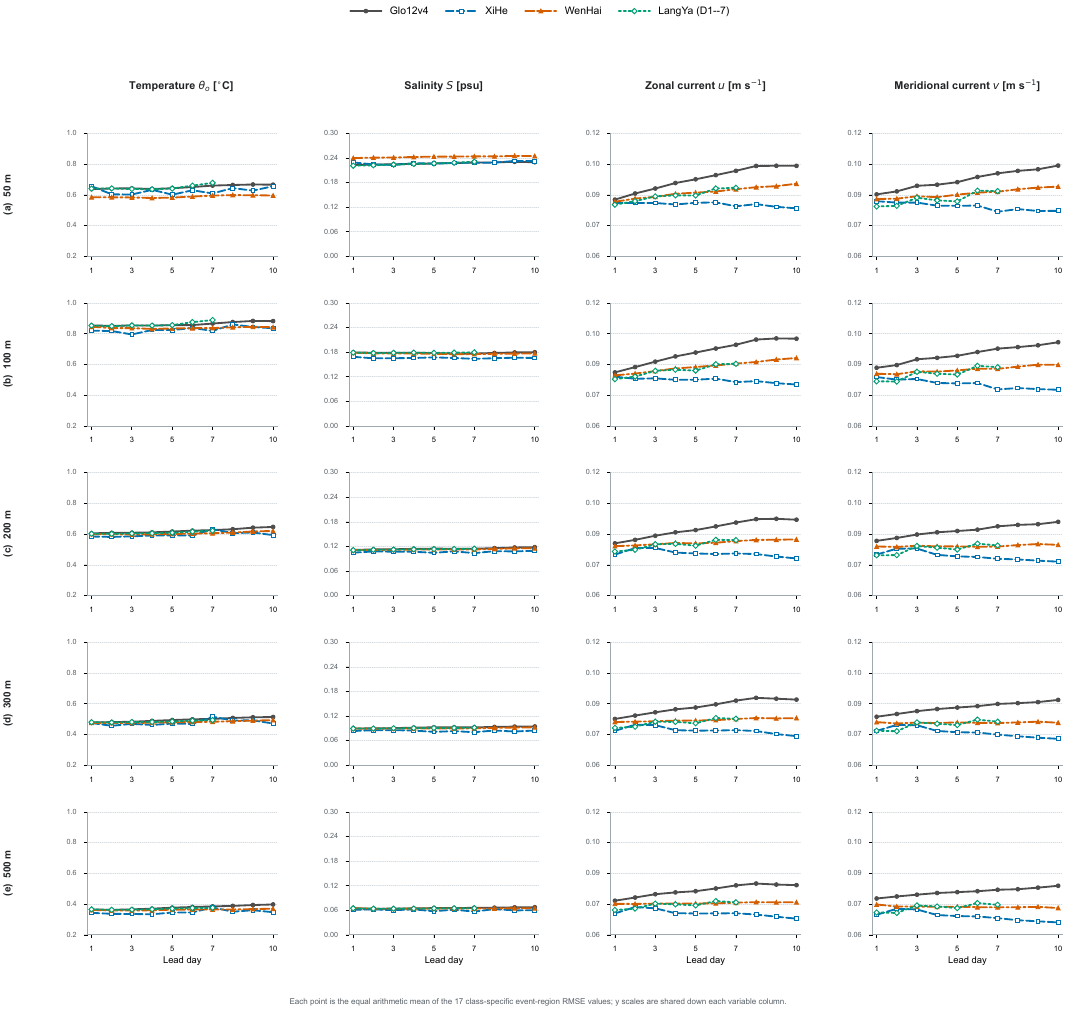}
{Lead-time evolution of forecast RMSE at five subsurface depth labels. Rows and columns follow Figure~\ref{fig:depth-event-class-radars}. At each lead day, the plotted value is the equal arithmetic mean of the 17 class-specific, cosine-latitude-weighted event-region RMSE values; it is not obtained by pooling grid cells across event classes. Vertical scales are shared down each variable column. Glo12v4, XiHe, and WenHai are evaluated through Day~10 and LangYa through Day~7.}
{fig:depth-class-equal-lead-rmse}
\FloatBarrier

\compoundEventBlock
\FloatBarrier

\reanalysisInitializationBlock
\FloatBarrier

\suppfigurecompact
{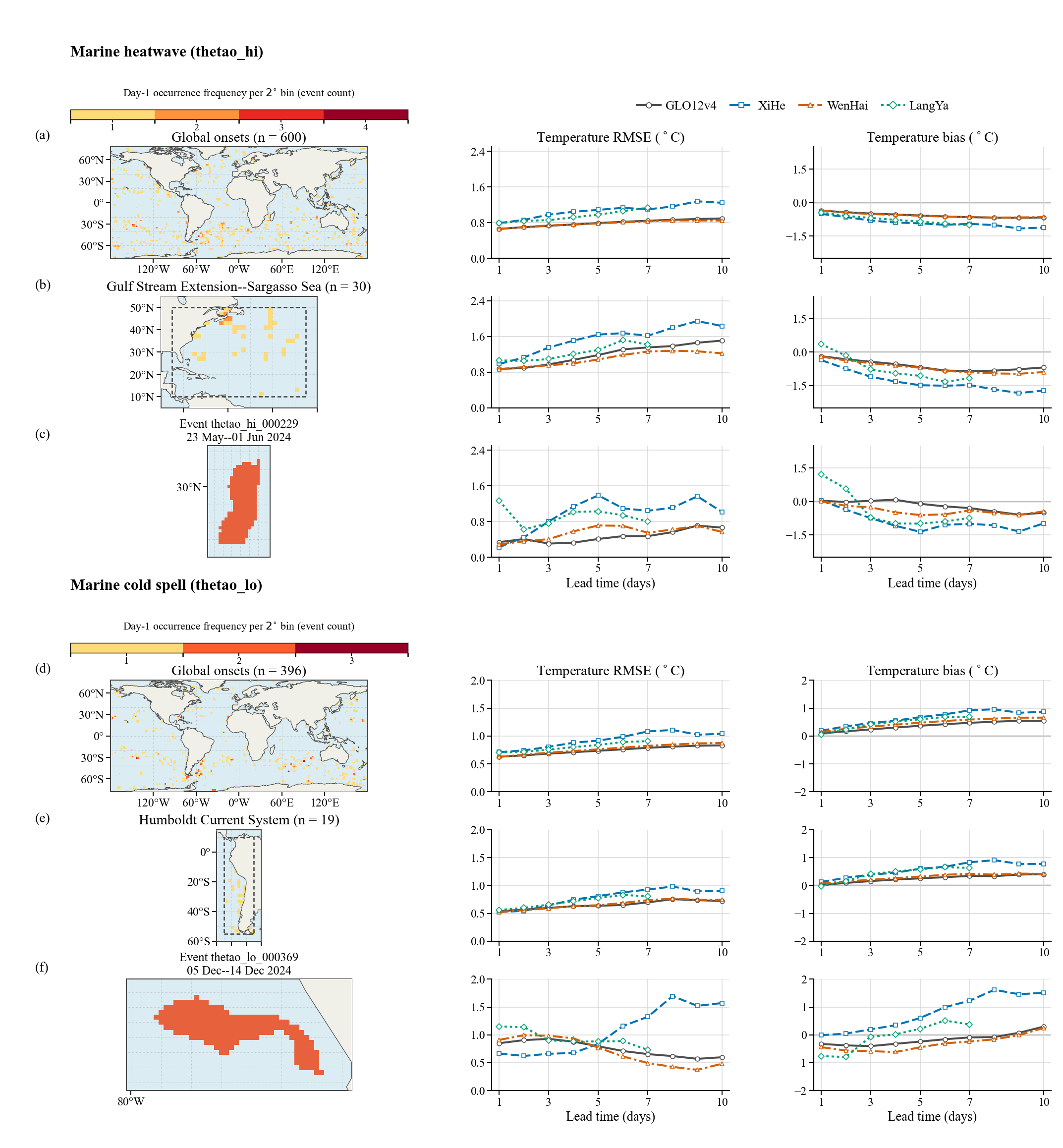}
{\textbf{Multiscale evaluation of marine heatwaves and marine cold spells.}
Panels (a)--(c) correspond to marine heatwaves and panels (d)--(f) to marine
cold spells. Within each triplet, the rows show the global cohort, the largest
five-region cohort, and the selected connected event. The left column gives
Day-1 event-occurrence frequency per $2^{\circ}$ bin, and the centre and right
columns give temperature RMSE and signed bias, respectively.}
{fig:case-studies-temperature-extremes}

\suppfigurecompact
{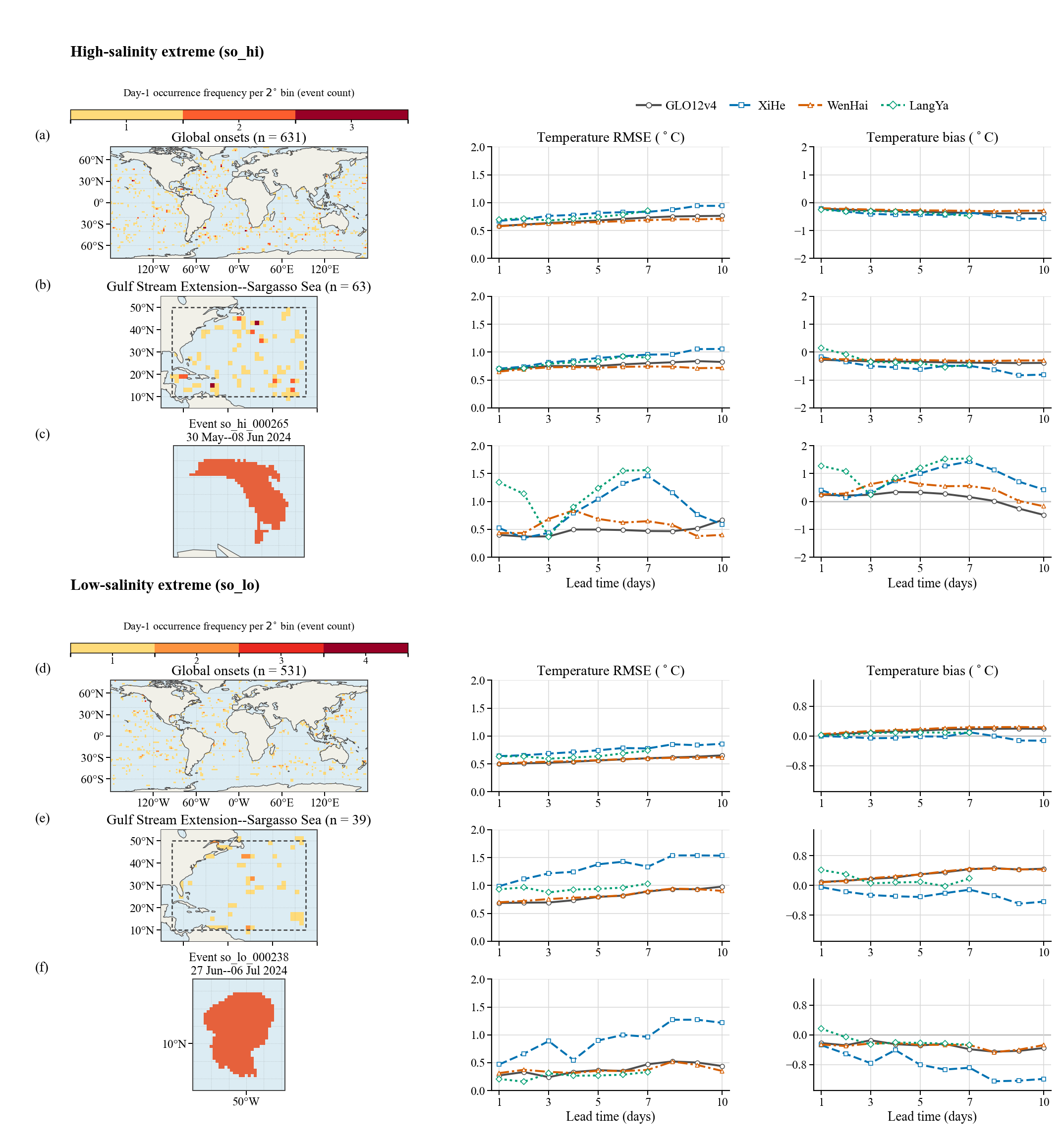}
{\textbf{Multiscale evaluation of high- and low-salinity extremes.}
Panels (a)--(c) correspond to high-salinity extremes and panels (d)--(f) to
low-salinity extremes. Within each triplet, the rows show the global cohort,
the largest five-region cohort, and the selected connected event. The left
column gives Day-1 event-occurrence frequency per $2^{\circ}$ bin, and the
centre and right columns give temperature RMSE and signed bias, respectively.}
{fig:case-studies-salinity-extremes}

\suppfigurecompact
{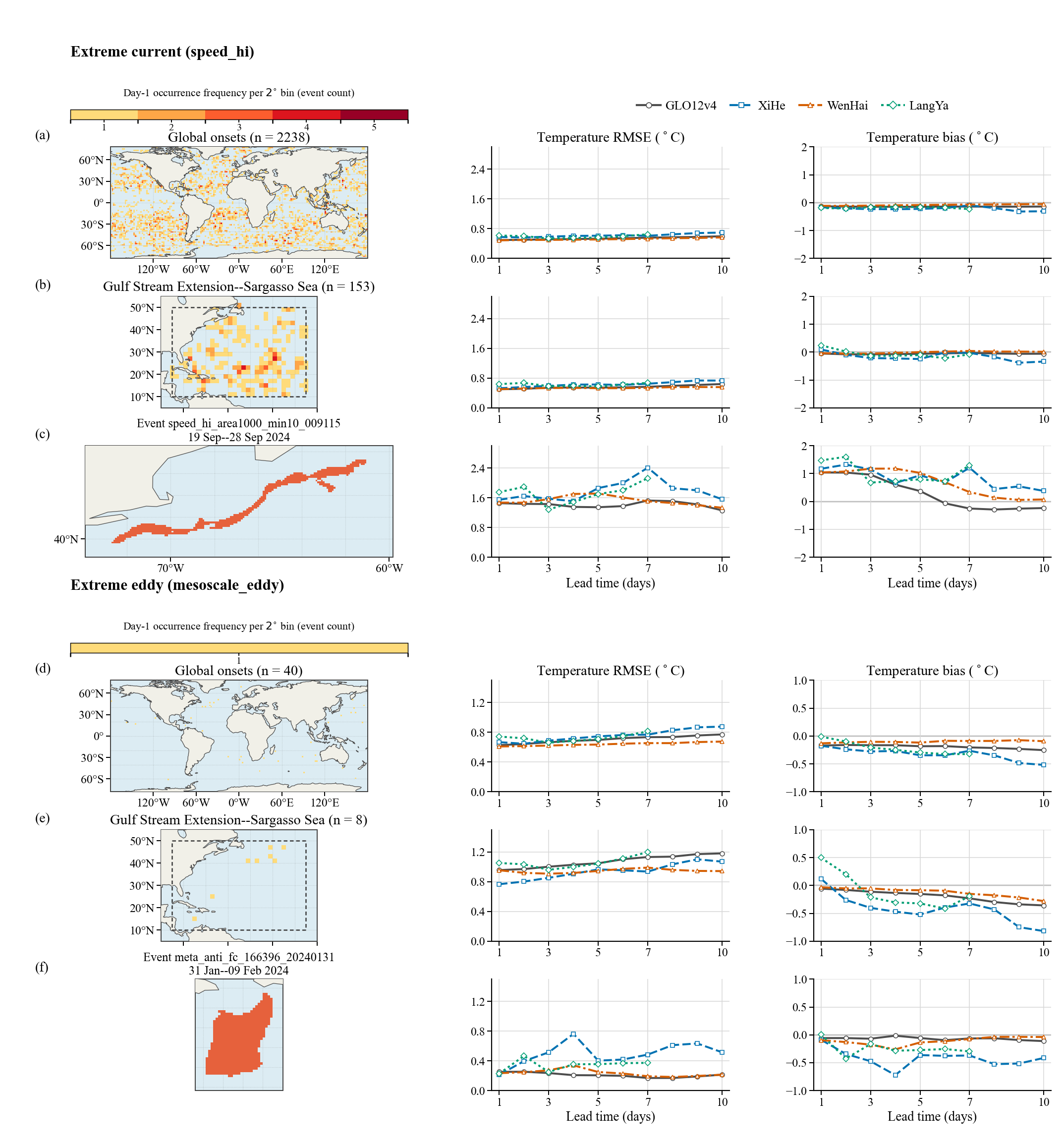}
{\textbf{Multiscale evaluation of extreme-current and extreme-eddy events.}
Panels (a)--(c) correspond to extreme currents and panels (d)--(f) to extreme
eddies. Within each triplet, the rows show the global cohort, the largest
five-region cohort, and the selected connected event. The current maps count
Day-1 event footprints intersecting each $2^{\circ}$ bin; the eddy maps count
Day-1 trajectory centres. The centre and right columns give temperature RMSE
and signed bias, respectively. The selected eddy region is the fixed union of
accepted reference contours over Days~1--10.}
{fig:case-studies-dynamical-extremes}

\suppfigurecompact
{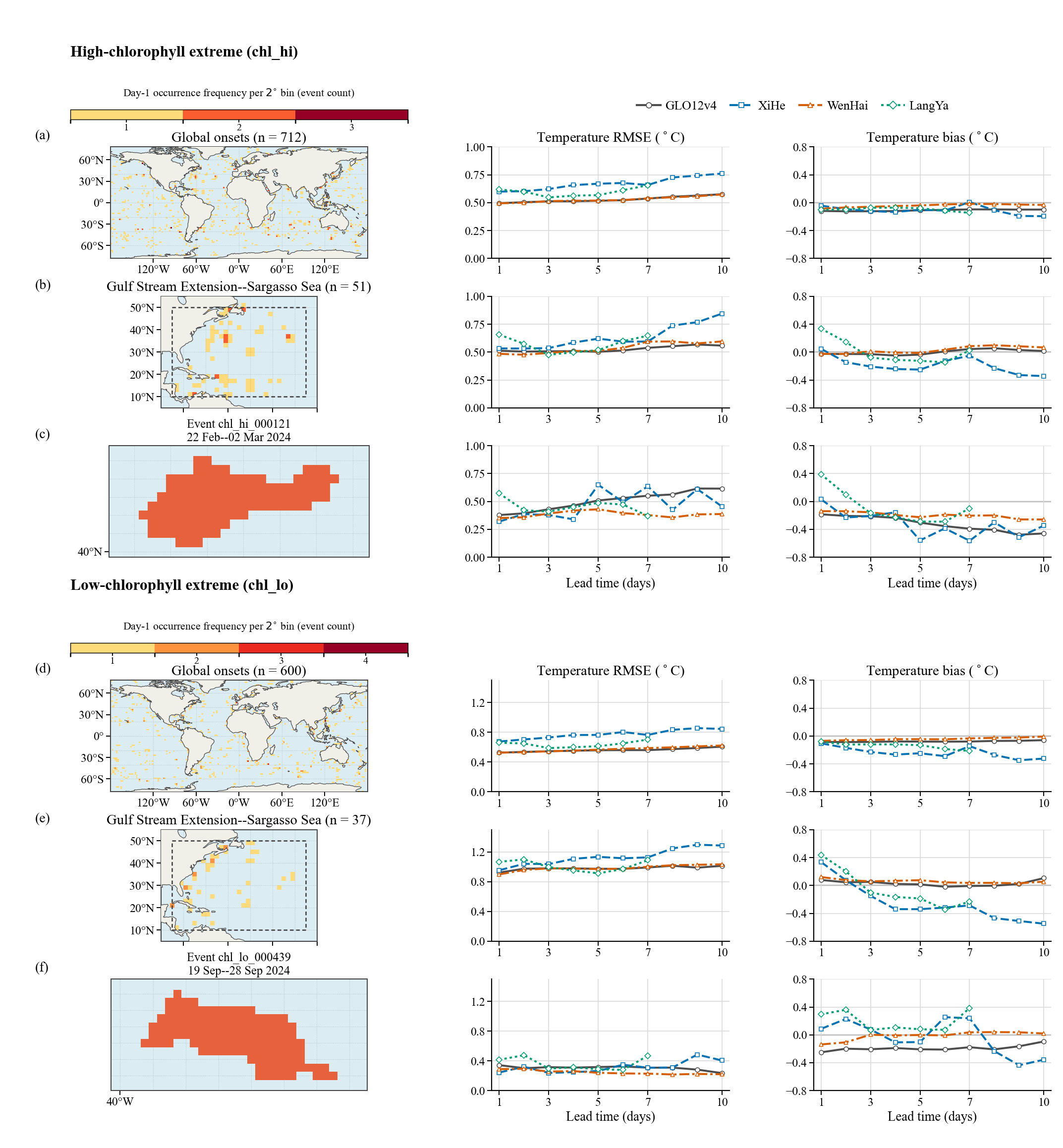}
{\textbf{Multiscale evaluation of high- and low-chlorophyll extremes.}
Panels (a)--(c) correspond to high-chlorophyll extremes and panels (d)--(f) to
low-chlorophyll extremes. Within each triplet, the rows show the global cohort,
the largest five-region cohort, and the selected connected event. The left
column gives Day-1 event-occurrence frequency per $2^{\circ}$ bin, and the
centre and right columns give temperature RMSE and signed bias, respectively.}
{fig:case-studies-chlorophyll-extremes}

\suppfigurecompact
{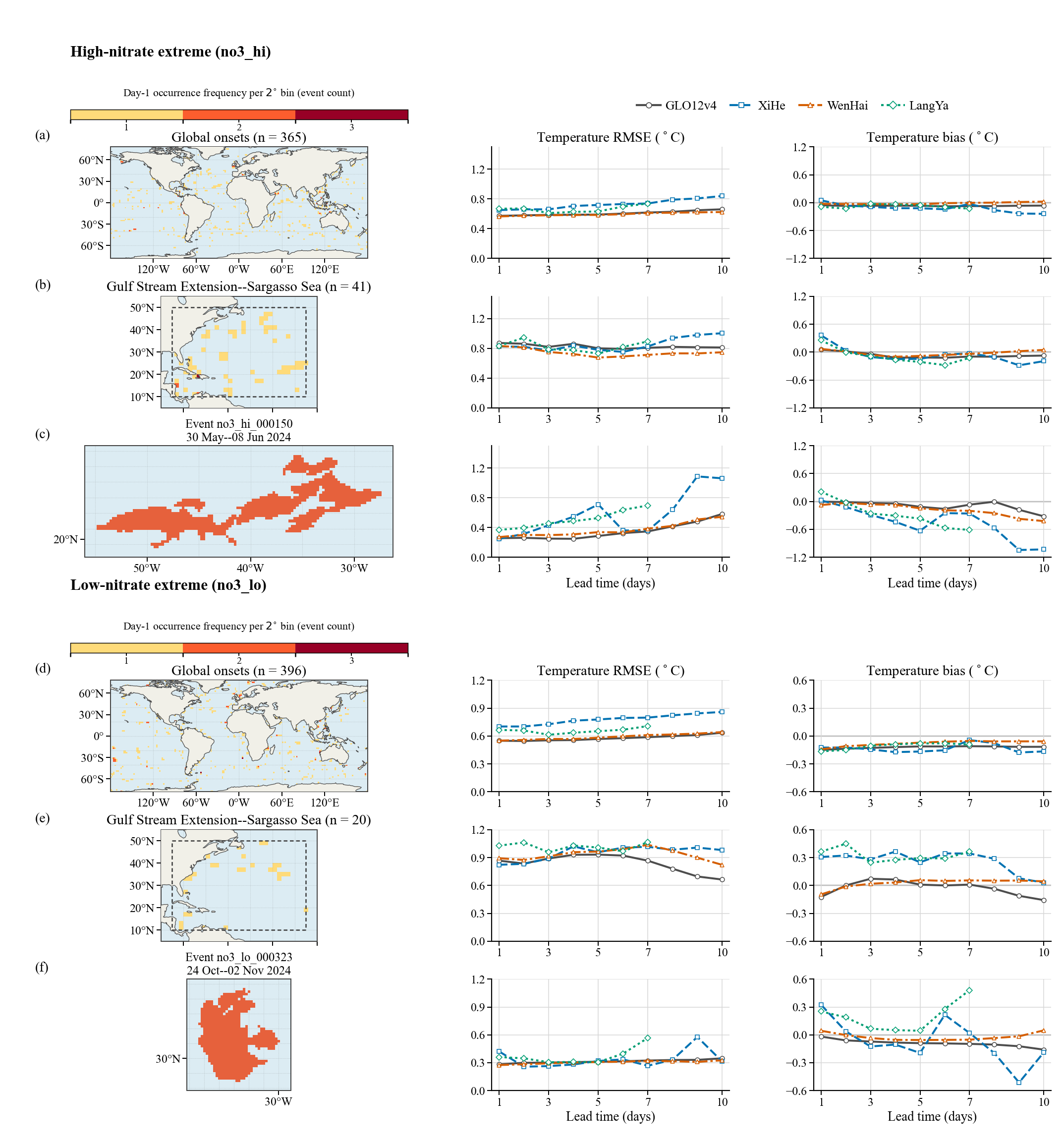}
{\textbf{Multiscale evaluation of high- and low-nitrate extremes.}
Panels (a)--(c) correspond to high-nitrate extremes and panels (d)--(f) to
low-nitrate extremes. Within each triplet, the rows show the global cohort,
the largest five-region cohort, and the selected connected event. The left
column gives Day-1 event-occurrence frequency per $2^{\circ}$ bin, and the
centre and right columns give temperature RMSE and signed bias, respectively.}
{fig:case-studies-nitrate-extremes}

\suppfigurecompact
{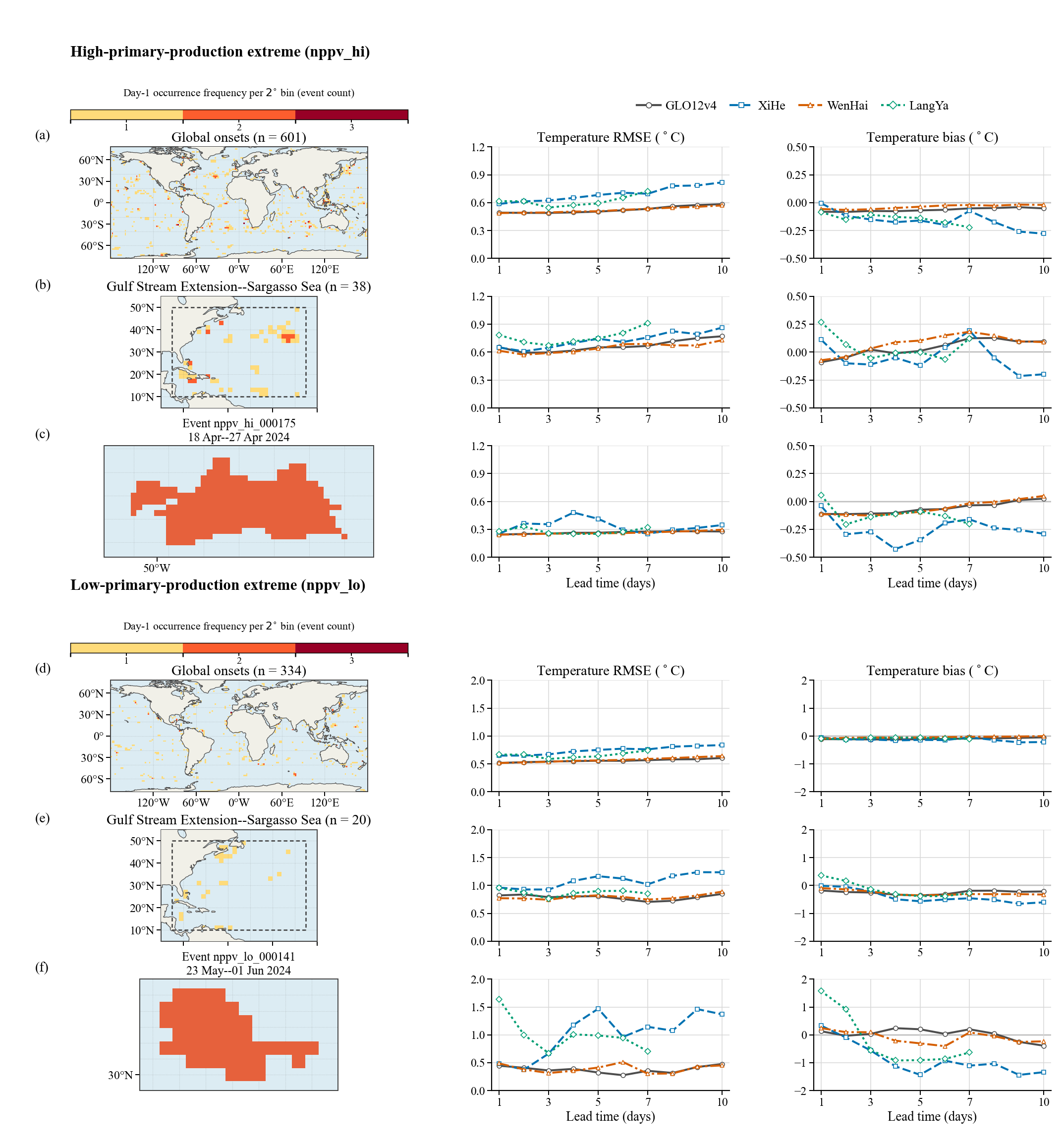}
{\textbf{Multiscale evaluation of high- and low-primary-production extremes.}
Panels (a)--(c) correspond to high-primary-production extremes and panels
(d)--(f) to low-primary-production extremes. Within each triplet, the rows
show the global cohort, the largest five-region cohort, and the selected
connected event. The left column gives Day-1 event-occurrence frequency per
$2^{\circ}$ bin, and the centre and right columns give temperature RMSE and
signed bias, respectively.}
{fig:case-studies-primary-production-extremes}

\suppfigurecompact
{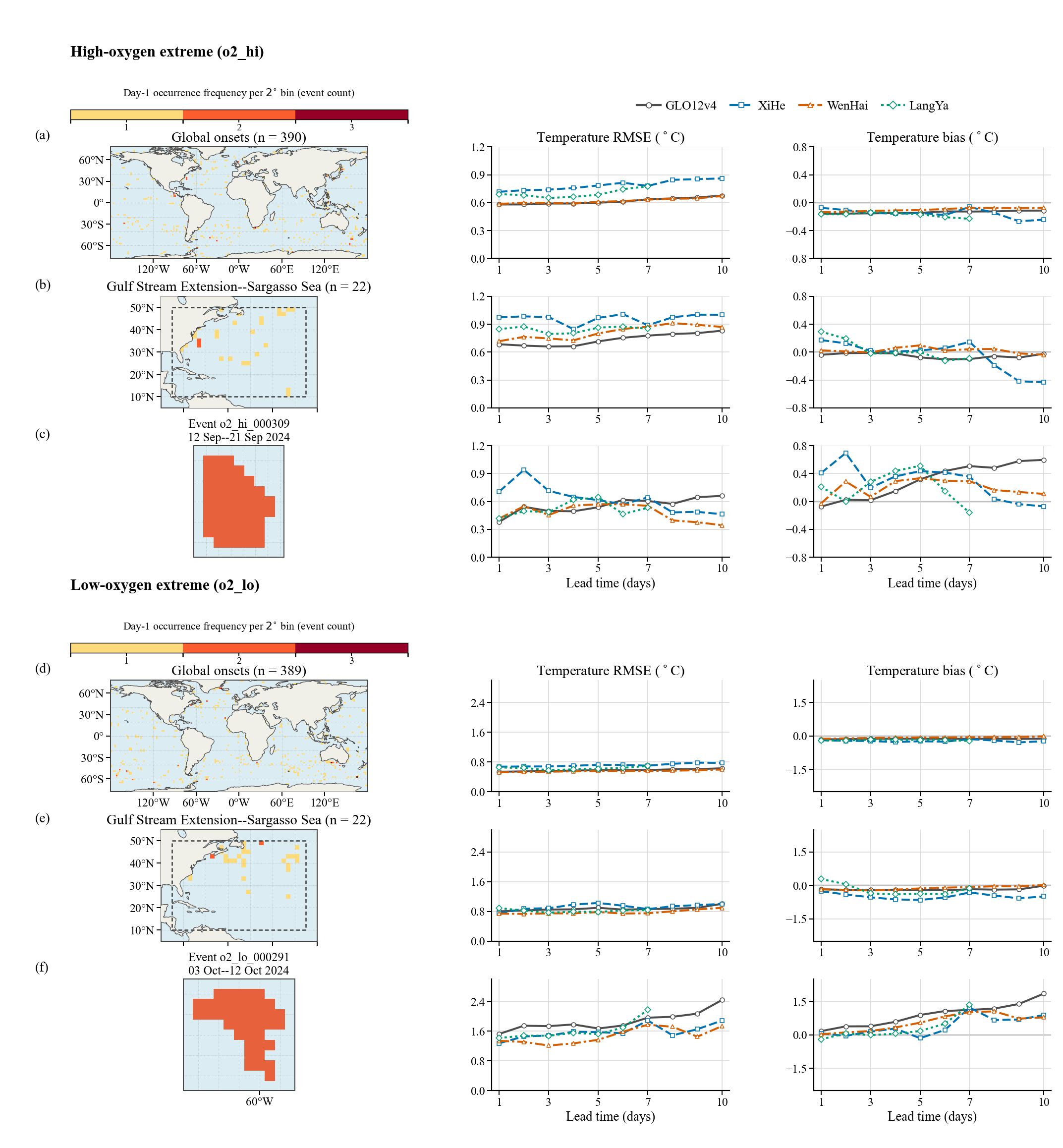}
{\textbf{Multiscale evaluation of high- and low-oxygen extremes.}
Panels (a)--(c) correspond to high-oxygen extremes and panels (d)--(f) to
low-oxygen extremes. Within each triplet, the rows show the global cohort, the
largest five-region cohort, and the selected connected event. The left column
gives Day-1 event-occurrence frequency per $2^{\circ}$ bin, and the centre and
right columns give temperature RMSE and signed bias, respectively.}
{fig:case-studies-oxygen-extremes}

\suppfigurecompact
{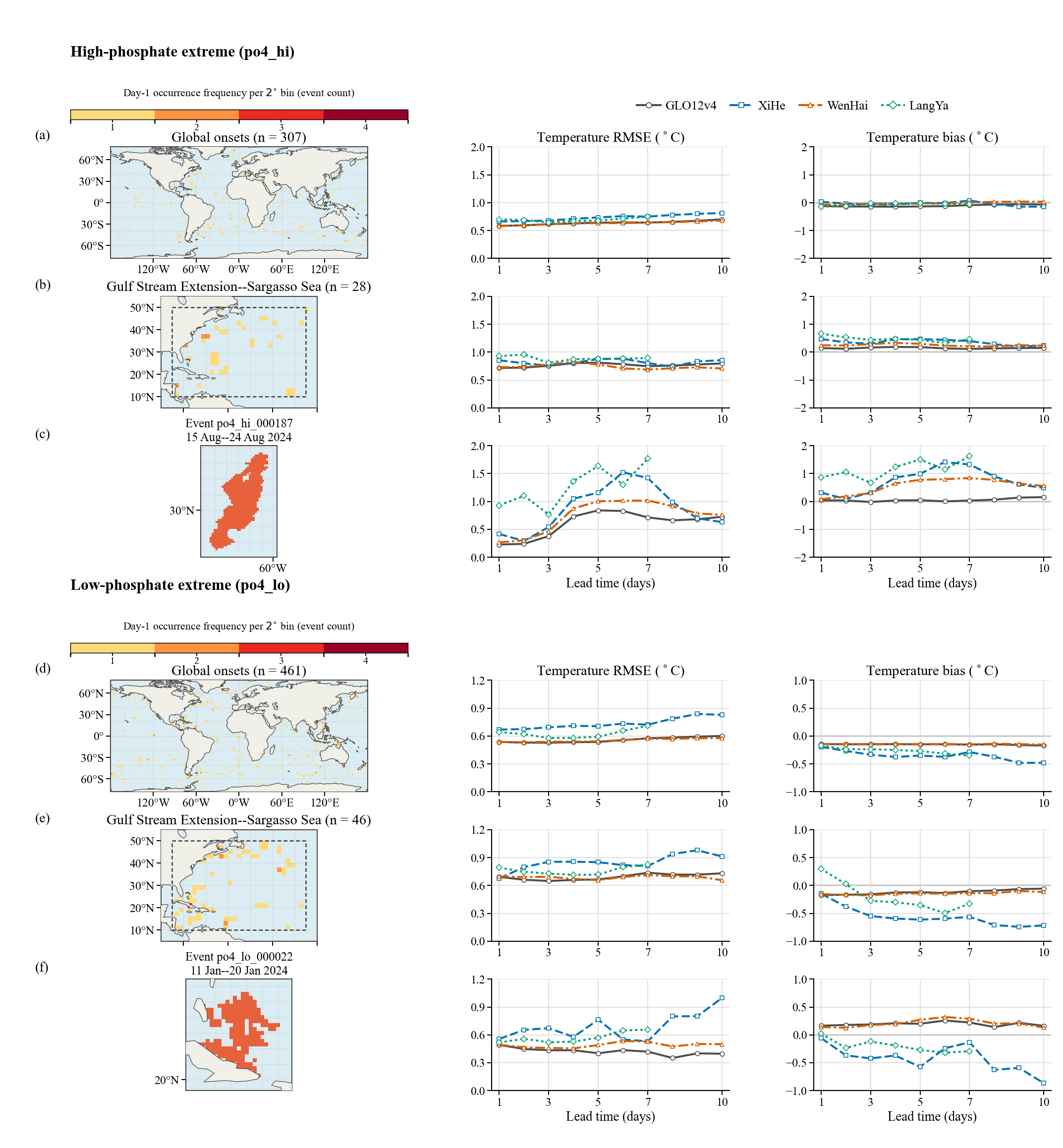}
{\textbf{Multiscale evaluation of high- and low-phosphate extremes.}
Panels (a)--(c) correspond to high-phosphate extremes and panels (d)--(f) to
low-phosphate extremes. Within each triplet, the rows show the global cohort,
the largest five-region cohort, and the selected connected event. The left
column gives Day-1 event-occurrence frequency per $2^{\circ}$ bin, and the
centre and right columns give temperature RMSE and signed bias, respectively.}
{fig:case-studies-phosphate-extremes}

\suppfigurecompact
{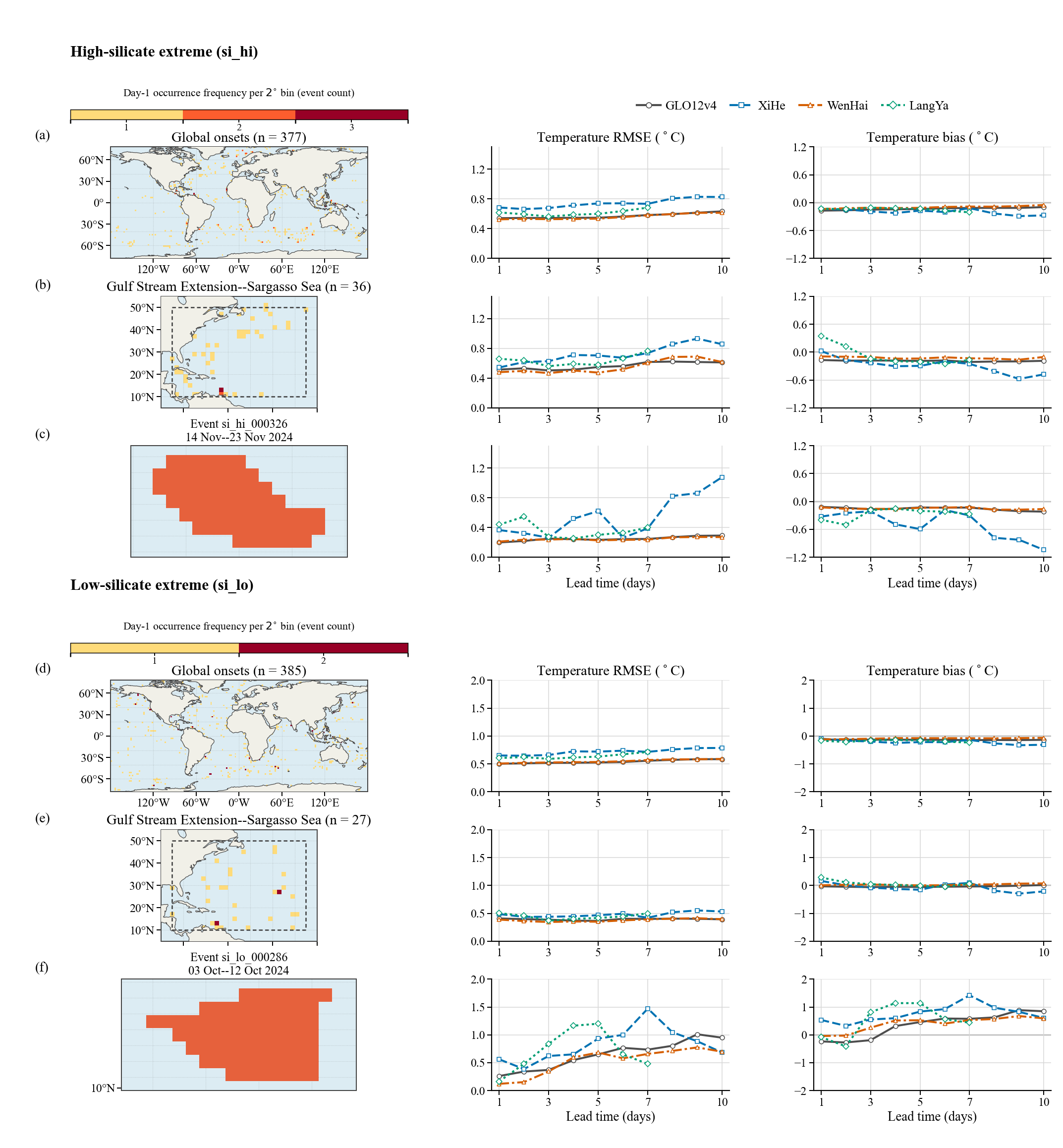}
{\textbf{Multiscale evaluation of high- and low-silicate extremes.}
Panels (a)--(c) correspond to high-silicate extremes and panels (d)--(f) to
low-silicate extremes. Within each triplet, the rows show the global cohort,
the largest five-region cohort, and the selected connected event. The left
column gives Day-1 event-occurrence frequency per $2^{\circ}$ bin, and the
centre and right columns give temperature RMSE and signed bias, respectively.}
{fig:case-studies-silicate-extremes}
\FloatBarrier

\end{document}